\documentclass{article}

\usepackage[acronym]{glossaries}

\usepackage{amsmath}
\usepackage{amssymb}
\usepackage{amsthm}
\usepackage{dsfont}
\usepackage{mathtools}
\allowdisplaybreaks

\usepackage{graphicx}
\usepackage{wrapfig}
\usepackage{float}

\usepackage{booktabs}
\usepackage{diagbox}

\usepackage{xcolor}
\usepackage{algorithm}
\usepackage[noend]{algorithmic}
\usepackage{setspace}
\usepackage{soul} 
\usepackage{comment}

\usepackage{iftex}
\ifLuaTeX
  \usepackage{emoji}
  \newcommand{\monomode}{\setemojifont{Noto Emoji}}
  \newcommand{\colormode}{\setemojifont{Noto Color Emoji}[Renderer=Harfbuzz]}
\else
  \usepackage{graphicx}
  \newcommand{\emojidir}{color}
  \DeclareRobustCommand{\monomode}{\renewcommand{\emojidir}{mono}}
  \DeclareRobustCommand{\colormode}{\renewcommand{\emojidir}{color}}
  \DeclareRobustCommand{\emoji}[1]{%
    \raisebox{-0.25em}{\includegraphics[height=1.2em]{emoji-pdfs/\emojidir/#1}}}
\fi

\usepackage{natbib}
\usepackage{amsthm}
\usepackage{hyperref}
\hypersetup{
  colorlinks=true,
  linkcolor=blue,
  citecolor=blue,
  urlcolor=blue
}
\usepackage{cleveref}

\usepackage{listings}
\usepackage{fancyvrb}
\fvset{fontsize=\normalsize}

\lstdefinestyle{mystyle}{
    commentstyle=\color{OliveGreen},
    keywordstyle=\color{BurntOrange},
    numberstyle=\tiny\color{black!60},
    stringstyle=\color{MidnightBlue},
    basicstyle=\ttfamily,
    breakatwhitespace=false,
    breaklines=true,
    captionpos=b,
    keepspaces=true,
    numbers=left,
    numbersep=5pt,
    showspaces=false,
    showstringspaces=false,
    showtabs=false,
    tabsize=2
}
\usepackage{tikz}
\usetikzlibrary{shapes,decorations,arrows,calc,arrows.meta,fit,positioning}
\tikzset{
    -Latex,auto,node distance =1 cm and 1 cm,semithick,
    state/.style ={circle, draw, minimum width = 0.7 cm},
    detstate/.style ={rectangle, draw, minimum width = 0.7 cm, minimum height = 0.7 cm},
    point/.style = {circle, draw, inner sep=0.04cm,fill,node contents={}},
    bidirected/.style={Latex-Latex,dashed},
    el/.style = {inner sep=2pt, align=left, sloped}
}

\theoremstyle{plain}

\theoremstyle{definition}
\newtheorem{definition}{Definition}[section]

\theoremstyle{remark}

\usepackage{thm-restate}

\usepackage{comment}
\usepackage{enumitem}

\usepackage{tabularx}
\usepackage{changepage}
\newacronym{gmm}{gmm}{Gaussian mixture model}
\newacronym{ctgm}{ctgm}{continuous-time generative model}

\newacronym{em}{em}{Euler-Maruyama}

\newacronym{ddpm}{ddpm}{denoising diffusion probabilistic model}
\newacronym{sde}{sde}{stochastic differential equation}
\newacronym{elbo}{elbo}{evidence lower bound}
\newacronym{ct-elbo}{ct-elbo}{continuous-time evidence lower bound}
\newacronym{kl}{kl}{Kullback-Leibler}

\newacronym{bpd}{bpd}{bits-per-dim}
\newacronym{nfe}{nfe}{number of function evaluations}

\newacronym{vae}{vae}{variational autoencoder}

\newacronym{ode}{ode}{ordinary differential equation}
\newacronym{dbgm}{dbgm}{diffusion-based generative model}

\newacronym{cld}{cld}{critically-damped langevin diffusion}
\newacronym{vpsde}{vpsde}{variance-preserving stochastic differential equation}

\newacronym{mle}{mle}{maximum likelihood estimation}

\newacronym{dsm}{dsm}{Denoising Score Matching}
\newacronym{ism}{ism}{Implicit Score Matching}

\newacronym{iwae}{iwae}{importance-weighted auto-encoder}

\newacronym{mdm}{mdm}{Multivariate Diffusion Model}

\newacronym{pfode}{pfode}{\textit{probability flow} \gls{ode} }

\newacronym{edq}{edq}{Earliest Disagreement Q-evaluation}
\newacronym{cem}{CEM}{Competing Events Model}
\newacronym{ope}{OPE}{Off-Policy Evaluation}

\newcommand{\ceme}{q_{e}}

\renewcommand{\mid}{~\vert~}

\newcommand{\vtheta}{\boldsymbol{\theta}}
\newcommand{\vT}{\boldsymbol{T}}
\newcommand{\rvt}{\boldsymbol{t}}

\newcommand{\rve}{\boldsymbol{e}}

\newcommand{\mbx}{\mathbf{x}}

\newcommand{\mbz}{\mathbf{z}}

\newcommand{\cH}{\mathcal{H}}
\newcommand{\cL}{\mathcal{L}}
\newcommand{\cE}{\mathcal{E}}

\newcommand{\cR}{\mathcal{R}}

\newcommand{\cT}{\mathcal{T}}
\newcommand{\cU}{\mathcal{U}}

\newcommand{\E}{\mathop{\mathbb{E}}} 

\newcommand{\bbR}{\mathbb{R}}

\newcommand{\obs}{\mathrm{obs}}
\newcommand{\rmnext}{\mathrm{next}}

\usepackage{makecell}
\usepackage{pifont}
\newcommand{\cmark}{\ding{51}}%
\newcommand{\notcheckmark}{{\cmark}\textsuperscript{\textcolor{black}{\kern-0.75em{\bf---}}}}

\usepackage{graphicx} 

\makeatletter
\newcommand{\abgkdot}{%
  \mathord{%
    \mathchoice
      {\lower.20ex\hbox{$\scriptstyle\bullet$}}
      {\lower.20ex\hbox{$\scriptstyle\bullet$}}
      {\lower.15ex\hbox{$\scriptscriptstyle\bullet$}}
      {\lower.12ex\hbox{$\scriptscriptstyle\bullet$}}
  }%
}
\makeatother

\definecolor{dgreen}{rgb}{0.0, 0.52, 0.34}

\newcommand{\meanstd}[2]{#1 {\textcolor{gray}{\scriptsize$\pm$#2}}}
\newcommand{\meanstdbest}[2]{\textbf{#1} {\textcolor{gray}{\scriptsize$\pm$#2}}}

 \usepackage[main, final]{neurips_2026}

\usepackage[utf8]{inputenc} 
\usepackage[T1]{fontenc}    
\usepackage{hyperref}       
\usepackage{url}            
\usepackage{booktabs}       
\usepackage{amsfonts}       
\usepackage{nicefrac}       
\usepackage{microtype}      
\usepackage{xcolor}         
\usepackage{multirow}
\usepackage{caption}

\AtBeginEnvironment{assumption}{\crefalias{theorem}{assumption}}
\crefname{assumption}{assumption}{assumptions}
\Crefname{assumption}{Assumption}{Assumptions}

\AtBeginEnvironment{axiom}{\crefalias{theorem}{axiom}}
\crefname{axiom}{axiom}{axioms}
\Crefname{axiom}{Axiom}{Axioms}

\title{Competing Event World Models: \\ Autoregressive Generation Under Interventions \\ on When and What to Do}

\author{%
 Yoav Wald \thanks{Correspondence to \texttt{yoav.wald@technion.ac.il}} \\
  Technion\\
  \And
  Xiang Gao \\
  NYU
  \And
  Sumit Chopra \\
  NYU
  \And
  Juho Lee \\
  KAIST
  \And
  Rajesh Ranganath \\
  NYU
}

\begin{document}

\maketitle
\setcounter{footnote}{0}

\begin{abstract}
Modeling interventions that include timing is important in many domains, such as treatments in healthcare and transactions in finance.
However, standard next-token predictors, typically implemented using transformers, do not naturally support altering the timing of specific future events. 
We develop \emph{Competing Event Models} (CEMs)\footnote{Code will be made available at \url{https://github.com/rajesh-lab/competing-event-models}}, autoregressive world models for events in irregular time: once trained on observational data, a CEM can simulate trajectories under any intervention that can be carried out in practice, i.e.\ any policy that decides what to do and when based on the observed history. 
Drawing from the competing risks literature, CEMs model independent distributions for latent times of each event type, where the earliest sampled time determines the next event. This makes interventions on timing straightforward and sampling efficient, and through appropriate design choices, CEMs also model concurrent events.
We evaluate CEMs on a cancer tumor volume simulator and on prediction tasks using the MIMIC-IV dataset. Our results show that CEMs accurately recover causal effects of sequential treatments in simulations while surpassing standard transformer baselines in predictive performance on 3 out of 4 real-world medical data tasks.
\end{abstract}

\section{Introduction}
\begin{figure*}
    \centering
    \includegraphics[width=\linewidth]{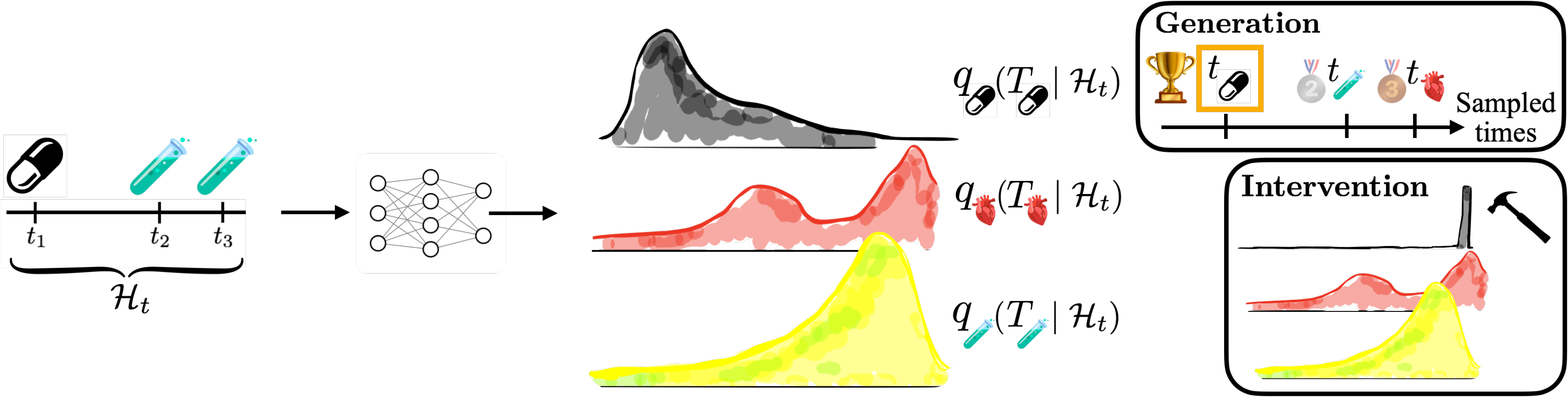}
    \caption{A competing event model for a simplified example with 
    $\cE=\{\raisebox{-0.05em}{\text{\monomode\small \emoji{pill}}},
    \raisebox{-0.06em}{\text{\small\emoji{test-tube}}}, \raisebox{-0.06em}{\text{\colormode\small\emoji{anatomical-heart}}}\}$,
    corresponding to treatment (e.g.\ statins), lab measurements (cholesterol), and occurrence of cardiovascular disease (myocardial infarction) accordingly. A neural network processes past events $\cH_t$ and outputs a time distribution $q_e$ for each type $e\in{\cE}$. The next event type is determined by the smallest sampled time (here $t_{\text{\monomode\scriptsize\emoji{pill}}}$). 
    Interventions replace a specific $q_e$ with an alternative distribution.}
    \label{fig:cem_overview}
\end{figure*}

Autoregressive models are the de-facto solution for generating sequential data in language \citep{radford2018improving}, genetic sequences \citep{rives2021biological}, medical records \citep{steinberg2021language}, and more. Modeling interventions with such architectures can be applied to tasks like off-policy evaluation \citep{uehara2025review} and policy optimization \citep{yu2020mopo}. Consider modeling medical records and observing the data of a patient suffering from heart failure. A cardiologist may wish to assess the risk of worsening conditions (e.g., experiencing decompensation) or side effects under different treatment policies/regimens. Such causal inference questions are important in medicine \citep{joshi2025ai, van2022decision,chen2021probabilistic}, and generating potential trajectories under regimens of interest is an attractive way to answer them. \\[2pt]
In many scenarios, the timing of treatment is a crucial aspect of treatment policies. For example, we may want to understand how the patient trajectory would change if a treatment was administered a month later or a week earlier than planned. More elaborate questions involve multiple types of events (e.g., treatments and measurements) and dynamic policies, such as: ``What if in the future we treat the patient whenever cholesterol levels above a certain threshold are measured?''. However, we claim here that common autoregressive models of the observational distribution, e.g., transformers trained for next-event or next-token prediction, do not naturally lend themselves to 
sampling from interventional distributions that 
modify the timing of a specific event type. This is because these models directly parameterize the time of the next event, regardless of its type.
We address this limitation by augmenting autoregressive models to predict \emph{latent} times for each event type. Our contributions are as follows:
\begin{itemize}[leftmargin=0.5cm]
    \item We develop \glspl{cem}, autoregressive models based on a competing-events representation that assigns a latent time variable to each event type. This representation enables interventions on both what events occur and when they occur. The model, sampling procedure, and interventions are illustrated in \cref{fig:cem_overview}.

    \item We create a training procedure that scales to large event vocabularies and long trajectories. We also show how to model concurrent events, either directly during training or by converting between the competing-events representation and other representations of the next-event distribution. These capabilities are important for real-world datasets such as MIMIC-IV, which contain many event types, long trajectories, and a large proportion of concurrent events.
    \item We implement \glspl{cem} with transformers and show they enable accurate off-policy evaluation on simulated data and competitive performance on real-world healthcare risk prediction tasks.
    
\end{itemize}

\section{Modeling Interventions in Point Processes}
\label{sec:formalism}
\subsection{The Data Generating Processes} \label{sec:generative_process}
Following notation similar to \citet{upadhyay2018deep} and \citet{wald2025time}, $\cE$ is the set of event types and we add a type $\text{END}$ for the end of the sequence, denoting $\overline{\cE} = \cE \cup \{\text{END}\}$. The time intervals between events take values in a set $\overline{\cT} = \cT\cup \{\infty\}$, where $\infty$ is understood as the end of the sequence. The set $\cT$ can be continuous $[0,T]$, or a finite set as in the implementation we use in experiments, where time is discretized ($\cT=[0, 1, \ldots, T]$, \cite{li2021g}) or binned ($\cT = \{[0, b_1], [b_1, b_2], \ldots, [b_k, T]\}$, \cite{renc2024zero}). Notation is introduced as needed throughout the paper, and a summary of the notation is in \cref{app:notation}.

\begin{definition}
\label{def:tpp}
$P$ is a distribution over sequences of events in time, where an event is a tuple $(t,e)\in{\overline{
\cT}\times\overline{
\cE}}$. A sequence is $\cH=\{(t_k, e_k)\}_{k=1}^{n}$ where only $e_n=\text{END}$, and histories in a sequence are denoted $\cH_t := \{(t_k, e_k)\in{\cH} : t_k \leq t \}$. 
For past events $\cH_t$, we denote the density or mass functions of the next event time and type by $P(T_{\mathrm{next}}, E_{\mathrm{next}} \mid \cH_t)$. 
\end{definition}

The distribution defined above describes when events occur \citep[Section II]{andersen2012statistical}, e.g. that treatment with statins is applied at time $t$. In practice we also want to model what occurred in the event with finer granularity, e.g. the dosage of statins that is given. These features can be easily added on top of \glspl{cem}, and we describe this in \cref{sec:architecture}.

\subsection{Problem Setting: Interventions on Latent Times} \label{sec:interventions}
\begin{wrapfigure}{r}{0.4\textwidth}
\vspace{-10pt}
\begin{tikzpicture}[
  >=Latex,
  thick,
  circ/.style={circle, draw, minimum size=0.8cm, inner sep=0pt},
  circobs/.style={circle, draw, minimum size=0.8cm, inner sep=0pt, fill=gray!50!},
  box/.style={rectangle, draw, minimum height=0.8cm, minimum width=1.8cm, inner sep=2pt, fill=gray!50!},
  every node/.style={font=\large}
]
 
\node[circobs] (H) at (0,0) {$\mathcal{H}_t$};
 
\node[circ] (T1) at (2., 1.9) {};
\node[circ] (T2) at (2., 0.65)   {};
\node[circ] (T3) at (2.,-1.3) {};
 
\node[box] (O) at (4.4,0) {$T_{\rmnext}, E_{\rmnext}$};

\foreach \i/\icon/\scalei in {1/{\monomode\emoji{pill}}/{0.3}, 2/{\colormode\emoji{test-tube}}/{0.25}, 3/{\emoji{anatomical-heart}}/{0.16}} {
  \node at ($(T\i.center) + (-0.1, 0.1)$) {$T$};
  \node at ($(T\i.center)+(0.16,-0.1)$) {\footnotesize{\icon}};
  \draw[->] (H)  -- (T\i);
  \draw[->] (T\i) -- (O);
}

\node at ($(T2)!0.45!(T3)$) {$\vdots$};
 
\end{tikzpicture}
\vspace{-5pt}
\caption{Graphical model depicting the time and type distribution of the next event, using latent times.}
\label{fig:times_graph}
\vspace{-35pt}
\end{wrapfigure}
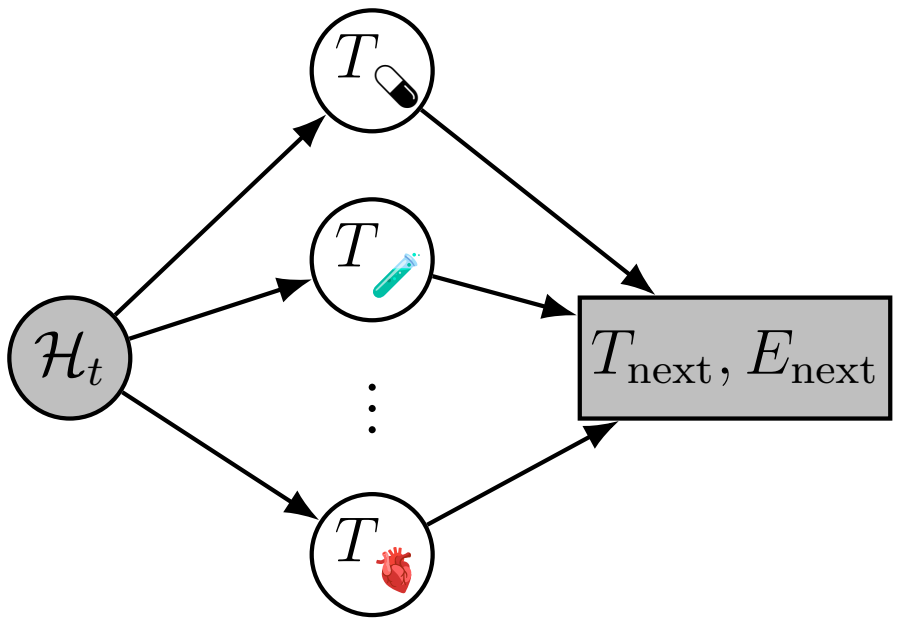

How should we formalize an intervention on time and estimate it using an autoregressive model? Consider the query ``What if we treat a patient in two weeks?''. Intuitively, we want to take the timing distribution of the treatment event $a\in{\cE}$ and set it to a point mass in two weeks. To implement this using an autoregressive model, it is tempting to factorize the joint distribution over $(T_{\rmnext},  E_{\rmnext})$ as $P(T_{\rmnext} \mid E_{\rmnext}, \cH_t)P(E_{\rmnext} \mid \cH_t)$. This is called ``time conditioned on mark'' in Neural Temporal Point Processes \citep{shchur2021neural}.
Under this factorization, a seemingly reasonable intervention is to replace $P(T_{\rmnext} \mid E_{\rmnext}=a, \cH_t)$ with the point mass distribution on two weeks.
A closer look at this option reveals that $P(E_{\rmnext} \mid \cH_t)$, the distribution of the next event type, is invariant under this intervention.
This is counterintuitive and problematic: changing treatment timing should affect the distribution over which event occurs next, e.g., death or hospital discharge.
\footnote{Similar challenges arise if we intervene on joint probabilities $P(T_{\rmnext}, E_{\rmnext}=a)$, since shifting time mass for one event type requires renormalizing the distribution, which may induce unintended changes in other event probabilities.} \\[2pt]
Instead, let us start from a foundational view of the problem. Following standard practice in causal modeling, we assign a variable and node in a Bayesian network to each intervenable object in the system. To this end $T_e$ is a timing variable for each event $e\in{\cE}$. An intervention on the ``time of event $a$'' is then an intervention on the mechanism that determines $T_a$. We model this with a conditional timing distribution $q_a(T_a \mid \cH_t)$, and an intervention replaces it with a target distribution of interest. 
The variables $T_a$ can be thought of as a (probabilistic) alarm clock that rings at times sampled from $q_a$, in which the event occurs and the clocks for all events $\cE$ are reset. Hence, what affects these clocks are the past events, $\cH_t$, and the values of $T_e$ determine the type and time of the next event to occur.
This is described by the graph in \cref{fig:times_graph}.

\textbf{Causal model via the competing events representation.} Writing the distribution $P$ induced by this graphical model
while using the shorthand $\vT_{\cE} := [T_1, \ldots, T_{|\cE|}]$ gives
\begin{align}
P(E_{\rmnext}, \vT_{\cE} \mid \cH_t) &= q(E_{\rmnext}\mid \vT_{\cE})\prod_{e\in{\cE}}q_e(T_e \mid \cH_t), \nonumber\\
T_{\rmnext} &= T_{E_{\rmnext}}.
\label{eq:time_factorization}
\end{align} 
Our goals are to learn this model from observed data, and use it to estimate trajectories under interventions.
An interventional distribution $\tilde{P}$ replaces the conditional distribution $q_e(T_e\mid \cH_t)$, with a distribution of interest $\tilde{q}_e(T_e \mid \cH_t)$. 
We are then interested in estimation problems under these interventional distributions, e.g. the expected time to a myocardial infarction (MI) as defined below.
\begin{definition}[interventions and estimands]
\label{def:intervention}
An intervention $\tilde{P}(\cdot \mid \cH_t)=P(\cdot \mid do(\tilde{q}_a(T_a \mid \cH_t)))$ on event $a\in{\cE}$ in model $P$ (see \cref{eq:time_factorization}), replaces $q_a(t \mid \cH_t)$ with a distribution $\tilde{q}_{a}(T_a \mid \cH_t)$ while keeping all other components of $P$ fixed. Let $f:\Omega \rightarrow \bbR$ be a measurable function of trajectories, we define the corresponding causal estimand $\E_{\tilde{P}}[f(\cH) \mid \cH_{t}]$.
\end{definition}

\section{Summary of the Method}
\begin{figure}[h]
    \centering
    \includegraphics[width=0.95\linewidth]{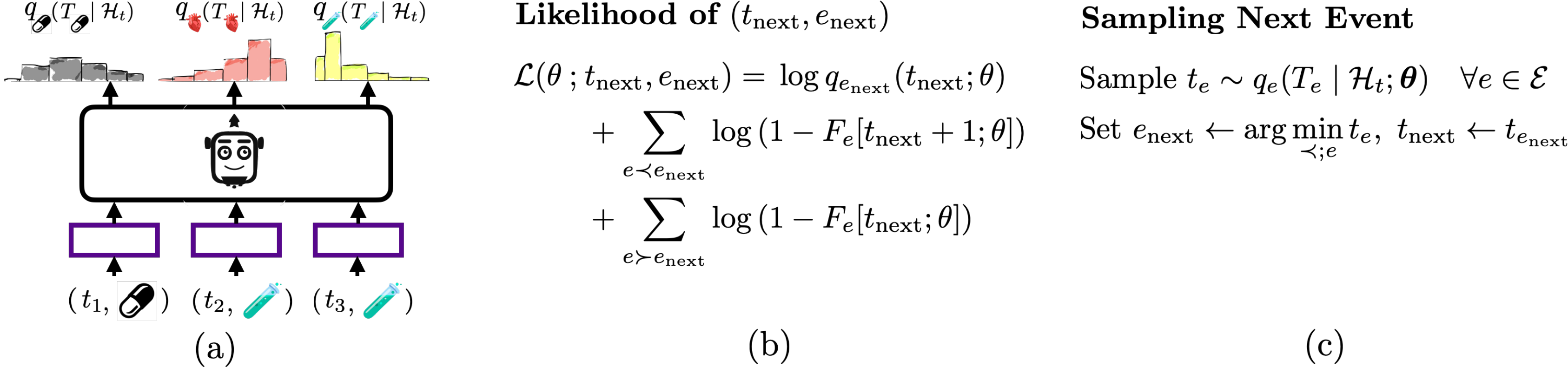}
    \caption{(a) Example of a transformer producing distributions over latent times $T_e$. (b) The likelihood that we optimize to train a \gls{cem}, where for brevity, $\cH_t$ is omitted and a discrete timeline is taken. (c) The next event sampling procedure from a trained \gls{cem}. The ordering $\prec$ is used to break ties between latent times when the minimum is not unique, and the likelihood is adjusted accordingly.}
    \label{fig:training_and_inference_summary}
\end{figure}
\begin{figure}[h]
\centering
    \includegraphics[width=0.95\linewidth]{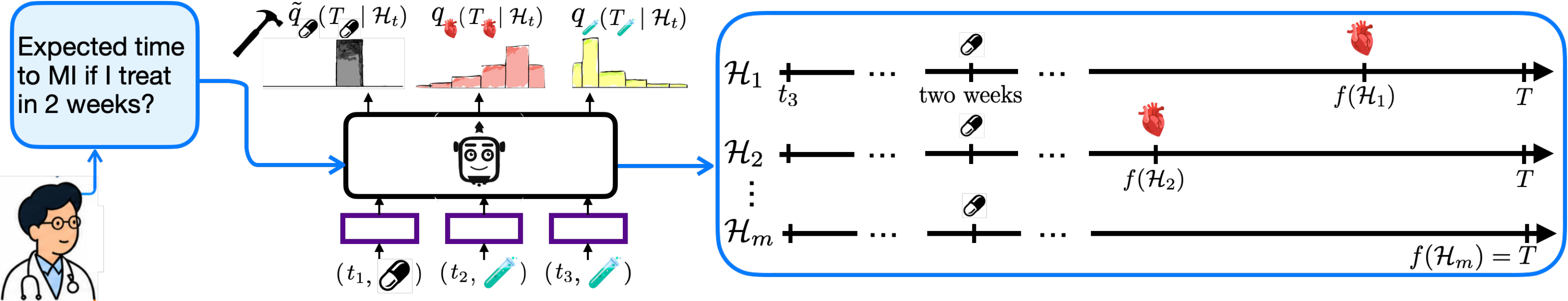}
    \caption{Example of an intervention on $q_{\text{\monomode\tiny \emoji{pill}}}$, and the trajectories sampled for effect estimation.}
    \label{fig:effect_estimation_summary}
\end{figure}

We present the implementation of \glspl{cem} here and then explain each component of the solution in \cref{sec:competing_events}. The implementation follows \cref{eq:time_factorization} by fitting the parameters $\vtheta$ to learn distributions $\{ q_e(T_e \mid \cH_t; \vtheta)\}_{e\in{\cE}}$. This specifies all the components of \cref{eq:time_factorization} except $q(E_{\rmnext} \mid \vT_{\cE})$, which we fix to a point-mass distribution $q(E_{\rmnext}=e_{\rmnext} \mid \vT_{\cE}=\rvt_{\cE}) = 1$ on the event with minimal time $e_{\rmnext}=\mathrm{arg}\min_{\prec; e}t_e$. Here, $\prec$ is an ordering of the event types $\cE$, so $\mathrm{\arg}\min_{\prec}$ chooses the event with minimum time from $\rvt_{\cE}$, where the first minimizer according to $\prec$ is chosen if the minimum is non-unique. Training optimizes the log-likelihood, shown in \cref{fig:training_and_inference_summary}(b), where $F_{e}[t_{e} \mid \cH_{t} ;\theta] := q_e(T_e < t_e \mid \cH_t)$ is the CDF of the distribution $q_e$. At inference time, latent times are sampled for each $e\in{\cE}$ and the minimum is chosen (with ties broken according to $\prec$), see \cref{fig:training_and_inference_summary}(c). 
To estimate an effect, we replace the fitted $q_a$ with $\tilde{q}_a$ of interest and sample complete trajectories $\{\cH_{i}\}_{i=1}^{m}$, conditioned on $\cH_t$, see \cref{fig:effect_estimation_summary}. The estimate is then $\E_{\tilde{P}}[f(\cH) \mid \cH_t] \approx m^{-1}\sum_{i}f(\cH_i)$.
\Cref{sec:competing_events} motivates and details each component of \glspl{cem}, \Cref{sec:related_work} relates CEMs to intensity-based representations and prior work, and \cref{sec:experiments} evaluates them.

\section{Competing Event Models} \label{sec:competing_events}
The latent times $T_e$ and distributions $q_e(T_e\mid\cH_t;\theta)$ are common in survival analysis and competing risks \citep{crowder2012multivariate, kalbfleisch2002statistical, tsiatis1975nonidentifiability, lee2018deephit, ranganath2016deep, miscouridou2018deep}, where another risk may cause an event before the risk of interest. \glspl{cem} extend these principles to sequence data and interventions on timing.

\subsection{Why Events Compete} \label{sec:axioms}
We begin by choosing a form for $q(E_{\rmnext} \mid \vT_{\cE})$ in \cref{eq:time_factorization}, based on assumed properties of interventions, defined by the following axioms.

\begin{restatable}{restatableaxiom}{cemaxioms}
\label{axioms}
For the causal model defined in \cref{eq:time_factorization} with $\cT$ as a finite set, let the CDFs of $q_e(T_e \mid \cH_t)$ be denoted by $F_{e}[t_{e} \mid \cH_{t} ;\theta] := q_e(T_e < t_e \mid \cH_t)$. Let $a\in{\cE}$ and the corresponding interventional distributions of the form $\tilde{P}(\cdot \mid \cH_t) = P(\cdot \mid do(\tilde{q}_a(T_a\mid \cH_t)))$. For any choice of $\{\ceme\}_{e\in{\cE}}$ and an intervention $\tilde{q}_a$, consider the following axioms:
\begin{enumerate}[label=\alph*.,leftmargin=0.5cm]
\item \emph{(No backward effect)} If $\tilde{F}_{a}[s\mid \cH_t]=F_{a}[s\mid \cH_t]$ for all $t \leq s \leq t+\Delta$ where $\Delta > 0$, then $P(E_{\rmnext} = e, T_{\rmnext}=s)=\tilde{P}(E_{\rmnext} = e, T_{\rmnext}=s)$ for all $e\in{\cE}$ and $t \leq s < t + \Delta$.
\item \emph{(Expressivity)} Any distribution $P(E_\rmnext, T_\rmnext | \cH_t)$ supported on $\cE \times \cT \cup (\text{END}, \infty)$,  can be realized by some $\{\ceme\}_{e\in{\cE}}$ where $q_e(\infty | \cH_t) > 0$ for every $e\in{\cE}$ with $P(E_{\rmnext}=e \mid \cH_t)=0$.
\end{enumerate}
\end{restatable}

\textbf{Competing events as a consequence of axioms.} \Cref{axioms}(b) simply asks that our causal model can express any distribution over the observed events. For example, a choice that violates this is $q(E_{\rmnext}=e' \mid \vT_{\cE})=1$ for some specific $e'\in{\cE}$, as it cannot express distributions where events other than $e'$ occur. The axiom further asks that event types that do not occur can be represented by clocks that, with positive probability, never ring, which gives $T_e = \infty$ its intended meaning that $e$ does not occur.
\Cref{axioms}(a) is also rather intuitive: intervening on what happens after a future time $t+\Delta$, should not affect what happens up until that time. \footnote{In the continuous case where $\cT=[0,T]$, this axiom is stated with equality for any measurable subset of $\cE\times\cT$.}
\Cref{lem:min_axiomatic} that we give below and prove in \cref{app:proof} shows that these two axioms characterize $q(E_{\rmnext} \mid \vT_{\cE})$ so it chooses an event with minimal time, which motivates \glspl{cem} as described in \cref{def:cem}.
\begin{restatable}{restatablelem}{minaxiomatic}
\label{lem:min_axiomatic}
For the causal model in \cref{eq:time_factorization} to satisfy \cref{axioms} for all settings of $\{q_e\}_{e\in{\cE}}$ and interventions $\tilde{q}_a$ for any $a\in{\cE}$, 
it must satisfy $q(E_{\rmnext}=e \mid \vT_{\cE}=\rvt_{\cE}) = 0 \quad \forall e\notin{\mathrm{arg}\min_{e'} t_{e'}}$.
\end{restatable}

\begin{definition}[Competing Event Models]
\label{def:cem}
A \gls{cem} is a parametric model of \cref{eq:time_factorization}, consisting of conditional mass (or density) functions, $\{\ceme (T_e \mid \cH_t; \theta)\}_{e\in{\cE}}$, whose CDFs are denoted by $F_{e}[t_{e} \mid \cH_{t} ;\theta] := q_e(T_e < t_e \mid \cH_t)$. The induced distribution $q(T_{\rmnext}, E_{\rmnext} \mid \cH_t; \theta)$ is obtained by pushing forward $E_{\rmnext} \in{ \mathrm{arg}\min_{e\in{\cE}}\{T_e\}}, T_{\rmnext} = T_{E_{\rmnext}}$.
\end{definition}

\textbf{\glspl{cem} in continuous time and no-concurrent-events.} \label{sec:cems_continuous} A canonical setting that is simple to model is when $\cT=[0,\infty)$ and there are no concurrent events in the data. This is simple because models are based on absolutely continuous distributions $q_e$ (e.g. mixtures of Gaussians) and then the probability of a tie $T_e=T_{e'}$ for a pair $e'\neq e$ is $0$. So, the winning event $e_{\min}=\mathrm{arg}\min_{e}t_{e}$ is well-defined, and the expression we gave in \cref{lem:min_axiomatic} simplifies further to $q(E_{\rmnext}=e_{\min} \mid \vT_{\cE}=\rvt_{\cE})=1$. The log-likelihood of observing an event $(t_{\rmnext}, e_{\rmnext})$ is given by
$\cL(t_{\rmnext}, e_{\rmnext} \mid \cH_t) = \log q_{e_{\rmnext}}(t_{\rmnext} \mid \cH_t) + \sum_{e \neq e_{\rmnext}}{\log\left( 1-F_{e}[t_{\rmnext} \mid \cH_t]\right)}$, which is composed of the likelihood that $T_{e_{\rmnext}}$ takes $t_{\rmnext}$ and all other $T_e$ take larger values. In \cref{app:expressivity_simple} we also show there is a one-to-one correspondence between joint distributions $P(T_{\rmnext}, E_{\rmnext})$ and their competing event representations. Although models without concurrent events are useful, many datasets of interest, and particularly electronic health records, do have concurrent events. We turn to this case next.

\subsection{CEMs with Concurrent Events and in Discrete Time} \label{sec:discrete_ties}
Concurrent events arise naturally when multiple lab measurements are taken at the same time, events occur at very close proximity and then recorded with the same timestamp, and many other cases. In this section, we wish to model such data in its natural form.

\textbf{Atoms and discrete times.} A simple and mathematically principled way to model concurrent events is to expand the original $\cE$ to include subsets, resulting in $2^{|\cE|}$ types. For $J=\{e'_1, \ldots, e'_L\}$, a \gls{cem} would have a distribution $q_J$ of a latent time where the events $J$ occur simultaneously. 
This puts us back in the no-concurrent-events setting in \cref{sec:cems_continuous}, but it is intractable to implement: a distribution over $2^{|\cE|}$ types is too large to store in memory even for a modest $|\cE|$. The next simple solution is to represent simultaneous events autoregressively, as a sub-sequence of $|J|$ events, $(t_{\rmnext}, e'_1), (0, e'_2), \ldots, (0, e'_{L})$. To generate such sequences, a model has to place a strictly positive probability on time $0$, i.e., it is an \emph{atom}. Introducing an atom avoids the exponential blowup of the na\"{i}ve solution, but diverges from the no-concurrent-events setting. In models with finite $\cT$ all time slots are atoms, and they are a natural setting to study them. Thus, in this section \textbf{\emph{our focus is models where $\cT$ is a finite set}}, both because this is used in practice (e.g. bins $\cT=\{[0, b_1], [b_1, b_2], \ldots \}$ are used in \citet{renc2024zero} and in our experiments) and because it makes us handle atoms and concurrent events. To simplify notation, we take, without loss of generality, $\cT=\{0, 1, \ldots, T\}$. \\[2pt]
\textbf{Tie-breaking, orderings and the likelihood.} For a \gls{cem}, when $\{q_e\}_{e\in{\cE}}$ distributions are over finite sets, they have atoms and there is a non-zero probability of ties in $\vT_{\cE}$. So unlike the no-concurrent-events case, $\mathrm{arg}\min_e T_e$ may be non-unique, and $q(E_{\rmnext} \mid \vT_{\cE})$ must break the ties between minimizers. For example, by spreading the probability equally between the winning events, or picking a type deterministically among the winners. \\[2pt]
The choice of tie-breaking technique matters for the computational complexity of training an autoregressive model. Under such a model, the likelihood that events $J=\{e'_1,\ldots, e'_{L}\}$ occur simultaneously at time $t_{\rmnext}$ is a sum of likelihoods over all permutations of these events, i.e. subsequences that represent events $J$. Writing this down explicitly, $\pi(L)$ is the set of permutations over $L$ elements, we get the expression: $\sum_{\sigma\in{\pi(L)}} P(E_{\rmnext}=e'_{\sigma(1)}, T_{\rmnext}=t_{\rmnext} \mid \cH_t)\prod_{j=2}^{L} P(E_{\rmnext}=e'_{\sigma(j)}, T_{\rmnext}=0 \mid \cH_t, (t_{\rmnext}, e'_{\sigma(1)}), \ldots, (0, e'_{\sigma(j-1)}))$. Computing this during training can be intractable due to the sum of $L!$ items. We consider a tie-breaking strategy that endows the model with an ordering $\prec$ over all types $\cE$, where if $e\prec e'$ then $e$ is always preferred in a tie with $e'$.
\begin{definition}
Let $\prec$ denote an ordering over the event types $\cE$ and $\min_{\prec}$ the operator that chooses a minimum element while breaking ties using $\prec$. A \gls{cem} under the ordering $\prec$ is the model in \cref{eq:time_factorization} where $q(E_{\rmnext}=e\mid \vT_{\cE} = \rvt_{\cE}) = \boldsymbol{1}[e=\mathrm{arg}\min_{\prec, e'}{t_{e'}}]$.
\end{definition}
An attractive property of orderings is that they let us drop the sum over all permutations $\pi(L)$ and assuming that $e'_1 \prec e'_2 \prec \ldots \prec e'_L$, the new expression for the likelihood above reduces to a single summand $ P(E_{\rmnext}=e'_{1}, T_{\rmnext}=t_{\rmnext} \mid \cH_t)\prod_{j=2}^{L} P(E_{\rmnext}=e'_{j}, T_{\rmnext}=0 \mid \cH_t, (t_{\rmnext}, e'_{1}), \ldots, (0, e'_{j-1}))$. The likelihood for each event in a trajectory (regardless of whether it is concurrent with other events as part of $J$) under an ordering $\prec$ is then given by 
\begin{align}
\cL(t_{\rmnext}, e_{\rmnext} \mid \cH_{t}) ={}&\log q_{e_{\rmnext}}(t_{\rmnext} \mid \cH_t) + \sum_{e \prec e_{\rmnext}}{\log\left( 1-F_{e}[t_{\rmnext} + 1\mid \cH_t]\right)} \notag \\
&{}+ \sum_{e \succ e_{\rmnext}}{\log\left( 1-F_{e}[t_{\rmnext} \mid \cH_t]\right)}.
\label{eq:time_likelihood_ordered}
\end{align}\\[2pt]
\textbf{Interventions in the presence of concurrent events.} Beyond computation, tie-breaking dictates the semantics of $q_a$ and interventions on it. In \cref{app:concurrent_discussion} we discuss this extensively, and here we aim to give an intuitive summary. Under $\prec$, $q_a(t_{a} \mid \cH_t)$ is the probability that $a$ occurs at $t_a$ conditioned on no events occurring in $(t, t_a)$ \emph{and also no preceding events $e\prec a$ occurring at $t_a$}.
Consequently, $a$'s position in $\prec$ determines what concurrent information a decision on when to do $a$ can leverage. The two intuitive examples being:
\begin{itemize}[leftmargin=0.5cm]
    \item \textbf{Placing $a$ last in $\prec$}: $q_a(t_a \mid \cH_t)$ is the probability of $a$ at time $t_a$, and that after it in the sequence there are no other events generated at time $t_a$. 
    \item \textbf{Placing $a$ first in $\prec$}: $q_a(t_a \mid \cH_t)$ is the probability of $a$ at time $t_a$,
    and it is unknown whether other events $e\succ a$ occur simultaneously. In other words, it is the probability that any $J\subseteq\cE$ where $a\in{J}$ occurs at time $t_a$.
\end{itemize}
In our statins and MI example, say we take $ \text{\footnotesize\emoji{test-tube}} \prec \text{\monomode\footnotesize\emoji{pill}}$. This means an intervention on $\text{\monomode\footnotesize\emoji{pill}}$ can express interventions such as prescribing statins conditionally on a high cholesterol reading observed at the exact same timestamp $t$ (via $\tilde{q}_{\text{\monomode\tiny\emoji{pill}}}(0 \mid \cH_t, (t_{\rmnext}, \text{\colormode\footnotesize\emoji{test-tube}})) = 1$). On the other hand, an intervention on $\text{\footnotesize\emoji{test-tube}}$ can set the lab test at some time $t_{\rmnext}$ and have the prescriptions or other labs that usually occur with it follow suit. Both interventions are useful in practice, but in our experiments, we focus on interventions where the target event is last in $\prec$. \\[2pt]
Crucially, ordering does not restrict observational expressivity of the model. As we state below, any choice of $\prec$ can represent any joint distribution $P(T_{\rmnext}, E_{\rmnext})$, it simply defines the factorization and interventional semantics. The result is a direct consequence of \cref{lem:cem_conversion} in the appendix, where we give a procedure to transform a joint distribution to a \gls{cem} under any chosen $\prec$.
\begin{restatable}{restatablelem}{ordering_expressivity}
Let $P(T_{\rmnext}, E_{\rmnext})$ be a joint distribution. There exists a \gls{cem} under ordering $\prec$, $\{q_e\}_{e\in{\cE}}$, that represents it. The representation is unique for all values $\ceme (t)$ where $P(T_{\rmnext}=t, E_{\rmnext}=e) > 0$, and the \gls{cem} satisfies \cref{axioms}.
\end{restatable}

\subsection{Implementation and Scalability} \label{sec:architecture}
Several details require attention when implementing \glspl{cem} at scale: adding event features, efficient gradient computation in training and computing effect estimates at inference time. \\[2pt]
\textbf{Training \glspl{cem} at scale.} Denoting $|\cT|$ as the number of parameters required to describe the distribution $\ceme$, we see that to implement a \gls{cem} and optimize $\cL(\cH; \theta)$, a neural network has to output the parameters of $\{q_e\}_{e\in{\cE}}$, a tensor of size $b\times n \times |\cE| \times |\overline{\cT}|$ where $n$ is the length of the sequence and $b$ is the batch size. When $|\cE|$ is large, for example, when we train a \gls{cem} on $|\cE|>80,000$ and $n>100$ in \cref{sec:experiments}, the memory of a single GPU would be well exhausted. In this scenario, the objective in \cref{eq:time_likelihood_ordered} is attractive because it decomposes over $\cE$, so that during optimization we can obtain an unbiased approximation of the gradient by only computing the logits for a randomly drawn subset of $\cE$. Specifically, in our implementation we optimize the likelihood of observed events $q_{e_j}(t_j \mid \cH_{t_{j-1}})$ in full, while subsampling $K < |\cE|$ codes for the log-survival terms $\log(1-F_{e}[t_j \mid \cH_{t_{j-1}}])$ of \cref{eq:time_likelihood_ordered} and rescaling this part of the loss by $|\cE| / K$.
Note that this strategy can be applied due to the competing events representation, since likelihoods for other representations such as the logits of the raw joint distribution $P(T_{\rmnext}, E_{\rmnext})$ do not decompose similarly. Lastly, our experiments use a discretized timeline It is also worth noting that while our experiments use a discretized timeline where it is striaghtforward to calculate the CDF $F_e$. But continuous distributions such as mixture densities \citep{han2022survival} can also be used without implementing integration, via an unbiased gradient estimator (\cref{app:proof}). \\[2pt]
\textbf{Interventions at inference time and supporting multiple orderings.} To apply an intervention on a fitted model $q(\cdot; \theta)$, we can manually set the time $T_a$ to a value $t+\delta$ and follow the min-time sampling procedure to estimate queries of the form ``what if we treat at time $t+\delta$?''. More generally, replacing $q_a(\cdot; \theta)$ with a closed-form alternative, as we do in our experiments, is straightforward. 

Our implementation trains a shared transformer representation and a separate linear prediction head $\theta_e$ for each $e\in{\cE}$. An important architectural consideration is how to adjust our model to an ordering $\prec$ chosen at inference time. To this end we specify two methods. \textbf{\emph{(i) Architecture based.}} The method we use in \cref{sec:experiments} draws random permutations on $\cE$ during training, embeds the corresponding ordering $\prec$ as prefix tokens at the start of each trajectory using cross-attention with a small set of learned query vectors. During pretraining we optimize the likelihood in \cref{eq:time_likelihood_ordered} according to these drawn orderings and learn a model that handles arbitrary orderings at inference time.
\Cref{fig:transformer_with_order} in \cref{app:simulation_and_baselines} describes this architecture.
\textbf{\emph{(ii) Representation conversion.}} \Cref{app:proof} gives an $O(|\cT|\times|\cE|)$ procedure that converts $P(T_\rmnext,E_\rmnext;\theta)$ to a competing events representation under a desired $\prec$, trading a simpler model for computation at inference time. Our experiments show that the architectural solution is stable for the problem we study. \\ [2pt]
\textbf{Additional features and interventions on what to do.} As pointed out in the introduction, it is often desired to intervene on \emph{what} to do and not just when to do it. That is, intervening on features of the event, such as the dosage of a drug. To this end we include additional features $z_j\in{\bbR}$ for each event $(t_j, e_j)$, so the trajectories are composed of triplets $\{(t_j, e_j, z_j)\}_{j=1}^{n}$. Then each event with a feature $z_j$ is encoded by 2 items in the sequence, the first represents $(t_j, e_j)$, and the second encodes $z_j$. That is, the prediction of $z_j$ aims to simulate the distribution $P(Z_{\mathrm{next}} \vert \cH_t, t_{\mathrm{next}},e_{\mathrm{next}})$.

To conclude, \cref{alg:CEM_sampling} in \cref{app:simulation_and_baselines} gives the full pseudo-code for training, sampling and effect estimation, including the ordering from \cref{sec:discrete_ties} and additional numerical features.

\subsection{Identifiability of Causal Estimands}
\label{sec:identifiability}
In most real-world settings we do not observe all events relevant to an estimation problem; for example, treatments may depend on a patient's appearance, which is not recorded. We therefore extend the observed types $\cE$ with unobserved types $\cU$, whose trajectories we denote by $\cH^{\cU}$, so that clocks may depend on them, $q_e(T_e\mid\cH_t,\cH^{\cU}_t)$, while the \gls{cem} we fit learns the marginal distribution over $\cE$. The events of type $e$ in a trajectory $\cH$ are denoted $\cH^e$.

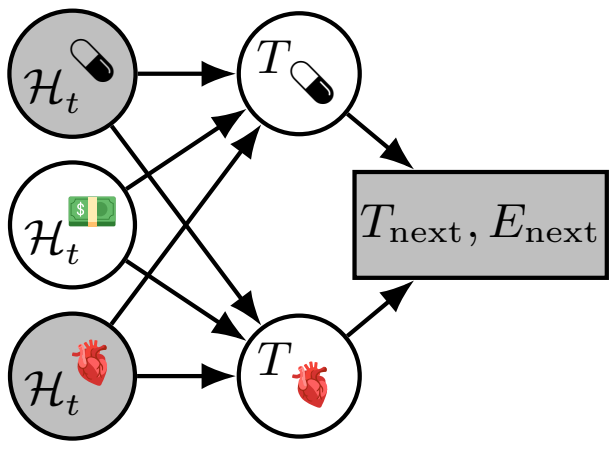
\begin{wrapfigure}{r}{0.31\textwidth}
\vspace{-10pt}
\begin{tikzpicture}[
  >=Latex,
  thick,
  circ/.style={circle, draw, minimum size=0.8cm, inner sep=0pt},
  circobs/.style={circle, draw, minimum size=0.8cm, inner sep=0pt, fill=gray!50!},
  box/.style={rectangle, draw, minimum height=0.7cm, minimum width=1.6cm, inner sep=1pt, fill=gray!50!},
  every node/.style={font=\small}
]
 
\node[circ] (H1) at (0,0) {$\mathcal{H}^{\text{\footnotesize{\emoji{dollar-banknote}}}}_t$};

\node[circobs] (H2) at (0,-1.) {$\mathcal{H}^{\text{\footnotesize{\emoji{anatomical-heart}}}}_t$};

\node[circobs] (H3) at (0,1.) {$\mathcal{H}^{\text{\monomode\footnotesize\emoji{pill}}}_t$};
 
\node[circ] (T1) at (1.5, 1.) {$T_{\text{\monomode\footnotesize\emoji{pill}}}$};
\node[circ] (T3) at (1.5,-1.) {$T_{\text{\footnotesize{\emoji{anatomical-heart}}}}$};
 
\node[box] (O) at (2.7,0) {$T_{\rmnext}, E_{\rmnext}$};
 
---------- T label + subscript icon + arrows, per node ----------
Replace the three file names below with your uploaded icons
(keep them square for best alignment).
\foreach \i/\icon/\scalei in {1/{figures/treatment_emoji.pdf}/{0.23}, 3/{figures/mi_emoji}/{0.13}} {
  \draw[->] (H1)  -- (T\i);
  \draw[->] (H2)  -- (T\i);
  \draw[->] (H3)  -- (T\i);
  \draw[->] (T\i) -- (O);
}

 
\end{tikzpicture}
\caption{Example of unobserved confounding that violates the identifiability conditions in \cref{ass:identifiability}. Gray nodes are observed, white nodes are not.}
\label{fig:unobesrved_confounding}
\vspace{-10pt}
\end{wrapfigure}
Since the \gls{cem} learns a marginal distribution, it may produce an incorrect estimate of the causal effect. Here we specify conditions under which \glspl{cem} do recover the correct effect. These were developed in \citet{roysland2022graphical, didelez2008graphical} and are essentially a generalization of no-unobserved-confounding, or more precisely of sequential exchangeability \citep{hernan2010causal} to timing effects.
Unobserved confounders are unobserved events whose history affects the future times of both the treatment and the outcome. Looking back at our example of statin treatment to prevent MI, these are events that affect the timing of both the outcome $y=\raisebox{-0.06em}{\text{\footnotesize\emoji{anatomical-heart}}}$ and $a=\raisebox{-0.06em}{\text{\monomode\footnotesize\emoji{pill}}}$. Let $f(\cH)=f(\cH^y)$ denote the time an MI occurs in trajectory $\cH$, and consider an intervention on $a$ (as in \cref{def:intervention}).\footnote{Formally, with unobserved events $\cU$, \cref{def:intervention} should be modified so an intervention replaces $q_{a}(T_a \mid \cH_{t}, \cH^u_t)$ and not $q_{a}(T_a \mid \cH_{t})$.} One example of such a confounding event is a patient's past salary, $u=\raisebox{-0.06em}{\text{\colormode\footnotesize\emoji{dollar-banknote}}}$. It affects a patient's financial means to obtain medication, and also affects risk of MI through lifestyle factors such as better nutrition. This is described in \cref{fig:unobesrved_confounding}. Intuitively, if individuals with high salaries are both healthier due to their lifestyle and tend to take the drug more often, then estimation via a model that does not take past salaries into account may attribute the improved outcomes to the drug even though in reality it has a non-significant effect. The assumption below restricts the regimes in which we guarantee correct effect estimation to those where such unobserved confounding is absent. For an unobserved confounder $u$, condition \emph{(i)} roughly says that $u$ holds no information about the treatment $a$, while condition \emph{(ii)} says $u$ does not hold information about the outcome.\footnote{Condition \emph{(ii)} is stated on $\cE\setminus a$ and not just $y$, since under sequential effects, the graph is unrolled and effect of $u$ on $y$ can flow from other sources. Assumptions based on sequential exchangeability \citep{hernan2010causal} can also be phrased.} We additionally assume overlap, $P \gg \tilde{P}$, i.e., that $\tilde{P}$ is absolutely continuous w.r.t $P$.

\begin{restatable}{restatableassum}{identifiabilityassum}
\label{ass:identifiability}
Let $f(\cH)=f(\cH^y)$ where $y\in{\cE}$ is an outcome type. We assume the unobserved processes can be decomposed as $\cU=[u_1,\ldots,u_l]$ such that for each $u_i$, where we denote $\cU_{>i}=[u_{i+1}, \ldots u_l]$, it holds either that \emph{(i)} $q_a(T_a \mid \cH_t, \cH_t^{u_{i}}, \cH_t^{\cU_{>i}}) = q_a(T_a \mid \cH_t, \cH^{\cU_{>i}}_t)$, or \emph{(ii)} $\ceme(T_e \mid \cH_t, \cH_t^{u_{i}}, \cH_t^{\cU_{>i}}) = \ceme(T_e \mid \cH_t, \cH^{\cU_{>i}}_t)$ for all $e\in{\{\cE\setminus{a}\} \cup \cU_{>i}}$.
\end{restatable}
\Cref{ass:identifiability} fails in \cref{fig:unobesrved_confounding}: With $\cU=\{\text{\footnotesize\emoji{dollar-banknote}}\}$, (i) requires removing the edge 
$\cH^{\text{\tiny\emoji{dollar-banknote}}}_t \rightarrow T_{\text{\monomode\tiny\emoji{pill}}}$, and (ii) requires removing $\cH^{\text{\colormode\tiny\emoji{dollar-banknote}}}_t \rightarrow T_{\text{\tiny\emoji{anatomical-heart}}}$. 
The ordered traversal of $\cU$ extends this to confounding through sequences of unobserved variables.
Unobserved confounding also makes the $T_e$ dependent given $\cH_t$, so the independent latent times (conditionally on $\cH_t$) that \glspl{cem} learn may be an incorrect world model. 
In Pearl's terminology, it fits a Markovian model \citep[Sec.~1.4.2]{pearl2009causality}, while in reality the data generating process it unlikely to be Markovian w.r.t the observed data. This cannot be verified from observed data since a Markovian model can express any $P(T_\rmnext,E_\rmnext)$,  see \citet{tsiatis1975nonidentifiability} in the context of latent times.
In \cref{app:identifiability} we prove that under \cref{ass:identifiability} the \gls{cem} still gives a correct estimate of $\E_{\tilde P}[f(\cH)\mid\cH_t]$. Its clocks should still be interpreted with care: 
For example, we should not assign the distribution $q_{\text{\tiny\emoji{anatomical-heart}}}(t_{\text{\tiny\emoji{anatomical-heart}}}\mid \cH_t ; \theta)$ a causal interpretation as the probability density that MI occurs at $t_{\text{\tiny\emoji{anatomical-heart}}}$ when all other events are \emph{prevented}. This is because this intervention acts on all $\cE\setminus{\{\text{\footnotesize\emoji{anatomical-heart}}\}}$ at once, and it is unlikely that none of them are confounded with MI. Rather, it is the probability that MI occurs at $t$ given that no other event occurs before it.

\section{Connection to Intensity Based Representation and Related Work} \label{sec:related_work}
\subsection{Interventions on Intensities vs. Interventions on Competing Clocks} \label{sec:intensities}
The intensity $\lambda_e(t)$ is the probability that $e$ occurs at $t$, conditioned on no event occurring beforehand; in discrete time, $\lambda_e(t_\rmnext)=P(t_\rmnext,e)/P(T_\rmnext\geq t_\rmnext)$.
Several works define interventions on time by replacing $\lambda_e\to\tilde\lambda_e$
\citep{lok2008statistical, didelez2008graphical, rytgaard2022continuous, roysland2011martingale, qu2023bellman, schulam2017reliable, wald2025time}.
We would expect this formalism and the \gls{cem} one to coincide: : if $\tilde P$ results from $q_a\to\tilde q_a$, then $\lambda_e=\tilde\lambda_e$ for all $e\neq a$. \\[2pt]
It is important to understand how the two representations relate and what to consider when implementing a model for one or the other.\\ [2pt]
This holds in continuous time without concurrent events (see \cref{lem:continuous_correspondence}), but in discrete time only when $a$ is last under $\prec$.
However, for discretized time it is no longer true. The correspondence only holds when $a$ is last under the ordering $\prec$. Furthermore, when there are concurrent events the interventions on intensities become unintuitive. 
We provide intuition and technical details in \cref{app:semantic_concurrent}, as well as a proof for the following result which states that given a choice of ordering, any intervention in an intensity-based representation can be expressed as a competing-events based intervention.\footnote{No single $q(E_{\rmnext} \mid \vT_{\cE})$ gives this correspondence for between interventions on $q_a$ and $\lambda_a$ for all $a\in{\cE}$, see \cref{lem:impossible_ties}.}
\begin{restatable}{restatablethm}{orderedties}
\label{thm:intervention_equiv}
Let $\lambda$ and $\tilde{\lambda}$ be intensities that represent distributions over the next time and event, before and after an intervention on $\lambda_a$. There exists competing event models $q, \tilde{q}$ and ordering $\prec$ under which the models induce the same distributions as $\lambda, \tilde{\lambda}$ respectively, and $q_{e} = \tilde{q}_{e} \: \forall e\neq a$.
\end{restatable}

\textbf{Implementation considerations.} In practice, sampling from intensity-based models in continuous time requires algorithms such as thinning \citep{lewis1979simulation}, which are non-standard in autoregressive models, and their normalization does not allow the unbiased subsampling of event types that we use for \glspl{cem} (see \cref{sec:architecture}).
\subsection{Related Work}

\textbf{Neural Temporal Point Processes and Predicting Next Times.} Many generative models for irregular time series neither implement interventions nor handle concurrent events. Neural Hawkes processes \citep{mei2017neural} and recent foundation models \citep{shmatko2025learning, steinberg2023motor} parameterize intensities $\lambda_e$ directly, requiring non-standard sampling such as thinning \citep{lewis1979simulation} and assuming continuous time where concurrent events have probability zero.
Intensity-free models \citep{shchur2019intensity} learn $P(T_{\rmnext} \mid \cH_t; \theta)$ instead, which is common in recent transformer-based healthcare models \citep{mcdermott2023event, song2024trajgpt, yang2023transformehr, labach2023duett, hill2023chiron, pang2024cehr, renc2024zero}. However, as discussed in \cref{sec:formalism}, this governs the next time for an event of \emph{any} type, making it \emph{unclear how to implement an intervention} on treatment timing.

\textbf{Interventions on Time.} The formalism of interventions on intensities of events was developed in \citep{lok2008statistical, didelez2008graphical}, with subsequent statistical tools including targeted estimators \citep{rytgaard2022continuous, nie2021learning} and neural approaches \citep{vanderschueren2023accounting, hess2025stabilized}. Most neural solutions condition on history $\cH_{t_0}$ up to some time $t_0$ and specify a static intervention for all future treatments (e.g., what if we treat in two months, regardless of what happens in the interim). By contrast, the interventions we consider are \emph{dynamic}: they depend on $\cH_t$ up to the treatment time (e.g., treating sooner if the condition worsens) and are often called \emph{policies}. 

\textbf{Off-policy Evaluation and Model Based RL.} Effect estimation of policies from observational data is studied as \gls{ope} \citep{uehara2025review, oberst2019counterfactual}, predominantly on regularly-spaced timelines. 
Interventions on \emph{when} to act that arise naturally in the irregularly sampled data we consider, require time to be part of the policy. Some RL work explores this in online settings \citep{upadhyay2018deep, qu2023bellman}. In the off-policy setting, the closest work is \citet{wald2025time}, who fit a value function for a specific policy and outcome. \glspl{cem} instead provide a world model, enabling evaluation of multiple policies and outcomes without retraining.

\section{Experiments} \label{sec:experiments}
Evaluating causal estimators requires simulators to provide ground truth interventional outcomes. To this end, we work with a commonly used tumor growth simulator \citep{Bica2020Estimating, seedat2022continuous, vanderschueren2023accounting, hess2025stabilized} to do off-policy evaluation. \glspl{cem} are also distribution estimators, and the correctness of any causal estimate obtained with them relies on how well they learn the data distribution. This property can be evaluated on real-world observational data; therefore we use risk prediction tasks on MIMIC-IV.
\subsection{Datasets and Methods}
The cancer simulator has $N=10{,}000$ trajectories and $|\cE|=4$ (OPE task), and MIMIC-IV has $N=246{,}773$ and $|\cE|=83{,}065$ (risk prediction).
We use the MEDS standard and MEDS-torch package \citep{arnrich2024medical, oufattole2024medstorch}, a suite of tools to process event streams of the form $(t, e, z)$. Performance of baseline methods on the MIMIC-IV tasks is also obtained from the package.
\textbf{\emph{(i) Tumor volume simulator.}} The simulated dataset comes from a pharmacokinetic model of tumor growth in cancer \citep{geng2017prediction, Bica2020Estimating}. This setting was adapted in prior works to study effect estimation with irregularly sampled times, yet with non-dynamic policies.
We describe the task for this experiment and give the details of the simulation environment in \cref{app:simulation_and_baselines}. The simulator works in discrete time $t\in{[T]}$ where $T=20$, and irregular event times are induced by the tumor volume being unobserved at most times. We have $\cE=\{\mathrm{x}, \mathrm{a}_{\text{chemo}}, \mathrm{a}_{\text{radio}}\}$ and another static feature corresponding to the type of patient, where the mark $z_t\in{\mathbb{R}}_+$ for $\mathrm{x}$ is the tumor volume. The volume is observed with probability $\sigma((\bar{z}_{t-d:t-1} / d_{\mathrm{max}}) - 1.5)$, where $\bar{z}_{t-d:t-1}$ is the average (potentially unobserved) tumor volume over the last $d$ time steps, and $d_{\mathrm{max}}$ is the maximum considered volume. The treatments are radiotherapy, chemotherapy, or combined therapy when the two events are concurrent. Treatment policies are determined by two parameters $(\gamma, \beta)$, where each type of treatment is assigned with probability $\sigma(\gamma( x_{\mathrm{last}} - \beta) + t-t_{\mathrm{last}})$. Here, $x_{\mathrm{last}}$ is the last observed volume and $t_{\mathrm{last}}$ is the time of the last treatment. $\beta$ controls how often treatments are applied, while $\gamma$ controls the dependence of treatment assignment on tumor volume. \textbf{The task} is to predict tumor volume at time $T$ given the history $\cH_t$, if for times greater than $t$, the patient will be treated with a policy of interest $(\gamma, \beta)_{\mathrm{int}}$.
\textbf{\emph{(ii) MIMIC-IV}}\citep{johnson2020mimic}\textbf{\emph.} We extract the dataset into MEDS format, which contains trajectories of medical event codes (labs, prescriptions, admissions etc.), their timestamps, and associated numerical values. Each trajectory corresponds to a patient. Following \citet{oufattole2024medstorch}, we filter trajectories with fewer than $10$ events and remove codes that appear in fewer than $10,000$ patients. We discretize time differences between events into $74$ bins based on quantiles. \glspl{cem} are pretrained with next-event prediction on these trajectories. \textbf{The tasks} we evaluate are medical risk prediction tasks, including in-hospital, ICU, and post-discharge mortality prediction, as well as 30-day hospital readmission. \\[2pt]
\textbf{Architecture.} We implement CEMs by modifying a decoder-only transformer based on GPT-2. Token dimensions and number of layers vary between the two datasets, but we use the same backbone for all methods within the same dataset. For \glspl{cem} we make the modifications described in \cref{sec:architecture}: $|\cE|$ prediction heads are introduced for the latent times $T_e$; each head is a rank-8 matrix multiplication of the last-layer representation. In MIMIC-IV, we subsample event types from $\cE$ during optimization with $K=1024$. We provide additional details about the implementation in \cref{app:additional_mimic}. \\[2pt]
\textbf{Baselines and metrics.}  \emph{Cancer simulator.} We compare \glspl{cem} to $3$ methods: Empirical Risk Minimization / Monte-Carlo (ERM/MC) predicts the final volume from each prefix in the series, ignoring the intervention on the treatment policy used at evaluation; FQE \citep{le2019batch} performs dynamic programming in discrete time; EDQ \citep{wald2025time} is a similar method but designed to handle interventions on time and irregularly sampled events. \Cref{app:simulation_and_baselines} describes the methods in more detail. For evaluation, we set fixed prediction times $t_1, \ldots, t_k$ in $[0,T]$, take each trajectory from the test set, and let the models predict the volume at time $T$ from the history $\cH_{t_i}$ for $i\in{[k]}$. For \glspl{cem}, prediction is made by generating $10$ trajectories and averaging the volume estimate they produce at time $T$. We summarize the errors by taking the normalized RMSE over all test trajectories and time steps. \emph{MIMIC-IV.} We compare finetuning a pretrained \gls{cem} against several pretraining baselines. These include two contrastive learning approaches, OCP \citep{jeong2023event} and EBCL \citep{agrawal2022leveraging}, as well as two forecasting based methods: Value forecasting \citep{tipirneni2022self} and auto-regression (AR).\footnote{Value forecasting encodes one time window and predicts the codes and values in the next. AR predicts the next event's code, value, and time given the prefix, with separate prediction heads.} We also include a supervised model trained on the same architecture, implemented and evaluated by \citet{oufattole2024medstorch}. We use the MEDS-torch repository to train our model with the same backbone and pipeline as the baselines. In supervised tasks, CEMs are fine-tuned with a single prediction head identical to the baselines.

\begin{table*}[t]
    \raggedright
    \caption{\textbf{\emph{(a)}} NRMSE for tumor growth simulation. \emph{Top table:} \glspl{cem}, EDQ and a direct forecasting model are comparable under the observational policy they are trained on. Under an intervention, \gls{cem} is more stable than the baselines. \emph{Bottom table:} Estimation for \glspl{cem} is inaccurate when intervening incorrectly, or encoding a wrong order for tie breaking. \textbf{\emph{(b)}} AUROC for medical risk prediction tasks, comparing finetuning under pretraining methods and a supervised model.}
    \begin{minipage}[t]{0.49\textwidth}
    \centering   \resizebox{1.0\textwidth}{!}{
\begin{tabular}{c cccc}
\toprule
 $(\gamma, \beta)_{\mathrm{obs}}$ & ERM / MC &  FQE & EDQ & CEM \\
 \cmidrule(lr){2-5}
 
 & \multicolumn{4}{c}{$(\gamma, \beta)_{\mathrm{int}} = (6, 0.5)$} \\
 ${\color{blue} (6, 0.5) }$  & \meanstdbest{0.180}{0.017} & \meanstd{0.560}{0.021}  & \meanstdbest{0.204}{0.013} & \meanstdbest{0.189}{0.009} \\
${\color{red}(10, 0.75)} $ & \meanstd{0.327}{0.015} & \meanstd{0.707}{0.017} & \meanstd{0.262}{0.017} & \meanstdbest{0.184}{0.011}  \\
\midrule
& \multicolumn{4}{c}{CEM ablations} \\
\cmidrule(lr){2-5}
& \multicolumn{2}{c}{Wrong policy $(6, 0.75)$} & \multicolumn{2}{c}{Wrong tie break} \\
\cmidrule(lr){2-3} \cmidrule(lr){4-5}
${\color{red}(10, 0.75)}$
& \multicolumn{2}{c}{\meanstd{0.228}{0.010}}
& \multicolumn{2}{c}{\meanstd{0.584}{0.015}} \\
\bottomrule

\end{tabular} 
}

    \vspace{2pt}
    {\small (a)}
\label{tbl:results_cancer_sim2}
    \end{minipage}
    \begin{minipage}[t]{0.5\textwidth}
        \centering        \centering
\small
\resizebox{1.0\textwidth}{!}{\begin{tabular}{lcccc}
\toprule
Method & Hosp & ICU & Discharge & Readmission \\
\midrule
OCP   & \meanstd{87.3}{0.4}     & \meanstd{75.8}{0.4}     & \meanstd{85.6}{0.1}     & \meanstd{71.5}{0.2} \\
EBCL  & \meanstd{86.5}{0.2}     & \meanstd{77.4}{0.7}     & \meanstd{85.6}{0.1}     & \meanstd{71.8}{0.1} \\
AR    & \meanstd{74.0}{0.6}     & \meanstd{65.1}{2.2}     & \meanstd{76.0}{1.8}     & \meanstd{64.4}{0.5} \\
Value & \meanstdbest{88.2}{0.1} & \meanstd{77.3}{0.8}     & \meanstd{86.2}{0.1}     & \meanstd{72.1}{0.1} \\
Super.& \meanstd{87.1}{0.9}     & \meanstd{77.4}{1.1}     & \meanstd{85.4}{0.2}     & \meanstd{71.5}{0.2} \\
CEM   & \meanstd{86.6}{0.1}     & \meanstdbest{79.4}{0.3} & \meanstdbest{86.6}{0.1} & \meanstdbest{73.1}{0.1} \\
\bottomrule
\end{tabular}}

        \\[2pt]
        {\small (b)}
        
    \label{tbl:results_mimic}
    \end{minipage}
    \vspace{-10pt}
\end{table*}

\subsection{Results}
\Cref{tbl:results_cancer_sim2}(a) reports the results on the tumor growth simulator. The first row of the top table evaluates models trained on data generated with the policy $(\gamma, \beta)_{\mathrm{obs}}=(6, 0.5)$ and tested on trajectories generated with the same policy. In this case, $(\gamma, \beta)_{\mathrm{obs}}=(\gamma, \beta)_{\mathrm{int}}$, i.e., $P=\tilde{P}$. The methods achieve similar errors indicating comparable predictive performance under their training distribution, except for FQE where gradients do not propagate the errors efficiently from the label at the end of the trajectory to set predictions in the beginning.  In the second row, we keep $(\gamma, \beta)_{\mathrm{int}}$ fixed but train the model on trajectories generated under a different behavior policy $(\gamma, \beta)_{\mathrm{obs}} = {\color{red}(10, 0.75)}$. FQE and EDQ are provided with the policy $(\gamma, \beta)_{\mathrm{int}}$ during training and account for the shift via dynamic programming.
\gls{cem} receives the new policy at test-time and generates data using it, whereas ERM/MC directly outputs its prediction without accounting for the policy shift. As expected, \glspl{cem} achieve a similar error to the models trained on data from $(\gamma, \beta)_{\mathrm{int}}$, while ERM/MC sees a considerably higher error. FQE underperforms again for similar reasons, while EDQ achieves the second-best performance. The bottom table shows two ablations: (i) plugging an incorrect policy into the \gls{cem} (changing $\gamma$ but not $\beta$), and (ii) mishandling tied events by randomizing the order of tokens for tied events during training without encoding the tie-breaking order. Both ablations increase error relative to the correctly specified model. \Cref{app:simulation_and_baselines} has additional results for \glspl{cem} on other policies and a breakdown of prediction errors as a function of the prediction time $t_k$. \\[2pt]
\Cref{tbl:results_mimic}(b) presents finetuning results on MIMIC-IV. Value forecasting performs best for in-hospital mortality prediction, while \glspl{cem} achieve the highest AUROC on the remaining tasks.
These results demonstrate that CEMs provide an effective parameterization for modeling interventions while learning representations useful for downstream tasks. \\[2pt]
\textbf{Conclusion.} CEMs are world models for irregularly timed events, in which interventions on when and what to do amount to replacing a single clock. CEMs achieve the highest AUROC on 3 of 4 MIMIC-IV tasks, showing they also learn representations useful for downstream tasks. Limitations, including the identifiability assumptions and the need for validation on real-world effect estimation questions, are discussed in \cref{app:conclusion}.

\section{Conclusion and Limitations} \label{app:conclusion}
We developed Competing Event Models, an autoregressive approach for effect estimation under sequential policies in irregular time. Drawing from the competing risks literature, CEMs introduce latent time variables for each event type, enabling straightforward interventions on timing while naturally handling concurrent events via an ordering-based solution. Beyond effect estimation, one can also expand our framework to optimize a timing policy under a reward function. Limitations include the standard no-unobserved-confounding assumption required for identifiability, and the need for rigorous validation on real-world effect estimation questions, both important directions for future work. Replacing the identifiability assumptions, or working on larger problems, may change implementation details. For example, in implementing orderings, the solutions presented in \cref{sec:architecture} may not be ideal and other approaches can be considered (like using the conversion procedure to produce conversions between representations w.r.t different orderings and teach a model trained on a single ordering how to convert between them). Although accurate causal effect estimation could support clinical decision-making, deployment without sufficient validation risks reinforcing biases present in observational data or producing unreliable recommendations when applied to settings that differ from training.
\section*{Acknowledgments}
We thank Aahlad Puli and Shalmali Joshi for discussions that helped shape the final version of the paper. We also thank Carmel Pe'er, Raghav Singhal, Mark Goldstein, and Shauli Ravfogel for helpful discussions.

Dr. Yoav Wald is the Ravitz Foundation Faculty Fellow. This work was partly supported by the NIH/NHLBI Award R01HL148248, NSF Award 1922658 NRT-HDR: FUTURE Foundations, Translation, and Responsibility for Data Science, NSF CAREER Award 2145542, ONR N00014-23-1-2634, NIH R01CA296388, NSF 2404476, Optum, the Gates Foundation, and Apple. This work was also supported by the Institute of Information \& Communications Technology Planning \& Evaluation (IITP) with a grant funded by the Ministry of Science and ICT (MSIT) of the Republic of Korea in connection with the Global AI Frontier Lab International Collaborative Research Agreement. (No. RS-2024-00469482 \& RS-2024-00509279).

\bibliography{main}

@book{kalbfleisch2002statistical,
  title={The statistical analysis of failure time data},
  author={Kalbfleisch, John D and Prentice, Ross L},
  year={2002},
  publisher={John Wiley \& Sons}
}

@article{shchur2019intensity,
  title={Intensity-free learning of temporal point processes},
  author={Shchur, Oleksandr and Bilo{\v{s}}, Marin and G{\"u}nnemann, Stephan},
  journal={arXiv preprint arXiv:1909.12127},
  year={2019}
}

@inproceedings{han2022survival,
  title={Survival mixture density networks},
  author={Han, Xintian and Goldstein, Mark and Ranganath, Rajesh},
  booktitle={Machine Learning for Healthcare Conference},
  pages={224--248},
  year={2022},
  organization={PMLR}
}

@article{shchur2021neural,
  title={Neural temporal point processes: A review},
  author={Shchur, Oleksandr and T{\"u}rkmen, Ali Caner and Januschowski, Tim and G{\"u}nnemann, Stephan},
  journal={arXiv preprint arXiv:2104.03528},
  year={2021}
}

@article{mei2017neural,
  title={The neural hawkes process: A neurally self-modulating multivariate point process},
  author={Mei, Hongyuan and Eisner, Jason M},
  journal={Advances in neural information processing systems},
  volume={30},
  year={2017}
}

@inproceedings{qu2023bellman,
  title={Bellman meets hawkes: Model-based reinforcement learning via temporal point processes},
  author={Qu, Chao and Tan, Xiaoyu and Xue, Siqiao and Shi, Xiaoming and Zhang, James and Mei, Hongyuan},
  booktitle={Proceedings of the AAAI Conference on Artificial Intelligence},
  volume={37},
  pages={9543--9551},
  year={2023}
}

@book{crowder2012multivariate,
  title={Multivariate survival analysis and competing risks},
  author={Crowder, Martin J},
  year={2012},
  publisher={CRC Press}
}

@article{tsiatis1975nonidentifiability,
  title={A nonidentifiability aspect of the problem of competing risks.},
  author={Tsiatis, Anastasios},
  journal={Proceedings of the National Academy of Sciences},
  volume={72},
  number={1},
  pages={20--22},
  year={1975}
}

@article{mcdermott2023event,
  title={Event Stream GPT: a data pre-processing and modeling library for generative, pre-trained transformers over continuous-time sequences of complex events},
  author={McDermott, Matthew and Nestor, Bret and Argaw, Peniel and Kohane, Isaac S},
  journal={Advances in Neural Information Processing Systems},
  volume={36},
  pages={24322--24334},
  year={2023}
}

@article{song2024trajgpt,
  title={TrajGPT: Irregular Time-Series Representation Learning for Health Trajectory Analysis},
  author={Song, Ziyang and Lu, Qingcheng and Zhu, He and Buckeridge, David and Li, Yue},
  journal={arXiv preprint arXiv:2410.02133},
  year={2024}
}

@article{steinberg2023motor,
  title={MOTOR: a time-to-event foundation model for structured medical records},
  author={Steinberg, Ethan and Fries, Jason and Xu, Yizhe and Shah, Nigam},
  journal={arXiv preprint arXiv:2301.03150},
  year={2023}
}

@article{yang2023transformehr,
  title={TransformEHR: transformer-based encoder-decoder generative model to enhance prediction of disease outcomes using electronic health records},
  author={Yang, Zhichao and Mitra, Avijit and Liu, Weisong and Berlowitz, Dan and Yu, Hong},
  journal={Nature communications},
  volume={14},
  number={1},
  pages={7857},
  year={2023},
  publisher={Nature Publishing Group UK London}
}

@inproceedings{labach2023duett,
  title={Duett: dual event time transformer for electronic health records},
  author={Labach, Alex and Pokhrel, Aslesha and Huang, Xiao Shi and Zuberi, Saba and Yi, Seung Eun and Volkovs, Maksims and Poutanen, Tomi and Krishnan, Rahul G},
  booktitle={Machine Learning for Healthcare Conference},
  pages={403--422},
  year={2023},
  organization={PMLR}
}

@article{pang2024cehr,
  title={CEHR-GPT: Generating electronic health records with chronological patient timelines},
  author={Pang, Chao and Jiang, Xinzhuo and Pavinkurve, Nishanth Parameshwar and Kalluri, Krishna S and Minto, Elise L and Patterson, Jason and Zhang, Linying and Hripcsak, George and G{\"u}rsoy, Gamze and Elhadad, No{\'e}mie and others},
  journal={arXiv preprint arXiv:2402.04400},
  year={2024}
}

@inproceedings{hill2023chiron,
  title={CHIRon: A Generative Foundation Model for Structured Sequential Medical Data},
  author={Hill, Brian L and Emami, Melikasadat and Nori, Vijay S and Cordova-Palomera, Aldo and Tillman, Robert E and Halperin, Eran},
  booktitle={Deep Generative Models for Health Workshop NeurIPS 2023},
  year={2023}
}

@article{renc2024zero,
  title={Zero shot health trajectory prediction using transformer},
  author={Renc, Pawel and Jia, Yugang and Samir, Anthony E and Was, Jaroslaw and Li, Quanzheng and Bates, David W and Sitek, Arkadiusz},
  journal={NPJ Digital Medicine},
  volume={7},
  number={1},
  pages={256},
  year={2024},
  publisher={Nature Publishing Group UK London}
}

@article{radford2018improving,
  title={Improving language understanding by generative pre-training},
  author={Radford, Alec and Narasimhan, Karthik and Salimans, Tim and Sutskever, Ilya and others},
  year={2018}
}

@article{rives2021biological,
  title={Biological structure and function emerge from scaling unsupervised learning to 250 million protein sequences},
  author={Rives, Alexander and Meier, Joshua and Sercu, Tom and Goyal, Siddharth and Lin, Zeming and Liu, Jason and Guo, Demi and Ott, Myle and Zitnick, C Lawrence and Ma, Jerry and others},
  journal={Proceedings of the National Academy of Sciences},
  volume={118},
  number={15},
  pages={e2016239118},
  year={2021},
  publisher={National Academy of Sciences}
}

@article{steinberg2021language,
  title={Language models are an effective representation learning technique for electronic health record data},
  author={Steinberg, Ethan and Jung, Ken and Fries, Jason A and Corbin, Conor K and Pfohl, Stephen R and Shah, Nigam H},
  journal={Journal of biomedical informatics},
  volume={113},
  pages={103637},
  year={2021},
  publisher={Elsevier}
}

@article{joshi2025ai,
  title={AI as an intervention: improving clinical outcomes relies on a causal approach to AI development and validation},
  author={Joshi, Shalmali and Urteaga, I{\~n}igo and van Amsterdam, Wouter AC and Hripcsak, George and Elias, Pierre and Recht, Benjamin and Elhadad, No{\'e}mie and Fackler, James and Sendak, Mark P and Wiens, Jenna and others},
  journal={Journal of the American Medical Informatics Association},
  pages={ocae301},
  year={2025},
  publisher={Oxford University Press}
}

@article{chen2021probabilistic,
  title={Probabilistic machine learning for healthcare},
  author={Chen, Irene Y and Joshi, Shalmali and Ghassemi, Marzyeh and Ranganath, Rajesh},
  journal={Annual review of biomedical data science},
  volume={4},
  number={1},
  pages={393--415},
  year={2021},
  publisher={Annual Reviews}
}

@article{van2022decision,
  title={Decision making in cancer: Causal questions require causal answers},
  author={van Amsterdam, Wouter AC and de Jong, Pim A and Verhoeff, Joost JC and Leiner, Tim and Ranganath, Rajesh},
  journal={arXiv preprint arXiv:2209.07397},
  year={2022}
}

@inproceedings{lee2018deephit,
  title={Deephit: A deep learning approach to survival analysis with competing risks},
  author={Lee, Changhee and Zame, William and Yoon, Jinsung and Van Der Schaar, Mihaela},
  booktitle={Proceedings of the AAAI conference on artificial intelligence},
  volume={32},
  year={2018}
}

@inproceedings{wald2025time,
  title={Time After Time: Scalable Effect Estimation for Interventions on When and What to do},
  author={Wald, Yoav and Goldstein, Mark and Efroni, Yonathan and van Amsterdam, Wouter AC and Ranganath, Rajesh},
  booktitle={The Thirteenth International Conference on Learning Representations},
  year={2025}
}

@article{upadhyay2018deep,
  title={Deep reinforcement learning of marked temporal point processes},
  author={Upadhyay, Utkarsh and De, Abir and Gomez Rodriguez, Manuel},
  journal={Advances in neural information processing systems},
  volume={31},
  year={2018}
}

@article{roysland2022graphical,
  title={Graphical criteria for the identification of marginal causal effects in continuous-time survival and event-history analyses},
  author={R{\o}ysland, Kjetil and Ryalen, Paal and Nygaard, Mari and Didelez, Vanessa},
  journal={arXiv preprint arXiv:2202.02311},
  year={2022}
}

@article{roysland2011martingale,
	Author = {Kjetil R{\o}ysland},
	Journal = {Bernoulli},
	Number = {3},
	Pages = {895 -- 915},
	Title = {{A martingale approach to continuous-time marginal structural models}},
    Volume = {17},
    Year = {2011}
}

@article{schulam2017reliable,
  title={Reliable decision support using counterfactual models},
  author={Schulam, Peter and Saria, Suchi},
  journal={Advances in neural information processing systems},
  volume={30},
  year={2017}
}

@article{vanderschueren2023accounting,
  title={Accounting For Informative Sampling When Learning to Forecast Treatment Outcomes Over Time},
  author={Vanderschueren, Toon and Curth, Alicia and Verbeke, Wouter and van der Schaar, Mihaela},
  journal={arXiv preprint arXiv:2306.04255},
  year={2023}
}

@inproceedings{hess2025stabilized,
  title={Stabilized Neural Prediction of Potential Outcomes in Continuous Time},
  author={Hess, Konstantin and Feuerriegel, Stefan},
  booktitle={The Thirteenth International Conference on Learning Representations},
  year={2025}
}

@article{didelez2008graphical,
  title={Graphical models for marked point processes based on local independence},
  author={Didelez, Vanessa},
  journal={Journal of the Royal Statistical Society Series B: Statistical Methodology},
  volume={70},
  number={1},
  pages={245--264},
  year={2008},
  publisher={Oxford University Press}
}

@article{lewis1979simulation,
  title={Simulation of nonhomogeneous Poisson processes by thinning},
  author={Lewis, PA W and Shedler, Gerald S},
  journal={Naval research logistics quarterly},
  volume={26},
  number={3},
  pages={403--413},
  year={1979},
  publisher={Wiley Online Library}
}

@article{seedat2022continuous,
  title={Continuous-time modeling of counterfactual outcomes using neural controlled differential equations},
  author={Seedat, Nabeel and Imrie, Fergus and Bellot, Alexis and Qian, Zhaozhi and van der Schaar, Mihaela},
  journal={arXiv preprint arXiv:2206.08311},
  year={2022}
}

@inproceedings{melnychuk2022causal,
  title={Causal transformer for estimating counterfactual outcomes},
  author={Melnychuk, Valentyn and Frauen, Dennis and Feuerriegel, Stefan},
  booktitle={International Conference on Machine Learning},
  pages={15293--15329},
  year={2022},
  organization={PMLR}
}

@inproceedings{Bica2020Estimating,
title={Estimating counterfactual treatment outcomes over time through adversarially balanced representations},
author={Ioana Bica and Ahmed M Alaa and James Jordon and Mihaela van der Schaar},
booktitle={International Conference on Learning Representations},
year={2020},
url={https://openreview.net/forum?id=BJg866NFvB}
}

@inproceedings{le2019batch,
  title={Batch policy learning under constraints},
  author={Le, Hoang and Voloshin, Cameron and Yue, Yisong},
  booktitle={International Conference on Machine Learning},
  pages={3703--3712},
  year={2019},
  organization={PMLR}
}

@article{geng2017prediction,
  title={Prediction of treatment response for combined chemo-and radiation therapy for non-small cell lung cancer patients using a bio-mathematical model},
  author={Geng, Changran and Paganetti, Harald and Grassberger, Clemens},
  journal={Scientific reports},
  volume={7},
  number={1},
  pages={13542},
  year={2017},
  publisher={Nature Publishing Group UK London}
}

@book{andersen2012statistical,
  title={Statistical models based on counting processes},
  author={Andersen, Per K and Borgan, Ornulf and Gill, Richard D and Keiding, Niels},
  year={2012},
  publisher={Springer Science \& Business Media}
}

@book{daley2003introduction,
  title={An introduction to the theory of point processes: volume I: elementary theory and methods},
  author={Daley, Daryl J and Vere-Jones, David},
  year={2003},
  publisher={Springer}
}

@article{lok2008statistical,
  title={Statistical Modeling of Causal Effects in Continuous Time},
  author={Lok, Judith J},
  journal={The Annals of Statistics},
  pages={1464--1507},
  year={2008},
  publisher={JSTOR}
}

@article{rytgaard2022continuous,
  title={Continuous-time targeted minimum loss-based estimation of intervention-specific mean outcomes},
  author={Rytgaard, Helene C and Gerds, Thomas A and van der Laan, Mark J},
  journal={The Annals of Statistics},
  volume={50},
  number={5},
  pages={2469--2491},
  year={2022},
  publisher={Institute of Mathematical Statistics}
}

@inproceedings{li2021g,
  title={G-net: a recurrent network approach to g-computation for counterfactual prediction under a dynamic treatment regime},
  author={Li, Rui and Hu, Stephanie and Lu, Mingyu and Utsumi, Yuria and Chakraborty, Prithwish and Sow, Daby M and Madan, Piyush and Li, Jun and Ghalwash, Mohamed and Shahn, Zach and others},
  booktitle={Machine Learning for Health},
  pages={282--299},
  year={2021},
  organization={PMLR}
}

@article{uehara2025review,
  title={A review of off-policy evaluation in reinforcement learning},
  author={Uehara, Masatoshi and Shi, Chengchun and Kallus, Nathan},
  journal={Statistical Science},
  year={2025}
}

@article{yu2020mopo,
  title={Mopo: Model-based offline policy optimization},
  author={Yu, Tianhe and Thomas, Garrett and Yu, Lantao and Ermon, Stefano and Zou, James Y and Levine, Sergey and Finn, Chelsea and Ma, Tengyu},
  journal={Advances in Neural Information Processing Systems},
  volume={33},
  pages={14129--14142},
  year={2020}
}

@inproceedings{ranganath2016deep,
  title={Deep survival analysis},
  author={Ranganath, Rajesh and Perotte, Adler and Elhadad, No{\'e}mie and Blei, David},
  booktitle={Machine Learning for Healthcare Conference},
  pages={101--114},
  year={2016},
  organization={PMLR}
}

@inproceedings{miscouridou2018deep,
  title={Deep survival analysis: Nonparametrics and missingness},
  author={Miscouridou, Xenia and Perotte, Adler and Elhadad, No{\'e}mie and Ranganath, Rajesh},
  booktitle={Machine Learning for Healthcare Conference},
  pages={244--256},
  year={2018},
  organization={PMLR}
}

@inproceedings{arnrich2024medical,
  title={Medical event data standard (MEDS): Facilitating machine learning for health},
  author={Arnrich, Bert and Choi, Edward and Fries, Jason Alan and McDermott, Matthew BA and Oh, Jungwoo and Pollard, Tom and Shah, Nigam and Steinberg, Ethan and Wornow, Michael and van de Water, Robin},
  booktitle={ICLR 2024 Workshop on Learning from Time Series For Health},
  pages={03--08},
  year={2024}
}

@article{tipirneni2022self,
  title={Self-supervised transformer for sparse and irregularly sampled multivariate clinical time-series},
  author={Tipirneni, Sindhu and Reddy, Chandan K},
  journal={ACM Transactions on Knowledge Discovery from Data (TKDD)},
  volume={16},
  number={6},
  pages={1--17},
  year={2022},
  publisher={ACM New York, NY}
}

@article{shmatko2025learning,
  title={Learning the natural history of human disease with generative transformers},
  author={Shmatko, Artem and Jung, Alexander Wolfgang and Gaurav, Kumar and Brunak, S{\o}ren and Mortensen, Laust Hvas and Birney, Ewan and Fitzgerald, Tom and Gerstung, Moritz},
  journal={Nature},
  volume={647},
  number={8088},
  pages={248--256},
  year={2025},
  publisher={Nature Publishing Group UK London}
}

@article{nie2021learning,
  title={Learning when-to-treat policies},
  author={Nie, Xinkun and Brunskill, Emma and Wager, Stefan},
  journal={Journal of the American Statistical Association},
  volume={116},
  number={533},
  pages={392--409},
  year={2021},
  publisher={Taylor \& Francis}
}

@inproceedings{oberst2019counterfactual,
  title={Counterfactual off-policy evaluation with gumbel-max structural causal models},
  author={Oberst, Michael and Sontag, David},
  booktitle={International Conference on Machine Learning},
  pages={4881--4890},
  year={2019},
  organization={PMLR}
}

@inproceedings{
oufattole2024medstorch,
title={{MEDS}-torch: An {ML} Pipeline for Inductive Experiments for {EHR} Medical Foundation Models},
author={Nassim Oufattole and Teya Bergamaschi and Pawel Renc and Aleksia Kolo and Matthew B.A. McDermott and Collin Stultz},
booktitle={NeurIPS Workshop on Time Series in the Age of Large Models},
year={2024},
url={https://openreview.net/forum?id=uwnK2LZtjX}
}

@article{johnson2020mimic,
  title={Mimic-iv},
  author={Johnson, Alistair and Bulgarelli, Lucas and Pollard, Tom and Horng, Steven and Celi, Leo Anthony and Mark, Roger},
  journal={PhysioNet. Available online at: https://physionet. org/content/mimiciv/1.0/(accessed August 23, 2021)},
  pages={49--55},
  year={2020}
}

@article{jeong2023event,
  title={Event-based contrastive learning for medical time series},
  author={Jeong, Hyewon and Oufattole, Nassim and Mcdermott, Matthew and Balagopalan, Aparna and Jangeesingh, Bryan and Ghassemi, Marzyeh and Stultz, Collin},
  journal={arXiv preprint arXiv:2312.10308},
  year={2023}
}

@inproceedings{agrawal2022leveraging,
  title={Leveraging time irreversibility with order-contrastive pre-training},
  author={Agrawal, Monica N and Lang, Hunter and Offin, Michael and Gazit, Lior and Sontag, David},
  booktitle={International Conference on Artificial Intelligence and Statistics},
  pages={2330--2353},
  year={2022},
  organization={PMLR}
}

@book{hernan2010causal,
  title={Causal inference},
  author={Hern{\'a}n, Miguel A and Robins, James M},
  year={2010},
  publisher={CRC Boca Raton, FL}
}

@book{pearl2009causality,
  title={Causality},
  author={Pearl, Judea},
  year={2009},
  publisher={Cambridge university press}
}
\bibliographystyle{bibstyle}

\appendix
\counterwithin{equation}{section}
\crefalias{section}{appendix}
\crefalias{subsection}{appendix}

\section{Preliminaries and Notation} \label{app:notation}
\begin{table}[h]
\centering
\caption{Summary of notation used throughout the paper and appendix.}
\label{tab:notation}
\renewcommand{\arraystretch}{1.25}
\begin{tabular}{ll}
\toprule
\textbf{Symbol} & \textbf{Description} \\
\midrule
\multicolumn{2}{l}{\textit{Sets and spaces}} \\
$\cE$ & Set of event types \\
$\overline{\cE} = \cE \cup \{\mathrm{END}\}$ & Event types including sequence-end token \\
$\cT$ & Time set; continuous $[0,T]$ or finite (discretized/binned) \\
$\overline{\cT} = \cT \cup \{\infty\}$ & Extended time set \\
\midrule
\multicolumn{2}{l}{\textit{Sequences and histories}} \\
$\cH = \{(t_k, e_k)\}_{k=1}^{n}$ & Observed trajectory of events \\
$\cH_t = \{(t_k,e_k)\in\cH : t_k \leq t\}$ & History up to time $t$. \\
$\cH^J$ & Restriction of $\cH$ to event types $J \subseteq \cE$ \\
$\cH^u$ & History of unobserved events in $\cU$ \\
\midrule
\multicolumn{2}{l}{\textit{Distributions and densities}} \\
$P$ & Observational distribution over event sequences \\
$\tilde{P}$ & Interventional distribution \\
$q_e(T_e \mid \cH_t)$ & Latent timing distribution for event type $e$ \\
$\tilde{q}_a(T_a \mid \cH_t)$ & Interventional timing distribution for event $a$ \\
$q(E_{\rmnext} \mid \vT_{\cE})$ & Tie-breaking / next-event selection distribution \\
$\lambda_e(t \mid \cH_t)$ & Intensity (hazard) of event $e$ at time $t$ \\
$F_e[t \mid \cH_t]$ & CDF of $T_e$ given history $\cH_t$ \\
\midrule
\multicolumn{2}{l}{\textit{Random variables and vectors}} \\
$(T_{\rmnext}, E_{\rmnext})$ & Time and type of the next event \\
$T_e$ & Latent clock / timing variable for event type $e$ \\
$\vT_{\cE} = [T_1,\ldots,T_{|\cE|}]$ & Vector of latent times for all event types \\
$\rvt_{\cE} = [t_1,\ldots,t_{|\cE|}]$ & Realization of $\vT_{\cE}$ \\
\midrule
\multicolumn{2}{l}{\textit{Special distributions (used in proofs)}} \\
$P_{\rvt_{\cE}}$ & Point-mass CEM distribution concentrated on $\rvt_{\cE}$ (discrete $\cT$) \\
$P_{S_{\epsilon}(\rvt_{\cE})}$ & Uniform CEM distribution on $\epsilon$-ball around $\rvt_{\cE}$ (continuous $\cT$) \\
$S_{\epsilon}(\rvt_{\cE})$ & $\epsilon$-ball $\{\rvt'_{\cE} \mid t'_e \in (t_e{-}\epsilon,\, t_e{+}\epsilon)\;\forall e\}$ \\
\midrule
\multicolumn{2}{l}{\textit{Ordering and unobserved events}} \\
$\prec$ & Total ordering over event types in $\cE$ \\
$\mathrm{arg}\min_{\prec}$ & Arg-min with tie-breaking by $\prec$ \\
$\cU$ & Set of unobserved event types \\
\bottomrule
\end{tabular}
\end{table}

A summary of notation used throughout the main paper is given in \cref{tab:notation}. We consider multivariate temporal point processes \citep{daley2003introduction, andersen2012statistical} in two settings: 
\begin{itemize}[leftmargin=0.5cm]
    \item \textbf{Discrete time.} $\cT$ is categorical. For simplicity of exposition it is $\cT = \{0, 1, \ldots , T\}$ or $\cT = \{1, \ldots, T\}$. Time intervals may take values in $\overline{\cT}$, and $P(T_{\rmnext}, E_{\rmnext})$ is supported on $\cE\times \cT \cup (\text{END}, \infty)$. This means $\sum_{t\in{\cT}, e\in{\cE}}{P(T_{\rmnext}, E_{\rmnext})} \leq 1$. For \glspl{cem} in discrete time, we have that $q(E_{\rmnext}=\text{END} \mid \vT_{\cE}=\rvt_{\cE}) = 1$ if and only if $\min_{e} t_e=\infty$. This follows from the axioms we discuss later, see \cref{lem:end_and_infty}.
    \item \textbf{No-concurrent-events.} This is the setting discussed in \cref{sec:axioms} of the main paper. These are processes in continuous time, where time intervals between events take values in $[0, \infty)$ (see e.g. \citep{andersen2012statistical} section II.4 for definitions and eq.~2.4.7 for the intensity and section II.7 for the likelihood), and a single event can occur at a certain time. When $N_e(t)$ is the random variable that counts how many events of type $e$ occur until time $t$, and $N(t) := \sum_e N_e(t)$, then this condition is given by $\lim_{h \downarrow 0}[N(t+h) - N(t)]\in{\{0,1\}}$ for all $t$. Here, our convention for ending the sequence is when an event of type $\text{END}$ occurs. To match the formalism of the discrete time case, we may push-forward the distribution to assign events of type $\text{END}$ time $\infty$.
\end{itemize} 


We will use distributions of the form $P_{\rvt_{\cE}}$ for discrete time or $P_{S_{\epsilon}(\rvt_{\cE})}$ for continuous time, which place all mass on a certain assignment $\rvt_{\cE}$ or uniformly over an $\epsilon$-ball around it respectively.
\begin{definition}
\label{def:point_mass_dist}
    Let $\rvt_{\cE}\in{\cT^{|\cE|}}$, where $\rvt_{\cE} = [t_1, \ldots, t_{|\cE|}]$. When $\cT$ is a finite set, we denote by 
    $P_{\rvt_{\cE}}$ the distribution under \cref{eq:time_factorization} where $\ceme(T_e=t_e)=1 \quad \forall e\in{\cE}$. When $\cT = [0, T]$ we denote $P_{S_{\epsilon}(\rvt_{\cE})}$ as the uniform distribution on 
    $S_{\epsilon}(\rvt_{\cE}) = \{\rvt'_{\cE} \mid t'_{e}\in{(t_e-\epsilon, t_e + \epsilon)}\}$.
\end{definition}
For these distributions, $P_{\rvt_{\cE}}(E_{\rmnext}=e, T_{\rmnext} = t) = p(e \mid \vT_{\cE}=\rvt_{\cE})$, which we write as $p(e \mid \rvt_{\cE})$ for short.

\section{Proofs and Discussions} \label{app:proof}
In this section of the appendix we prove the formal claims in the main paper, and some additional ones to complement a discussion on the details in implementing \glspl{cem} and the motivation behind them.
\subsection{Proofs of axiomatic characterizations}
We begin by proving the axiomatic characterization of $q(E_{\rmnext} \mid \vT_{\cE})$ to choose a minimal time. The axioms are repeated here for convenience.
\cemaxioms*

\begin{restatable}{restatablelem}{endandinf} 
\label{lem:end_and_infty}
A model that satisfies expressivity (\cref{axioms}(b)) must satisfy $q(E_{\rmnext}=e' \mid \vT_{\cE}=\rvt_{\cE}) = 0$ if $t_{e'}=\infty$, and $q(E_{\rmnext} = \text{END} \mid \vT_{\cE}= \rvt_{\cE}) = 1$ if and only if $\min_{e}t_e=\infty$.
\end{restatable}
\begin{proof}
To express $P(E_{\rmnext}=\text{END}\mid \cH_t)=1$, the axiom says we must have $q_{e}(\infty \mid \cH_t) > 0$ for all $e\in{\cE}$. Furthermore, because $\text{END}$ is the only event that can occur next, we must have $q(\text{END}\mid \rvt_{\cE}) = 1$ for any $\rvt_{\cE}$ where $q(\vT_{\cE}=\rvt_{\cE} \mid \cH_t) > 0$. That is because otherwise there is some $e\in{\cE}$ such that $q(e \mid \rvt_{\cE}) > 0$, and consequently $P(E_{\rmnext}=e) \geq q(\rvt_{\cE} \mid \cH_t)q(e \mid \rvt_{\cE}) > 0$. Letting $\rvt^*_{\cE}=[\infty, \ldots, \infty]$, we indeed have $q(\vT_{\cE}=\rvt^*_{\cE} \mid \cH_t) = \prod_{e\in{\cE}}q_e(\infty \mid \cH_t) > 0$ and therefore $q(\text{END} \mid  \rvt^*_{\cE})=1$.

Now, let $\rvt^*_{\cE}$ such that $\min_e t^*_e < \infty$, and $F = \{ e\in{\cE}\: : \: t^*_e < \infty \}$. We need to show that under the axiom, $q(e\in{F} \mid \rvt^*_{\cE}) = 1$. We let $P$ be any distribution such that $P(E_{\rmnext}\in{F}\mid \cH_t)=1$ with full support, i.e. $P(e, s \mid \cH_t) > 0$ for any $e\in{F}$ and $s\in{\cT}$.
\begin{enumerate}
    \item The distribution must be realized by some $\{q_e\}_{e\in{\cE}}$, where $q_e(t_e^*) > 0$ for all $e\in{\cE}$. That is because $q_{e'}(\infty) > 0 $ for $e'\notin {F}$ from the axiom, and also $q_{e}(t^*_{e}) > 0$ for $e\in{F}$ due to the full support of $P$.
    \item Then we have that for $e'\notin{F}$, \begin{align*} 0 = P(E_{\rmnext}=e') = \sum_{\rvt_{\cE}\in{(\cT\cup \infty)^{|\cE|}}}{q(e' \mid \rvt_{\cE})\cdot \prod_{e\in{\cE}}q_e(t_e)} \geq q(e' \mid \rvt^*_{\cE}) \cdot \prod_{e\in{\cE}}q_e(t^*_e).
\end{align*}
Because from the previous item we have that $\prod_{e\in{\cE}}{q_e(t_e^*)} > 0$, we conclude that $q(e' \mid \rvt^*_{\cE})=0$.
\end{enumerate}
For the continuous case, the same proof holds by replacing $P(\vT_{\cE} = \rvt_{\cE}) > 0$ with a requirement for positive measure on neighborhoods of $\rvt_{F}$ (i.e. the vectors restricted to coordinates $e\in{F}$ for which $t_e < T$, and are still $\infty$ at $e\notin{F}$). The conclusion then holds for almost every $\rvt_{\cE}$.
\end{proof}
\minaxiomatic*
\begin{proof}
Consider $P_{\rvt_{\cE}}$ for any $\rvt_{\cE}\in{\overline{\cT}^{|\cE|}}$, assume $t_{\min}:=\min_{e}{t_e} < \infty$ and let $\cE_{\min} = \mathrm{arg}\min_e t_e$. Let $a\notin{\cE_{\min}}$, for an intervention that replaces $q_a$ with $\tilde{q}_a(T_a \mid \cH_t) = \mathbf{1}[T_a=\infty]$, we have that under $\tilde{P}$,
\begin{align*}
    q(e \mid \tilde{\rvt}_{\cE})=\tilde{P}(T_{\rmnext}=t_e, E_{\rmnext}=e) \overset{(a)}{=} P(T_{\rmnext}=t_e, E_{\rmnext}=e) = q(e \mid \rvt_{\cE}) \quad \forall e\in{\cE_{\min}}.
\end{align*}
The first and third equalities hold because $\tilde{P}=P_{\tilde{\rvt}_{\cE}}$ and $P=P_{\rvt_{\cE}}$ are of the form in \cref{def:point_mass_dist}. The second equality is due to \emph{No effect on past}, axiom (a), because the intervention only changed $F_a[s]$ for $s > t_a > t_e$ and thus $\tilde{F}_a[s \mid \cH_t] = F_a[s \mid \cH_t] \quad \forall t_a \geq t_e+1 \geq s \geq t$.

Repeating this for all $a\notin \cE_{\min}$ one after the other, we obtain the vector \[ \tilde{\rvt}_{\cE} = \begin{cases}
t_e & e\in{\cE_{\min}} \\
\infty & e\notin{\cE_{\min}}.
\end{cases} \]
Following the same argument drawn above, we get that $q(e \mid \tilde{\rvt}_{\cE}) = q(e \mid \rvt_{\cE}) ~~ \forall e\in{\cE_{\min}}$. It also holds from \cref{lem:end_and_infty} that $q(e' \mid \tilde{\rvt}_{\cE}) = 0 ~~ \forall e' \in{\cE\cup\text{END} \setminus \cE_{\min}}$.
We conclude that $\sum_{e\in{\cE_{\min}}}{q(e \mid \rvt_{\cE})} = \sum_{e\in{\cE_{\min}}}{q(e \mid \tilde{\rvt}_{\cE})} = 1$, and therefore $q(e' \mid \rvt_{\cE}) = 0 ~~ \forall e'\notin{\cE_{\min}}$, which proves the claim.

For the continuous case, given that $\min_e{t_e} < T$ and $\min_{e\notin{\cE_{\min}}}{t_e - t_{\min}} > 0$ (otherwise the claim is trivial), let $\rvt_{\cE}$ and $0 < \epsilon < |\cE|^{-1} \min_{e\notin{\cE_{\min}}}{t_e - t_{\min}}$. Define the set $S_{\epsilon}(\rvt_{\cE}) = \{\rvt_{\cE}' | t_{e}' \in{[t_e, t_e+\epsilon] }\}$ and consider an intervention $\tilde{q}_a$ that places all mass of the distribution at times later than $T$, which we defined by convention to be equivalent to $\infty$ (here again $a\notin{\cE_{\min}}$). Take a distribution $P_{S_{\epsilon}(\rvt_{\cE})}$ uniform over $S_{\epsilon}(\rvt_{\cE})$, so it holds that
\begin{align*}
q(e \mid \rvt_{\cE}'\in{S_{\epsilon}(\rvt_{\cE})}) &= P_{S_{\epsilon}(\rvt_{\cE})}(e, t\in{[t_{\min} - \epsilon, t_{\min}+\epsilon]}) \\
&= \tilde{P}(e, t\in{[t_{\min}-\epsilon, t_{\min}+\epsilon]}) = q(e\mid \rvt_{\cE}'\in{\tilde{S}_{\epsilon}(\rvt_{\cE})}) \quad \forall e\in{\cE_{\min}},
\end{align*}
where $\tilde{S}_{\epsilon} = \{ \rvt_{\cE}' \mid t'_e\in{[t_e - \epsilon, t_e + \epsilon]} ~ e\neq a,~ t'_a > T\}$. We also have that $q(a \mid \rvt_{\cE}'\in{\tilde{S}_{\epsilon}(\rvt_{\cE})})=0$ because $T_a > T$ under $\tilde{S}_{\epsilon}$. Repeating for all $a\notin{\cE_{\min}}$, the equation above still holds because $|\cE|\cdot \epsilon < \min_{e\notin{\cE_{\min}}}$ and therefore the intervention only affects time larger than $t_{\min}+\epsilon$. This means that all mass of $q(e \mid \rvt_{\cE}'\in{S_{\epsilon}(\rvt_{\cE})})$ must be concentrated on the minimizers of $\rvt_{\cE}$. Because this holds for all $\epsilon$, we conclude that the mass must be concentrated on the minimizers for any epsilon ball around $\rvt_{\cE}$, meaning $q(E_{\rmnext}=e \mid \vT_{\cE}=\rvt_{\cE}) = 0$ for all but a measure zero of time assignments.
\end{proof}
\subsection{Expressivity and Correspondence with Intensities in the No-concurrent-events Setting}\label{app:expressivity_simple}
For multivariate counting processes, their intensities determine the likelihood and distribution of events \citep[Chapter II.7]{andersen2012statistical}. Under our simplifying regularity assumptions, the intensities are defined by $\lambda_{e}(t\mid \cH_t) = \lim_{h\downarrow 0}[N_e(t+h) - N_e(t) = 1 \mid \cH_t]$. 
In the main paper, we claim that \glspl{cem} can express any joint distribution and that interventions in this representation are equivalent to interventions on intensities.  These statements follow from \cref{lem:continuous_correspondence} below. Given the intensities $\{\lambda_e\}_{e\in{\cE}}$ of a process, it constructs a competing events representation with the same likelihood, which proves the expressivity claim. Then given a \gls{cem} $\{q_e\}_{e\in{\cE}}$, we prove an expression of intensity $\lambda_e(t\mid \cH_{t-})$ as a functional of $q_e$. The conclusion from this is that an intervention with $\tilde{q}_a$ results in a distribution $\tilde{P}$ whose intensities $\lambda_e$ for $e\neq a$ must be identical before and after the intervention. 
\begin{restatable}{restatablelem}{contcorrespondence} \label{lem:continuous_correspondence}
Let $\cT=\bbR_{+}$ and consider the distributions $P(T_{\rmnext}, E_{\rmnext}\mid \cH_t)$ such that for all $e\in{\cE}$, $P(T_{\rmnext}, E_{\rmnext}=e \mid  \cH_t)$ is absolutely continuous w.r.t the Lebesgue measure. There is a one-to-one correspondence between competing event representations $\{q_e\}_{e\in{\cE}}$ where the distributions are absolutely continuous w.r.t the Lebesgue measure, and the next event distributions $P(E_{\rmnext}, T_{\rmnext})$.
\end{restatable}
\begin{proof}
We will show that \glspl{cem} are able to express any regular process, and that for a process expressed by a \gls{cem} the intensity $\lambda_e$ is a function only of $\ceme$ and not other latent time distributions. The statement follows from the following steps:
\begin{itemize}[leftmargin=0.5cm]
    \item \emph{All processes can be expressed as a \gls{cem}:} Let $P$ be a regular process and $\{\lambda_e\}_{e\in{\cE}}$ its intensities, then taking  \[ \ceme(T_e=s \mid \cH_t) = \lambda_{e}(s\mid \cH_t, \cH_s=\cH_t)\exp{\left\{-\int_{t}^{s}\lambda_e(u \mid \cH_t, \cH_u=\cH_t) du\right\}}, \]
    we get that the probability density for type $e$ jumping at time $s$, while all the others jumping after that is
    \begin{align*}
        q(T_{\rmnext}=t, E_{\rmnext}=e \mid \cH_t) &= q_e(s \mid \cH_t)\prod_{e'\neq e}{1-F_{e'}}[s \mid \cH_t] \\
        & = \lambda_e(s \mid \cH_t, \cH_s)\exp\left\{ -\int_{t}^{s}\lambda_e(u \mid \cH_t, \cH_u=\cH_t) du \right\} \\
        & \quad \prod_{e' \neq e} \exp\left\{  -\int_{t}^{s}\lambda_{e'}(u \mid \cH_t, \cH_u=\cH_t) du\right\} \\
        & = \lambda_e(s \mid \cH_t)\exp\left\{-\int_{t}^{s} \lambda_{\bullet}(u \mid \cH_t) du \right\}.
    \end{align*}
    Here we used $\lambda_{\bullet}$ to denote $\sum_{e'\in{\cE}}{\lambda_{e'}}$. This coincides with the expression for the density of a regular process \citep[Eq. (7.3.5)]{daley2003introduction}.
    \item \emph{Semantics of interventions.} We have a \gls{cem} $\{\ceme\}_{e\in{\cE}}$ that induces the process $P$ and an intervention that replaces $q_{a}$ with $\tilde{q}_{a}$ to obtain $\tilde{P}$. We will use $Q$ for the joint distribution of a \gls{cem} over $T_1, \ldots, T_{|\cE|}$. If we denote the last jump time before $t$ by $s$, then letting $\cH_{t-}$ be the history up to time $t$ (not including $t$), by definition of intensity
    \begin{align} \label{eq:intensity_cem_transform}
    \lambda_e(t \mid \cH_{t-})&=\lim_{h\rightarrow 0} \frac{1}{h}P(N_e(t+h) - N_e(t) = 1 \mid \cH_{t-}) \nonumber \\
    &= \lim_{h\rightarrow 0}\frac{1}{h} \frac{Q(T_{e} \in{[t, t+h]}, T_1\geq t, T_2\geq t, \ldots, T_{|\cE|}\geq t \mid \cH_s)}{Q(T_1 \geq t, T_2 \geq t, \ldots, T_{|\cE|} \geq t \mid \cH_s)} \nonumber \\
    &= \left. -\frac{\partial \log Q(T_1 \geq t_1, T_2 \geq 2, \ldots, T_{|\cE|} \geq t_{|\cE|} \mid \cH_s)}{\partial t_{e}}\right|_{t_1=\ldots=t_{|\cE|}=t} \nonumber \\
    &= \left. -\frac{\partial \log \prod_{e'\in{\cE}}Q_{e'}(T_{e'} \geq t_e \mid \cH_s)}{\partial t_{e}}\right|_{t_1=\ldots=t_{|\cE|}=t} \nonumber \\
    &= \left. -\frac{\partial \log Q_{e}(T_{e} \geq t_{e} \mid \cH_s)}{\partial t_{e}}\right|_{t_{e}=t}
    \end{align}
    Since $Q_e(T_{e})$ is only a function of $\ceme$ and not $q_{a}$ for any $e\neq a$, we conclude that an intervention on $q_{a}$ cannot change any $\lambda_{e}$ for $e\neq a$.
\end{itemize}
\end{proof}

\subsection{Discussion and claims on discrete time and concurrent events} \label{app:concurrent_discussion}
From this point forward, we focus our claims on discretized timelines where $\cT$ is categorical. Here, it is also helpful to distinguish between settings with concurrent events and without them.
\subsubsection{Discrete time without concurrent events} \label{app:expressivity_discrete}
In this case we consider for simplicity $\cT=\{1,2,\ldots, T\}$, i.e. there is no time $0$ which marks concurrency. Considering \glspl{cem} in this setting, the main difference from the absolutely continuous case is that there is a strictly positive probability that the minimizer of $\vT_{\cE}$ is non-unique. This means that $q(E_{\rmnext} \mid \vT_{\cE})$ must determine how to break ties between minimizers. We make two claims on this:
\begin{enumerate}
    \item Consider interventions $P(\cdot \mid do(\tilde{q}_a(T_a \mid \cH_t)))$ on $a\in{\cE}$. There is no single tie-breaking strategy under which interventions on \emph{each} $a\in{\cE}$ have an intuitive meaning. 
    \item For a specific $a\in{\cE}$, under a tie-breaking strategy where $a$ is never chosen when it is tied for the minimum time, the interventions have intuitive semantics. Specifically, they are synonymous with interventions on the intensity $\lambda_a$ and can express any such intervention. 
\end{enumerate}
The requirement for tie-breaking strategies that change according to the intervened event motivates us to consider orderings $\prec$ . There are two ways to reason about this claim. The first does not appeal to intensities, the second takes interventions on intensities as the correct objects to mimic with competing event representations, and shows the equivalence between interventions in both representations. \\[2pt]
\textbf{Axiomatic claim.} Consider adding the following to \cref{axioms}.
\begin{restatable}{restatableaxiom}{instanteneous_axiom}[No instanteneous effect]
\label{no_instantenous_effect}
If $\tilde{F}_{a}[s\mid \cH_t]=F_{a}[s\mid \cH_t]$ for all $t \leq s \leq t_0$, then $P(E_{\rmnext} = e, T_{\rmnext}=t_0)=\tilde{P}(E_{\rmnext} = e, T_{\rmnext}=t_0)$ for all $e\neq a$.
\end{restatable}
The axiom extends \cref{axioms}(a) to postulate that the effect of a $T_a$ intervention on the probabilities of other events $e \neq a$ cannot be instantaneous. That is, if we only change the distribution of $a$'s clock from time $t_0$ forward, it does not affect the probability of other events occurring at $t_0$ itself. Imagine that $a$ corresponds to prescribing statins, and we ask what happens if no statins are given after $t_0=\text{4 weeks}$ (and up until then we prescribe them as in the observed distribution). So the probability of other events, e.g. MI, to occur \emph{exactly} at 4 weeks should not change, because we ``prevent" people from taking statins at time $t_0$ and for that to make an effect on MI, we have to wait at least one time unit until $t_0+1$. That is, changing $a$'s clock at time $t_0$ can only affect other events at time $t_0+1$.
A similar assumption is also baked into most formulations of counting processes, when stating that intensities are predictable from the filtration $\cH_{t-}$, which in our notation means the history up until time $t$, $t$ not included. \\[2pt]
Let us show that for \cref{no_instantenous_effect} to hold, the action $a$ must not be chosen when $t_a$ it is the non-unique minimizer of $\rvt_{\cE}$ (or in other words, it should only be chosen when $t_a$ is the unique minimizer). Intuitively, the result holds because if an event $a$ can win a tie, then increasing/decreasing $q_a(t_0)$ will decrease/increase the probability of other events $e$ that may lose to $a$ under a tie at $t_0$. If $a$ cannot win a tie, then such a change cannot happen.
\begin{restatable}{restatablelem}{instanteneous_lemma}
Under the causal model in \cref{eq:time_factorization} where $\cT$ is categorical, it holds that:
\begin{enumerate}
    \item A distribution that satisfies \cref{axioms} and \cref{no_instantenous_effect} for interventions on a specific $a\in{\cE}$, the distribution $q(E_{\rmnext} \mid \vT_{\cE})$ must satisfy $q(a \mid \rvt_{\cE}) = \mathbf{1}[a = \mathrm{arg}\min_{e'}{t_{e'}}]$.
    \item There is no single distribution $q(E_{\rmnext} \mid \vT_{\cE})$ that satisfies \cref{axioms} and \cref{no_instantenous_effect} for interventions $\tilde{q}_e$ on all $e\in{\cE}$, i.e. not on a specific $a\in{\cE}$ (and choices of $\{q_e\}_{e\in{\cE}}$).
\end{enumerate}
\end{restatable}
\begin{proof}

The second item, that says no single distribution $q(E_{\rmnext}\mid \vT_{\cE})$ satisfies the axioms for interventions on all $e\in{\cE}$, is an immediate consequence of the first item. This is because if $\rvt_{\cE}$ has non-unique minimizers, say $e_1, e_2$, then to have the interventions on both $e_1, e_2$ satisfy the axioms, the first item says that both must lose the competition (i.e. have probability $0$ of being chosen in $q(E_{\rmnext} = e \mid \vT_{\cE}=\rvt_{\cE})=0$ for $e\in{\{e_1, e_2\}}$). But then no event can win and $q(E_{\rmnext} \mid \vT_{\cE}=\rvt_{\cE})$ is not a distribution. Let's prove the first item.

\Cref{lem:min_axiomatic} tells us that to satisfy \cref{axioms}, the distribution must give $\sum_{e\in{\mathrm{arg}\min{t_e}}}{q(e \mid \rvt_{\cE})} = 1$ for any $\rvt_{\cE}$ that has an entry smaller than $\infty$. Specifically, if $a\notin{\mathrm{arg}\min_e{t_e}}$ then $q(a \mid \rvt_{\cE})=0$, and if $a=\mathrm{arg}\min_e{t_e}$ (i.e. it is the unique minimizer) then $q(a \mid \rvt_{\cE})=1$. It is left to show for the case where $a$ is a non-unique minimizer — let $\tilde{\rvt}_{\cE}$ such that $|\mathrm{arg}\min_e{\tilde{t}_e}| > 1 \Rightarrow q(a \mid \tilde{\rvt}_{\cE}) = 0$.

To this end, let $\tilde{\rvt}_{\cE}$ be a vector of times that satisfy this. Take any $\tilde{t}_a < t_a$ (note that such $t_a$ must exist because $\tilde{t}_a$ is minimal and $\tilde{\rvt}_{\cE}$ has entries smaller than $\infty$) and construct $\rvt_{\cE}$ such that 
\[
t_e =
\begin{cases}
\tilde{t}_e & e \neq a \\
t_a & e = a.
\end{cases}
\]

For $\rvt_{\cE}$ denote $t_{\min} = \min_{e}{t_e}$ and note that $a\notin{\mathrm{arg}\min_e t_e}$. Considering the distribution
$P_{\rvt_{\cE}}$ and intervention $\tilde{q}_a(T_a) = \mathbf{1}[T_a = \min_{e}{t_e}]$.
That is, the intervention shifts $P_{\rvt_\cE}$ to $P_{\tilde{\rvt}_\cE}$. Then from \emph{No instantaneous effect}, we get
\begin{align*}
q(e \mid \tilde{\rvt}_{\cE}) = &\tilde{P}(E_{\rmnext}=e , T_{\rmnext}=t_{\min}) \overset{(\cref{no_instantenous_effect})}{=} \\
&P_{\rvt_{\cE}}(E_{\rmnext}=e, T_{\rmnext}=t_{\min}) = q(e \mid \rvt_{\cE}) \quad \forall e\in{\mathrm{arg}\min_e t_e},
\end{align*}
where the use of the axiom is valid because $F_a[s\mid \cH_t] = \tilde{F}_a[s\mid \cH_t]$ for $t \leq s \leq t_{\min}$. As a consequence we get that $\sum_{e\in{\mathrm{arg}\min_{e}\tilde{t}_e}}{q(e \mid \tilde{\rvt}_{\cE})}=1$, and because $a\notin{\mathrm{arg}\min_{e}t_e}$, we conclude that $q(a \mid \tilde{\rvt}_{\cE})=0$ as we claimed.

\end{proof}
\textbf{Equivalence to interventions on intensities.}
The second method to see that no single tie-breaking technique results is a causal model that satisfies all the axioms for all interventions, is through the relation between interventions on intensities and interventions on latent times.

Intensities in discrete time are defined by $\lambda_e(t_{\rmnext}) = P(t_{\rmnext}, e)/P(T_{\rmnext} \geq t_{\rmnext})$, and we will call the representation $\{\lambda_e\}_{e\in{\cE}}$ the intensity based representation of $P(T_{\rmnext}, E_{\rmnext})$. In continuous time, it is common to define interventions on time as replacing $\lambda_e \rightarrow \tilde{\lambda}_e$, and we can discuss such interventions in discrete time as well.

\textbf{Note:} We can view this as a process where $\lambda(t+1 \mid \cH_t)$ is a distribution over what happens at time $t+1$, conditioned on history up until time $t$. The components of this distribution are $\lambda_e(t+1 \mid \cH_t)$ and there is an added event $\emptyset$ that means nothing happened at time $t+1$. The distributions $\lambda_e(s \mid \cH_t)$ for $s > t+1$ are again the distributions on what happens at time $s$, but conditioned that the event $\emptyset$ occurred at all previous times $t<u<s$. Then the intervention on $\lambda_e$ for $e\neq \emptyset$ shifts mass between $e$ and $\emptyset$.

Seeing that interventions in competing events representations $q_a\rightarrow \tilde{q}_a$ and in intensity based representations $\lambda_a\rightarrow \tilde{\lambda}_a$ are both supposed to describe interventions on time, then we should expect some equivalence between them. Given an intensity based representation $\lambda$ and an intervention $\tilde{\lambda}$ where $\lambda_e = \tilde{\lambda}_e \:\: \forall e\neq a$, we expect there will be two competing event representations $q, \tilde{q}$ where: \emph{(i)} $q, \lambda$ represent the same joint distribution $P(T_{\rmnext}, E_{\rmnext})$ and likewise $\tilde{q}, \tilde{\lambda}$ represent the same $\tilde{P}(T_{\rmnext}, E_{\rmnext})$; \emph{(ii)} $q_e = \tilde{q}_e \:\: \forall e\neq a$. Similarly to our claims with the no-instantaneous-effect axiom, we show that $q(E_{\rmnext} \mid \vT_{\cE})$ needs to be adjusted, according to the event $e\in{\cE}$ that we intervene on. We also show that once we set this distribution so that the intervened event $a\in{\cE}$ never wins a tie, then any intervention on $q_a$ corresponds to a intervention on $\lambda_a$ and any intervention on $\lambda_a$ has an equivalent intervention in a competing-event-representation (specifically, we will take an ordering, see \cref{sec:discrete_ties}, and prove this for orderings where $a$ is last).

First, the following lemma gives a counterexample showing that the tie-breaking strategy $q(E_{\rmnext} \mid \vT_{\cE})$ has to be adjusted to the intervened event $a$.
\begin{restatable}{restatablelem}{impossibleties}
\label{lem:impossible_ties}
There exists a joint distribution $P(T_{\rmnext}, E_{\rmnext})$ with derived intensities $\lambda_{e}$, such that for any
tie-breaking strategy $p_{\mathrm{tie}}$ and \gls{cem} that induce the distribution $P$, interventions on $q_a$ do not coincide with interventions on $\lambda_a$.
\end{restatable}
\begin{proof}
    Consider $|\cT| = 1$ and $\cE = \{1,2\}$ and let $\{\ceme\}_{e\in{\cE}}$ be a \gls{cem} where 
    \[
\begin{array}{|c|c|c|}
\hline
    & t=1 & t=\infty \\
\hline
q_1 &   \alpha  & 1-\alpha          \\
\hline
q_2 & \beta    & 1-\beta          \\
\hline
\end{array}
\]
Note that here a tie breaking strategy can be fully represented by a scalar $\gamma := q(E_{\rmnext}= 1 \mid \vT_{\cE} = [1,1])$ and then the induced joint distribution $P(E_{\rmnext}, T_{\rmnext})$ is
\begin{align} \label{eq:joint_obs}
P(E_{\rmnext}, T_{\rmnext}) = \begin{array}{|c|c|}
\hline
\text{\diagbox{$E_{\mathrm{next}}$}{$T_{\mathrm{next}}$}} & t=1 \\
\hline
1 & \alpha(1-\beta) + \gamma \alpha\beta \\
\hline
2 & \beta(1-\alpha) + (1-\gamma) \alpha\beta \\
\hline
\end{array}
\end{align}
It is easily verified that the probability of no event occurring is $(1-\alpha)(1-\beta)$. In this simple case of a single time slot, the intensity exactly equals the joint probability, i.e. $\lambda_e(1) = P(e, 1)$. Assume w.l.o.g that $\alpha, \beta > 0$ and consider the intervention on $q$ that replaces $\alpha$ by $\alpha/2$, and the one that replaces $\beta$ with $\beta/2$. The joint distributions they induce are:
\begin{align}
\tilde{P}^{1}(E_{\rmnext}, T_{\rmnext}) = \begin{tabular}{|c|c|}
\hline
\diagbox{$E_{\mathrm{next}}$}{$T_{\mathrm{next}}$} & $t=1$ \\
\hline
$1$ & $\alpha/2(1-\beta) + \gamma\alpha\beta / 2$ \\
\hline
$2$ & $\beta(1-\alpha/2) + (1-\gamma)\alpha\beta / 2$\\
\hline
\end{tabular}
\label{eq:joint_intervention1} \\
\: \:
%
\tilde{P}^{2}(E_{\rmnext}, T_{\rmnext}) = \begin{tabular}{|c|c|}
\hline
\diagbox{$E_{\mathrm{next}}$}{$T_{\mathrm{next}}$} & $t=1$ \\
\hline
$1$ & $\alpha(1-\beta/2) + \gamma\alpha\beta / 2$ \\
\hline
$2$ & $\beta/2(1-\alpha) + (1-\gamma)\alpha\beta / 2$\\
\hline
\end{tabular}
\label{eq:joint_intervention2}
\end{align}
Since the first intervention only changes $q_1$ and the second changes $q_2$, we would like the second row of \ref{eq:joint_intervention1} to equal the second row in \ref{eq:joint_obs}. Likewise the first row of \ref{eq:joint_intervention2} should equal the first row of \ref{eq:joint_obs}. These desired properties are expressed by the following two equations being satisfied,
\begin{align*}
\beta(1-\alpha/2) + (1-\gamma)\alpha\beta/2 &= \beta(1-\alpha) + (1-\gamma)\alpha\beta \nonumber \\
\alpha(1-\beta/2) + \gamma\alpha\beta/2 &= \alpha(1-\beta) + \gamma\alpha\beta
\end{align*}
Moving terms that include $\gamma$ to the left hand-side in both equations gives us the following system,
\begin{align*}
\gamma \alpha \beta / 2 &= 0 \nonumber \\
-\gamma\alpha\beta/2 &= -\alpha\beta/2
\end{align*}
Since $\alpha,\beta$ are non-zero positive numbers, we see that the first equation requires $\gamma = 0$ (i.e. event $2$ always wins) and the second requires $\gamma = 1$, hence there is no \gls{cem} where interventions on $q_e$ coincide with those on $\lambda_e$.
\end{proof}

The requirement for $\gamma = 0$ or $\gamma=1$ at the end of the above proof hints at the requirement for the intervened event to always lose a tie. In the next result, under the notation of orderings that we introduce in \cref{sec:discrete_ties} of the main paper, it is shown that when tie-breaking satisfies this requirement, the expected correspondence between intensities and competing events holds indeed. The result is built up of $3$ short claims, the last of which being \cref{thm:intervention_equiv} from the main paper, which shows the equivalence of interventions in both representations as discussed above.

\begin{restatable}{restatablelem}{orderedties2}
\label{lem:ordered_ties}
Let $(q, \lambda)$ and $(\tilde{q}, \tilde{\lambda})$ be representations of a distribution over the next time and event, before and after an intervention on $q_a$ respectively. Further assume that ties in $q,\tilde{q}$ are broken using an ordering $\succ$, then $\lambda_{e} = \tilde{\lambda}_{e} \:\: \forall e \prec a$.
\end{restatable}
\begin{proof}
Let $e\prec a$ and $t\in{\cT}$, transforming $q$ to a joint probability $P(E_{\rmnext}, T_{\rmnext})$ we get that
\begin{align*}
P(e, t) = q_{e}(t) \prod_{e' \prec e}\left[\sum_{k \geq t+1} q_{e'}(k)\right] \prod_{e\prec e'}\left[\sum_{k\geq t}q_{\tilde{e}}(k)\right],
\end{align*}
while the survivor function $S(t)$ is simply the probability that all competing events jumped at time $t$ or later, given by
\begin{align*}
S(t) = \prod_{e'\in{\cE}}{\left[\sum_{k \geq t} q_{e'}(k)\right]}
\end{align*}
Denoting by $\tilde{P}$ and $\tilde{S}$ the corresponding functions under $\tilde{q}$, i.e. post-intervention on $q_a$, we have that:
\begin{align*}
\tilde{\lambda}_{e}(t) = \frac{\tilde{P}(e,t)}{\tilde{S}(t)} & = \frac{\tilde{q}_{e}(t) \prod_{e' \prec e}\left[\sum_{k \geq t+1} \tilde{q}_{e'}(k)\right] \prod_{e\prec e'}\left[\sum_{k\geq t}\tilde{q}_{e'}(k)\right]}{\prod_{e'}{\left[\sum_{k \geq t} \tilde{q}_{e'}(k)\right]}} \\
& = \frac{\tilde{q}_{e}(t)}{\sum_{k\geq t}{\tilde{q}_{e}(t)}}\frac{\prod_{e' \prec e}\left[\sum_{k \geq t+1} \tilde{q}_{e'}(k)\right]}{\prod_{e'\prec e}{\left[\sum_{k \geq t} \tilde{q}_{e'}(k)\right]}} \cdot \frac{\prod_{e \prec e'}\left[\sum_{k \geq t} \tilde{q}_{e'}(k)\right]}{\prod_{e\prec e'}{\left[\sum_{k \geq t} \tilde{q}_{e'}(k)\right]}} \\
&= \frac{q_{e}(t)}{\sum_{k\geq t}{q_{e}(t)}}\frac{\prod_{e' \prec e}\left[\sum_{k \geq t+1} q_{e'}(k)\right]}{\prod_{e'\prec e}{\left[\sum_{k \geq t} q_{e'}(k)\right]}} \cdot \frac{\prod_{e \prec e'}\left[\sum_{k \geq t} q_{e'}(k)\right]}{\prod_{e\prec e'}{\left[\sum_{k \geq t} q_{e'}(k)\right]}} \\
&= \frac{q_{e}(t)\prod_{e' \prec e}\left[\sum_{k \geq t+1} q_{e'}(k)\right]\prod_{e \prec e'}\left[\sum_{k \geq t} q_{e'}(k)\right]}{\prod_{e'}{\left[\sum_{k \geq t} q_{e'}(k)\right]}} = \lambda_{e}(t)
\end{align*}
The third line, where we replace $\tilde{q}$ by $q$ holds because the right item in the multiplication equals $1$ and we write it with densities $q$ instead of $\tilde{q}$, while the left item in the multiplication only contains $\tilde{q}_{e'}$ where $e' \prec e $, i.e. these types $e'$ precede the intervened process since $e' \prec e \prec a$ and thus $e'\neq a$ and $\tilde{q}_{e'} = q_{e'}$. The above equality proves our claim, and we also see that for $e \succ a$ the expression would include the ratio $\sum_{k \geq t+1 }\tilde{q}_a(k) / \sum_{k \geq t }\tilde{q}_a(k)$, which changes under an intervention on $q_a$, hence these intensities are not invariant to the intervention.
\end{proof}

\begin{restatable}{restatablelem}{intensityasq}
\label{lem:intensity_as_q}
Let $(q, \lambda)$ be a representation of a distribution over the next time and event, assume ties in $q$ are broken using an ordering $\succ$ and that $e$ is last in the ordering. Then we have
\begin{align} \label{eq:intensity_identity}
\lambda_a(t) = \left( 1-\sum_{e\neq a} \lambda_a(t) \right) \frac{q_a(t)}{\sum_{t' \geq t} q_{a}(t')}.
\end{align}
\end{restatable}
\begin{proof}
Since $a$ is last in the ordering, we have the following equality:
\begin{align} \label{eq:lambda_t_expression}
\lambda_{a}(t) = \frac{P(a,t)}{S(t)} &= \frac{q_a(t)\prod_{e\neq a}\left[ \sum_{k \geq t+1}{q_{e}(k)} \right]}{\prod_{e\in{\cE}}\left[ \sum_{k \geq t}{q_{e}(k)} \right]} \\
&= \frac{q_a(t)}{ \sum_{k \geq t}{q_{a}(k)} }\cdot\frac{\prod_{e\neq a}\left[ \sum_{k \geq t+1}{q_{e}(k)} \right]}{\prod_{e\neq a}\left[ \sum_{k \geq t}{q_{e}(k)} \nonumber \right]}.
\end{align}
Now we will show that the right item in the resulting multiplication is equal to $1-\sum_{e \neq a}{\lambda_{e}(t)}$. Begin with
\begin{align} \label{eq:one_minus_lambda_exp}
1-\sum_{e \neq a}{\lambda_{e}(t)} &= \frac{S(t) - \sum_{e \neq a}P(e, t)}{S(t)} \\
=& \frac{\prod_{e\in{\cE}}{\sum_{k \geq t} q_{e}(k)} - \sum_{e \neq a}{{q}_{e}(t) \prod_{e' \prec e}\left[\sum_{k \geq t+1} {q}_{e'}(k)\right] \prod_{e\prec e'}\left[\sum_{k\geq t}{q}_{e'}(k)\right]}}{\prod_{e\in{\cE}}{\sum_{k \geq t} q_{e}(k)}} \nonumber \\
=& \frac{\prod_{e \neq a}{\sum_{k \geq t} q_{e}(k)} - \sum_{e \neq a}{{q}_{e}(t) \prod_{e' \prec e}\left[\sum_{k \geq t+1} {q}_{e'}(k)\right] \prod_{\substack{e\prec e', \\ e'\neq a }}\left[\sum_{k\geq t}{q}_{e'}(k)\right]}}{\prod_{e\neq a}{\sum_{k \geq t} q_{e}(k)}}. \nonumber
\end{align}
In the first line we simply switch in the definition of $\lambda_{e}(t)$ in terms of joint probabilities and the survival function. Then in second line we replace it with the latent time distributions. In the third line we pull out the items in the product where $e=a$, note that the equality is correct because $e$ is last in the ordering and therefore the same expression, $\prod_{e\prec e'}[\sum_{k\geq t}q_{e'}(k)]$, appears in all the products when $e'$ takes value $a$. It is left to show that the numerator above equals $\prod_{e \neq a}{\left[ \sum_{k \geq t+1}{q_{e}(k)} \right]}$, then we will plug the entire expression into the one we derived for $\lambda_{a}(t)$ in \cref{eq:intensity_identity} and conclude the proof.
To this end let us assign notations to the event types that correspond to the ordering $\succ$, i.e. $e_1 \prec e_2 \ldots \prec e_{|\cE| - 1}$.\footnote{Here we will have $a=e_{|\cE|}$ since we assumed $e$ is last in the ordering, yet we omit it since we do not use $a$ in the rest of the derivation.} For any ordered set of events we have the following identity:

\begin{align*}
    \prod_{j=1}^{|\cE| - 1}&{\sum_{k \geq t}{q_{e_j}(k)}} - \prod_{j=1}^{|\cE| - 1}{\sum_{k \geq t+1}{q_{e_j}(k)}} \\
    =& \left(q_{e_1}(t) +  \sum_{k \geq t+1}{q_{e_1}(k)}\right)\prod_{j=2}^{|\cE| - 1}{\sum_{k \geq t}{q_{e_j}(k)}}
    - \prod_{j=1}^{|\cE| - 1}{\sum_{k \geq t+1}{q_{e_j}(k)}} \\
    =& \: q_{e_1}(t)\cdot\prod_{j=2}^{|\cE| - 1}{\sum_{k \geq t}{q_{e_j}(k)}} - \left(\sum_{k\geq t+1}{q_{e_1}(k)} \right)\left(\prod_{j=2}^{|\cE|-1}{\sum_{k\geq t}{q_{e_j}(k)}} - \prod_{j=2}^{|\cE|-1}{\sum_{k\geq t+1}{q_{e_j}(k)}} \right).
\end{align*}
The rightmost item in the expression is identical to the expression we began with, but with the starting index on the products raised to $2$. Continuing by induction we get that
\begin{align*}
\prod_{j=1}^{|\cE| - 1}{\sum_{k \geq t}{q_{e_j}(k)}} - \prod_{j=1}^{|\cE| - 1}{\sum_{k \geq t+1}{q_{e_j}(k)}} &= \sum_{j=1}^{|\cE|-1}q_{e_j}(t)\prod_{l=1}^{j-1}\left[ \sum_{k\geq t+1}{q_{e_l}(k)} \right] \prod_{l=j+1}^{|\cE|-1}\left[ \sum_{k\geq t}{q_{e_l}(k)} \right] \\
&= \sum_{e \neq a}{{q}_{e}(t) \prod_{e' \prec e}\left[\sum_{k \geq t+1} {q}_{e'}(k)\right] \prod_{\substack{e\prec e', \\ e'\neq a }}\left[\sum_{k\geq t}{q}_{e'}(k)\right]}
\end{align*}
Plugging this into \cref{eq:one_minus_lambda_exp}, we get
\begin{align*}
1-\sum_{e \neq a}{\lambda_{e}(t)} = \frac{\prod_{e\neq a}\left[ \sum_{k \geq t+1}{q_{e}(k)} \right]}{\prod_{e\neq a}\left[ \sum_{k \geq t}{q_{e}(k)} \nonumber \right]},
\end{align*}
and plugging this into \cref{eq:lambda_t_expression} completes the proof.
\end{proof}

\orderedties*
\begin{proof}
Let $\succ$ be any ordering under which $a$ is last. Note that because $\sum_{e}{\lambda_{e}(t)} \leq 1$ (due to the definition of intensities) we must have $\tilde{\lambda}_a(t) \leq 1-\sum_{e \neq a}{\lambda_e(t)}$. In other words $\tilde{\lambda}_a(t) = c\cdot \left( 1-\sum_{e \neq a}{\lambda_e(t)} \right)$ for some $c\in{[0,1]}$. To conclude the proof, let us construct the transformation from $\lambda$ to $\tilde{\lambda}$.  \\
We initialize $\tilde{q}_a = q_{a}$. For $t=T \dots 1 $ do:
\begin{itemize}
    \item Take the value $c\in{[0,1]}$ for which $\tilde{\lambda}_a(t) = c\cdot\left(1-\sum_{e\neq a}{\lambda_e(t)}\right)$.
    \item Update $\tilde{q}_{a}(t') \leftarrow (1-c)\cdot \tilde{q}_a(t')$ for all $t' > t$.
    \item Update $\tilde{q}_{a}(t) \leftarrow c \cdot \sum_{t' \geq t}{\tilde{q}_{a}(t')}$.
\end{itemize}
The construction only sets $\tilde{q}_a$ and not $\tilde{q}_{e}$ for any $e\neq a$. Therefore from \cref{lem:ordered_ties}, the distribution defined by $\tilde{q}$ has intensities $\tilde{\lambda}_e = \lambda_{e}$ for all $e\neq a$. It is also easy to see that at each step we set $\tilde{q}$ such that $\tilde{q}_a(t) / \sum_{t' \geq t} {\tilde{q}_{a}(t')} = c$, for the appropriate $c$ defined at that step. This relation is kept under the following iterations as we iterate backward in $t=T\ldots 1$, since at the second step $\tilde{q}_a(t')$ are always multiplied by the same scalar for all $t' > t$. From \cref{lem:intensity_as_q} this shows that the intensity of event $a$ in the distribution defined by $\tilde{q}$ is indeed the desired $\tilde{\lambda}_a$ and concludes our proof. 
\end{proof}

\subsubsection{Semantics of interventions under concurrent events}\label{app:semantic_concurrent}
This section discusses the differences that arise between interventions on intensities and those on competing events, when applied to concurrent events. Under a na\"{i}ve solution where $q_J$ or $\lambda_J$ for each $J\subseteq{\cE}$ are added to account for concurrent events, the correspondence of the last section applies as it did there. For efficient implementation, we are interested in interventions when $\cT = \{0, 1, \ldots, T\}$, so $t_{\rmnext}=0$ denotes concurrent events.

When there are concurrent events, intensities also require some tie-breaking-like mechanism, as the competing event representations do. That is because, as we mentioned in \cref{sec:discrete_ties}, autoregressive generation of the event $J=\{e'_1, \ldots, e'_L\}$ can be generated as $(t, e'_1), (0, e'_2), \ldots, (0, e'_L)$ or equivalently as $(t, e'_{\sigma(1)}), (0, e'_{\sigma(2)}), \ldots, (0, e'_{\sigma(L)})$ for some permutation on $[L]$. So again we can consider an ordering, where one event is always generated first between the $L$ items, or some more general stochastic mechanism. Let us start by considering an ordering based strategy like we do for competing events, where one event is always generated before the other.

Intuitively, an intervention on timing should be interpreted as changing \emph{the probability that event $e$ happens at time $s$, conditioned on nothing happening before time $s$}. When we fully formalize this statement, there is an ambiguity with concurrent events: should we condition on any information about what happens at time $s$ itself? \\[2pt]
Without concurrent events, there is no ambiguity, and $\lambda_e(s)$ is exactly this quantity we wish to intervene on. $q_e(s)$ on the other hand, can be described as \emph{the probability that event $e$ happens at time $s$, conditioned on no event $e'\neq e$ happening before time $s$ and no events $e'\prec e$ happening at time $s$ itself.} This differs from $\lambda_e(s)$, in two ways:
\begin{enumerate}
    \item $q_e(s)$ conditions on no event $e'\neq e$ happening before time $s$, whereas $\lambda_e(s)$ also conditions on $e$ itself not happening before time $s$. This changes the normalization of probabilities, so $q_e(\bullet)$ is a distribution over time, while $\lambda_{\bullet}(s)$ is a distribution over event types. This makes little difference for the semantics of interventions, but has some consequences for implementation when we model these quantities.
    \item What matters when we interpret interventions on $q_{e}(s)$, is that it also conditions on $e'\prec e$ not happening at time $s$ itself. Notice that when $e$ is last under $\prec$ then $q_e(s)$ conditions on no events $e'\neq e$ happening in time $s$ itself. This meaning aligns with $\lambda_e(s)$, which explains why \cref{thm:intervention_equiv} holds and the construction uses the last event under $\prec$. We say the quantities align because $\lambda_{\bullet}(s)$ is a distribution over events, which means the occurrence of one event is mutually exclusive from the other. $q_e(s)$ for $e$ last under $\prec$, enforces this mutual exclusivity through conditioning, whereas for $e'\neq e$ this alignment does not happen. \\[2pt]
    \textbf{Conclusion:} When there are no concurrent events, conditioning on $e'\prec e$ not happening at time $s$ can result in unintuitive interventions when $e$ is not last under $\prec$. Vice-versa, under concurrent events interventions on $q_e$ are more intuitive than those on $\lambda_e$, which do not condition on any information about what happens at time $s$. We illustrate this intuition with an example below. We will return to the conclusion after the examples.
\end{enumerate}
It is instructive to consider what happens with two events that are independent, for example, $e_1, e_2$ are prescriptions for statins and prescriptions for antibiotics given for pneumonia (such as Amoxicillin) accordingly. Let us reiterate the example in \cref{lem:impossible_ties}, where we had $\cT=\{1\}$ and write down the probability tables we had there. For a simple illustration, we'll set arbitrary probabilities for $e_1, e_2$, say $0.1$ and $0.3$ accordingly. \\[2pt]
First, the distribution in terms of intensities is equal to the joint probabilities:
\begin{align*}
\lambda_{E_{\rmnext}}(T_{\rmnext}) = P(E_{\rmnext}, T_{\rmnext}) = \begin{array}{|c|c|}
\hline
\text{\diagbox{$E_{\mathrm{next}}$}{$T_{\mathrm{next}}$}} & t=1 \\
\hline
1 & 0.1 \\
\hline
2 & 0.3 \\
\hline
\end{array}
\end{align*}
If we intervene and set $\tilde{\lambda}_{e_1}(1) = 0.2$, then as expected the probability of $e_2$ does not change.
\begin{align*}
\tilde{\lambda}_{E_{\rmnext}}(T_{\rmnext}) = \begin{array}{|c|c|}
\hline
\text{\diagbox{$E_{\mathrm{next}}$}{$T_{\mathrm{next}}$}} & t=1 \\
\hline
1 & 0.2 \\
\hline
2 & 0.3 \\
\hline
\end{array}
\end{align*}
The extra $0.1$ probability mass for $e_1$ is reduced from the probability that nothing happens at the timestep $t=1$. Here, the ``independence'' of $2$ events is their mutual exclusivity. \\[2pt]
Writing the pre-intervention distribution in its competing events representation, under the ordering $e_1 \prec e_2$ we get:
 \[
\begin{array}{|c|c|c|}
\hline
    & t=1 & t=\infty \\
\hline
q_1 &   0.1  & 0.9          \\
\hline
q_2 & 0.3 / (1-0.1)    &  0.7 / (1-0.1) \\
\hline
\end{array}, \begin{array}{|c|c|c|}
\hline
    & t=1 & t=\infty \\
\hline
\tilde{q}_1 &   0.2  & 0.8          \\
\hline
q_2 & 0.3 / (1-0.1)    &  0.7 / (1-0.1) \\
\hline
\end{array} 
\]
Here, raising the probability of $e_1$ to $0.2$ also reduces the probability that $e_2$ wins. The added probability mass is not reduced only from the probability that nothing happens, but also from $e_2$. The corresponding joint probabilities are:
\[
P(E_{\rmnext}, T_{\rmnext}) = \begin{array}{|c|c|}
\hline
\text{\diagbox{$E_{\mathrm{next}}$}{$T_{\mathrm{next}}$}} & t=1 \\
\hline
1 & 0.1 \\
\hline
2 & 0.3 \\
\hline
\end{array}, \tilde{P}(E_{\rmnext}, T_{\rmnext}) = \begin{array}{|c|c|}
\hline
\text{\diagbox{$E_{\mathrm{next}}$}{$T_{\mathrm{next}}$}} & t=1 \\
\hline
1 & 0.2 \\
\hline
2 & 4/15 \\
\hline
\end{array}. 
\]
This is counterintuitive because if we think the two treatments are mechanistically independent, then raising the probability of one should not repress the other. In an autoregressive model, we might retrieve this lost probability mass by conditioning on the first event (which after intervention, will have more $e_1$ events generated) and then perhaps generating $e_2$ events in the next step. But the times of these $e_2$ events will no longer be time $1$ since we do not allow concurrent events.

When concurrent events are allowed, the type of independence that intensities give is not necessarily the one we seek. Here, it is interesting to observe what happens under statistical independence between $e_1$ and $e_2$. Say that each treatment happens at time $t=1$ as before with probabilities $0.1$ and $0.3$, and they are independent, so they co-occur with probability $0.1\cdot 0.3=0.03$. Under an intervention that raises the probability of $e_1$ to $0.2$, we expect the probability of $\{e_1, e_2\}$ occurring at $t=1$ to be $0.2\cdot 0.3=0.06$ To generate the co-occuring event we may need two autoregressive steps. In the competing events representation with ordering $e_1\prec e_2$, the two distributions we need to specify are as follows:
\[
\begin{array}{|c|c|c|c|}
\hline
    & t=0 & t=1 & t=\infty \\
\hline
q_1 & 0 &  0.1  & 0.9 \\
\hline
q_2 & 0 & 0.3 &  0.7 \\
\hline
\end{array}, 
q_2(0 \mid (1, e_1) ) = 0.3
\]
The first distribution just assigns the probability of an event happening at time $t=1$, then if the first event was $e_1$ then according to the ordering, $e_2$ might be generated with it, and this is why we have to specify $q_2(T_2=0 \mid (1, e_1))$. These probabilities full specify the distribution of the first event. It is easy to calculate that the above probabilities indeed express the distribution of interest. Under the intervention on $e_1$, the distributions change intuitively:
\[
\begin{array}{|c|c|c|c|}
\hline
    & t=0 & t=1 & t=\infty \\
\hline
\tilde{q}_1 & 0 &  \boldsymbol{0.2}  & \boldsymbol{0.8} \\
\hline
q_2 & 0 & 0.3 &  0.7 \\
\hline
\end{array}, 
q_2(0 \mid (1, e_1) ) = 0.3.
\]
The probability of co-occuring events is $0.2\cdot 0.3$, while the probabilities for each event (either occurring alone or together with the other) are $0.2$ and $0.3$ respectively. \\[2pt]
Under the intensities representation, the probabilities do not change intuitively. As we mentioned earlier, with concurrent events an ordering for the intensity based representation is also needed. We assume again $e_1$ is always generated before $e_2$, it is easy to show that the intensities-based representation is
\begin{align*}
\lambda_{E_{\rmnext}}(T_{\rmnext}) = \begin{tabular}{|c|c|c|}
\hline
\diagbox{$E_{\mathrm{next}}$}{$T_{\mathrm{next}}$} & $t=0$ & $t=1$ \\
\hline
$1$ & $0$ & $0.1$ \\
\hline
$2$ & $0$ & $0.27$\\
\hline
\end{tabular}, \lambda_{e_2}( T_{2}=0 \mid (1, e_1)) = 0.3.
\end{align*}
Now, under intervention the intensities are
\begin{align*}
\tilde{\lambda}_{E_{\rmnext}}(T_{\rmnext}) = \begin{tabular}{|c|c|c|}
\hline
\diagbox{$E_{\mathrm{next}}$}{$T_{\mathrm{next}}$} & $t=0$ & $t=1$ \\
\hline
$1$ & $0$ & $\boldsymbol{0.2}$ \\
\hline
$2$ & $0$ & $0.27$\\
\hline
\end{tabular}, \lambda_{e_2}( T_{2}=0 \mid (1, e_1)) = 0.3.
\end{align*}
The probability that $e_2$ occurs (either jointly with $e_1$ or not) is $0.27 + 0.2\cdot 0.3 = 0.33$, so the intervention raised it from its original value of $0.3$. Furthermore, the probability of a concurrent event $(\{e_1, e_2\}, 1)$ is $0.2\cdot 0.3 = 0.06$. But the product of probabilities of both events is $0.2 \cdot 0.33 \neq 0.06$, so the intervention on $e_2$ both changed the probability of $e_1$ and created a correlation between the occurrence of the two events. Both these consequences are not intuitive when we think about interventions on independent events. The underlying calculation here is that the intensity is obtained when we divide the joint probability by the survival function $S(t)$, so we in fact condition on no events happening beforehand. For the competing event type intervention (which is arguably more intuitive in this case), we should've set a different survival function for $\lambda_2$, i.e. the probability that no event happened beforehand, and $e_1$ did not jump at $t=1$. But if we do that, then $\lambda_{\bullet}(t)$ will no longer be a distribution over events (with leftover probability that nothing happens). For example, it might sum to more than $1$. Once this is not a distribution, it is also difficult to model it with standard autoregressive transformers.

\textbf{Conclusion.} When events are mutually exclusive in time, interventions on intensities act atomically as we expect: they do not shift probability mass to or from events that are not intervened. Interventions on competing event distributions coincide with intensity interventions only when the intervened event $a\in{\cE}$ never wins a tie. \\[2pt]
When concurrent events are allowed, intensities also require some convention on ordering since the events can be reordered within their concurrent time slot. Then intervening on the intensity representation results in unintuitive effects such as creating correlations between events that are statistically independent. That is, unless we modify the definition of the survival function, and in turn change the normalization properties of $\lambda(t)$, which makes training a model based on such intensities difficult. For interventions on competing events, the position in the ordering determines whether the intervention creates an instantaneous effect (e.g. when it's first in the ordering and \cref{no_instantenous_effect} is not satisfied) vs. not creating it (when it's last and the axiom is satisfied).

\subsection{Transformations between representations}
Since we may wish to be flexible about our assumptions on the instantaneous effects created by interventions, it is helpful to represent the same distribution under a different ordering. Given an ordering $\prec$, there is a simple transformation from any $P(T_{\rmnext}, E_{\rmnext})$ to a competing events representation under ordering $\prec$. We show it below.
\begin{restatable}{restatablelem}{representationtransform}
\label{lem:cem_conversion}
    Let $P(T_{\rmnext}, E_{\rmnext})$ and an ordering $\prec$. Assume w.l.o.g that $e_1\prec e_2 \prec \ldots \prec e_{|\cE|}$. Ordering all tuples $(t, e_j)$ by time $t$, and then by $j$ within each time, let $(t^*,j^*)$ be the first tuple for which $\sum_{t < t^*}\sum_{j}P(t, e_j) \sum_{j\leq j^*}P(t^*, e_j)=1$. 
    \begin{enumerate}
        \item There exists a competing events representation under ordering $\prec$ of $P(T_{\rmnext}, E_{\rmnext})$.
        \item The representation $q_{e_j}(t)$ is unique for all entries where $t<t^*$ or $t=t^* \wedge j\leq j^*$.
\end{enumerate}
\end{restatable}
In short, we can represent any joint distribution, and the representation is unique up to some entries $(t,e)$ where $P(t, e)=0$. The proof is straightforward and given below, and the conclusion from its proof is that the procedure in \cref{alg:joint_to_cem} converts a joint probability table $P(E_{\rmnext}, T_{\rmnext})$ to a competing events representation. As explained in the main paper, this is useful for switching representations at inference time.

\begin{proof}
As explained in the likelihood of \glspl{cem}, \cref{eq:time_likelihood_ordered}, we say $\{q_e\}_{e\in{\cE}}$ is a representation of $P$ when it satisfies for all $t < \infty$ and $e_j\in{\cE}$:
\begin{align} \label{eq:likelihood_again} P(T_{\rmnext}=t, E_{\rmnext}=e_j) = q_{e_j}(t)\prod_{j'=1}^{j-1}\left[ 1-\sum_{k\leq t}q_{e_{j'}}(k) \right] \prod_{j'=j+1}^{|\cE|}\left[ 1-\sum_{k < t}q_{e_{j'}}(k) \right].
\end{align}
Here we took by convention when summing or multiplying on empty sets that for $j=1$ the item $\prod_{i=1}^{j-1}\left[ 1-\sum_{k \leq t}q_{e_{j'}}(k) \right]:= 1$; for $j=|\cE|$ that $\prod_{i=j+1}^{|\cE|}\left[ 1-\sum_{k < t}q_{e_{i}}(k) \right]:= 1$; for $t=0$ that $\sum_{k<t}{q_{e_i}(k)} := 0$. \\[2pt]
We will prove by induction on the order of $t=0\ldots T$ and within each $t$ on the order of events $j=1\ldots|\cE|$. Our claims are that setting
\begin{align} \label{eq:cem_assignment}
q_{e_j}(t) \leftarrow 
        \frac{P(T_{\mathrm{next}} = t, E_{\mathrm{next}} = e_j)}
        {
        \prod^{j-1}_{i=1}
        \Bigl[1 - \sum_{k \le t} q_{e_i}(k)\Bigr]
        \prod^{|\cE|}_{i=j+1}
        \Bigl[1 - \sum_{k < t} q_{e_i}(k)\Bigr]
        },
\end{align}
sequentially on the order we set above, then:
\begin{itemize}
    \item \emph{(a)} $1-\sum_{k\leq t} q_{e_j}(k) > 0$ for all $t\leq t^*$ and $j < j^*$ and \emph{(b)} $1-\sum_{k < t} q_{e_j}(k) > 0$ for all $t<t^*$ and $j \geq j^*$.
    \item The obtained $\{q_e\}_{e\in{\cE}}$ represents $P$ when setting $q_e(\infty) \rightarrow 1-\sum_{t=0}^{T}{q_e(t)} \: \forall e\in{\cE}$, and it is unique up to $t^*, j^*$ as described formally in our statement.
\end{itemize}
The second claim is what we stated in the lemma, and therefore proving it concludes the proof. It is easily obtained from the first claim, because under the first claim $\prod^{j-1}_{i=1} \Bigl[1 - \sum_{k \le t} q_{e_i}(k)\Bigr] \prod^{|\cE|}_{i=j+1} \Bigl[1 - \sum_{k < t} q_{e_i}(k)\Bigr] \neq 0$ for $t<t^*$ or $t=t^* \wedge j<j^*$, which means \cref{eq:likelihood_again} uniquely determines $q_{e_j}(t)$ to the value assigned by \cref{eq:cem_assignment}. For coordinates $t,j$ that are iterated after $t^*,j^*$ we have $P(t, e_j)=0$ and \cref{eq:cem_assignment} indeed assigns $q_{e_j}(t) \rightarrow 0$ that satisfies \cref{eq:likelihood_again}. Yet, it is not a unique valid assignment since the items $\prod_{j'=1}^{j-1}\left[ 1-\sum_{k\leq t}q_{e_{j'}}(k) \right] \prod_{j'=j+1}^{|\cE|}\left[ 1-\sum_{k < t}q_{e_{j'}}(k) \right]$ in \cref{eq:likelihood_again} may be $0$ and allow other values of $q_{e_j}(t)$.

Hence, it is left to prove the first claim in the items above. For the base case where $t=0, j=1$: for condition \emph{(a)}, if $j^* > 1$ then $1-\sum_{k\leq 0} q_{e_1}(k) = 1-P(0, e_1) > 0$ and if $j^*=0$ then there are no $j$ that satisfy $j < j^*$ and the statement is trivially true. For condition \emph{(b)}, our conventions for empty sets give $\sum_{k<t}q_{e_j}(t) = \sum_{k<0}q_{e_1}(0) = 0$ which shows the condition holds. \\[2pt]

For the induction step, assume that the statement holds for coordinates earlier than $t,j$. We will show that:
\begin{align}\label{eq:B5miniclaim}
    1-\sum_{k\leq t}{q_{e_j(t)}} = \frac{1-\sum_{k<t}\sum_{j'}{P(k, e_{j'})} - \sum_{j'\leq j}{P(t, e_{j'})}}{\prod^{j-1}_{i=1}
        \Bigl[1 - \sum_{k \le t} q_{e_i}(k)\Bigr]
        \prod^{|\cE|}_{i=j+1}
        \Bigl[1 - \sum_{k < t} q_{e_i}(k)\Bigr]} 
\end{align}
Then the denominator is positive due to the inductive assumption, and the nominator is positive because $(t,j)$ comes before $(t^*, j^*)$ in our iterative order. Therefore the identity will complete our proof. To prove the identity we will once again use induction, where in the base case $t=0, j=1$ it reduces to $1-q_{{e_1}}(0) = 1-P(0, e_1)$ which holds trivially. For the step, we have
\begin{align*}
1-\sum_{k\leq t}{q_{e_j(t)}} &= 1-\sum_{k< t}{q_{e_j(t)}} - q_{e_j(t)} \\
&= 1-\sum_{k< t}{q_{e_j(t)}} - \frac{P(t,e_j)}{\prod^{j-1}_{i=1}
        \Bigl[1 - \sum_{k \le t} q_{e_i}(k)\Bigr]
        \prod^{|\cE|}_{i=j+1}
        \Bigl[1 - \sum_{k < t} q_{e_i}(k)\Bigr]} \\
        &= \frac{\prod^{j-1}_{i=1}
        \Bigl[1 - \sum_{k \le t} q_{e_i}(k)\Bigr]
        \prod^{|\cE|}_{i=j}
        \Bigl[1 - \sum_{k < t} q_{e_i}(k)\Bigr] - P(t, e_j)}{\prod^{j-1}_{i=1}
        \Bigl[1 - \sum_{k \le t} q_{e_i}(k)\Bigr]
        \prod^{|\cE|}_{i=j+1}
        \Bigl[1 - \sum_{k < t} q_{e_i}(k)\Bigr]} \\
        &\overset{\ref{eq:B5miniclaim} \text{ w. } j-1}{=} \frac{1-\sum_{k<t}\sum_{j'}{P(k, e_{j'})} - \sum_{j'\leq j}{P(t, e_{j'})}}{\prod^{j-1}_{i=1}
        \Bigl[1 - \sum_{k \le t} q_{e_i}(k)\Bigr]
        \prod^{|\cE|}_{i=j+1}
        \Bigl[1 - \sum_{k < t} q_{e_i}(k)\Bigr]}.
\end{align*}
Here, the last equality is from the induction hypothesis taken w.r.t coordinate $(t,j-1)$ (or $(t-1, |\cE|)$ when $j=0$), where we multiplied \cref{eq:B5miniclaim} by the denominator of the right-hand-side. This proves \cref{eq:B5miniclaim} for all tuples that arrive before $(t^*, j^*)$, and concludes our proof.

\end{proof}
\begin{algorithm}[H]
\caption{Conversion from joint distribution to CEM}
\begin{algorithmic}[1]
\label{alg:joint_to_cem}
\STATE \textbf{Input:} Joint distribution $P(T_{\rmnext}, E_{\rmnext})$, Ordering $e_1\prec e_2 \prec \ldots \prec e_{|\cE|}$
\vspace{1pt}
\FOR{$t = 0, \ldots, T$}
    \FOR{$j = 1, \ldots, |\cE|$}
        \STATE
        $
        q_{e_j}(t) \leftarrow 
        \frac{P(T_{\mathrm{next}} = t, E_{\mathrm{next}} = e_j)}
        {
        \prod^{j-1}_{i=1}
        \Bigl[1 - \sum_{k \le t} q_{e_i}(k)\Bigr]
        \prod^{|\cE|}_{i=j+1}
        \Bigl[1 - \sum_{k < t} q_{e_i}(k)\Bigr]
        }
        $
    \ENDFOR
\ENDFOR
\FOR{$e \in \cE$}
    \STATE $q_e(\infty) \leftarrow 1 - \sum_{t=0}^{T} q_e(t)$
\ENDFOR
\end{algorithmic}
\end{algorithm}

\subsection{Identifiability assumptions} \label{app:identifiability}
Our identifiability assumption from the main paper was as follows.
\identifiabilityassum*
This assumption boils down to eliminability \citep{roysland2022graphical}, in the special case where $\mathcal{N}_0$ in their notation is set to $\cE$, i.e. all the observed events. This means we control for all the events that are recorded, and not only a subset of them. One could train a CEM only over a subset of the types $\cE$, which induces a different identifiability assumption.
Recall that when conditioning on $\cH_t$ where $\max_{(t_k, e_k)\in{\cH_t}} t_k < t$, it should be read as conditioning on $T_{\rmnext} \geq t$ as well. Written explicitly, $P(T_{\rmnext}, E_{\rmnext} \mid \cH_t) = 
P(T_{\rmnext}, E_{\rmnext} \mid (t_1, e_1), \ldots, (t_k, e_k), T_{\rmnext} \geq t)$. For a distribution over the next time and type $D(T_{\rmnext}, E_{\rmnext})$ supported on $\overline{\cT} \times (\overline{\cE} \cup \cU)$, we denote the marginal distribution over $\overline{\cT}\times\overline{\cE}$ by $D\vert_{\cE}$. That is, we marginalize over all the unobservable events that can happen between time $t$ and the next observable event $(t_{\rmnext}, e_{\rmnext})$.
\begin{align*}
D\vert_{\cE}(T_{\rmnext}=t_{\rmnext}, E_{\rmnext}&=e_{\rmnext} \mid \cH_t) := \\ 
\sum_{k=0}^{\infty}\sum_{(\rvt^u,\rve^u)\in{(\cU \times \cT)^k}}& D(T_{\rmnext}=t, E_{\rmnext}=e \mid \cH_{t_k^u}, \cH^{\cU}_{t_k^u}) \\
&\prod_{j=0}^{k-1}D(T_{\rmnext}=t^u_{j+1}, E_{\rmnext}=e^u_{j+1} \mid \cH_{t_{j}^u}, \cH^{\cU}_{t_j^u}).
\end{align*}
A competing events representation of such a joint distribution is consisted of distributions $\{q\vert_{\cE, e}(T_e \mid \cH_t)\}_{e\in{\cE}}$. It is guaranteed to exist due to \cref{lem:cem_conversion}, and it is also easy to see that if $q_{e'}(T_{e'} \mid \cH_t, \cH^{\cU}_t) = q_{e'}(T_{e'} \mid \cH_t)$ in the full distribution $D$ then setting $q\vert_{\cE, e'} := q_{e'}$ in a competing events representation $\{q\vert_{\cE, e}(T_e \mid \cH_t)\}_{e\in{\cE}}$ of $D\vert_{\cE}$ still gives a competing events representation of $D\vert_{\cE}$.

With this notation, the observational distribution is $P\vert_{\cE}$, whereas $P$ is the complete distribution that includes unobserved event types $\cU$ as well. The interventional distribution is $\tilde{P}$, while the one that we use for estimation is $\widetilde{P\vert_{\cE}}$. The claim is then as follows.
\begin{restatable}{restatablelem}{identifiabilitylem}
    Under \cref{ass:identifiability} and overlap ($\tilde P \ll P$), we have $ \E_{\tilde{P}}[f(\cH^y) \mid \cH_t] = \E_{\widetilde{P\vert_{\cE}}}[f(\cH^y) \mid \cH_t] $.
\end{restatable}
\begin{proof}
\textbf{Note about ties:} For simplicity, we omit the ordering $\prec$ since including it results in additional terms where the time argument changes between $t'$ and $t'+1$ for types that arrive before or after an event $e$. Instead we just write $t'$ for all survival terms in the likelihood, and items where this should be replaced with $t'+1$ should be understood from context. We assume that the causal model $P$ uses some ordering $\prec$, and the intervention in $\tilde{P}$ respects that ordering (i.e. only $q_a$ is replaced, and not the tie breaking mechanism). When we marginalize over latent variables, the ordering among observed events is the one induced by the full ordering $\prec$.

The estimand $\E_{\tilde{P}}[f(\cH^y) \mid \cH_t]$ can be broken down recursively using the law of total expectation, until the next observed event as follows (notice that the last event in a sequence is always an observed one, so this decomposition is valid):
\begin{align} \label{eq:expect_expansion}
\E_{\tilde{P}}[f(\cH^y) \mid \cH_t] =
& \sum_{(t', e')\in{\overline{\cE} \times \overline{\cT}}}\sum_{k=0}^{\infty}\sum_{(\rvt^{u}, \rve^{u}) \in{(\cU\times \cT)^k}} \tilde{P}(T_{\rmnext}=t', E_{\rmnext}=e' \mid \cH_{t^{u}_k}, \cH^{\cU}_{t^{u}_k}) \nonumber \\
&\prod_{j=0}^{k-1}\tilde{P}(T_{\rmnext}=t^{u}_{j+1}, E_{\rmnext}=e^u_{j+1} \mid \cH_{t^{u}_j}, \cH^{\cU}_{t^{u}_j})\E_{\tilde{P}}[f(\cH^y) \mid \cH_{t'}, \cH^{\cU}_{t'}]
\end{align}
Here $k$ iterates over the possible number of unobserved events between time $t$ and the next observed event, and the inner sum on $\rvt^u, \rve^u$ iterates over all possible times and types for these unobserved events. To keep notation light, we leave implicit the average over the unobserved history before $t$, with weights $P(\cH^{\cU}_t \mid \cH_t)=\tilde P(\cH^{\cU}_t \mid \cH_t)$, which coincide since the intervention acts only after $t$. The proof proceeds by induction on the number of unobserved types, and within that an induction on the number of observed events in the sequence. \\[2pt]
\textbf{One unobserved type.} Assume that $u_1$ is the only unobserved event type. \\[2pt]
\textbf{Case 1:} If it satisfies (i) $q_a(T_a \mid \cH_t, \cH^{\cU}_t) = q_a(T_a \mid \cH_t, \cH^{u_1}_t) = q_a(T_a \mid \cH_t)$ then for any $t'\in{\cT},e'\in{\cU \cup \cE \setminus a}, j \geq 0$,
\begin{align*}
\tilde{P}&(T_{\rmnext}=t', E_{\rmnext}= e' \mid \cH_{t_j^u}, \cH^{\cU}_{t^u_j}) =
 \tilde{q}_{e'}(t' \mid \cH_{t_j^u}, \cH^{\cU}_{t^u_j}) \prod_{e\neq e'}1-\tilde{F}_e[t' \mid \cH_{t_j^u}, \cH^{\cU}_{t^u_j}] = \\
&q_{e'}(t' \mid \cH_{t_j^u}, \cH^{\cU}_{t^u_j}) (1-\tilde{F}_a[t' \mid \cH_{t_j^u}, \cH^{\cU}_{t^u_j}]) \prod_{e\notin \{e', a\}}1-F_ e[t' \mid \cH_{t_j^u}, \cH^{\cU}_{t^u_j}] = \\
& q_{e'}(t' \mid \cH_{t_j^u}, \cH^{\cU}_{t^u_j}) (1-\tilde{F}_a[t' \mid \cH_{t_j^u}])\frac{1-F_a[t' \mid \cH_{t_j^u}, \cH^{\cU}_{t_j^u}]}{1-F_a[t' \mid \cH_{t_j^u}]} \prod_{e\notin \{e', a\}}1-F_ e[t' \mid \cH_{t_j^u}, \cH^{\cU}_{t^u_j}] =\\
 & P(T_{\rmnext}=t', E_{\rmnext}=e' \mid \cH_{t_j^u}, \cH^{\cU}_{t_j^u})\frac{1-\tilde{F}_a[t' \mid \cH_{t_j^u}]}{1-F_a[t' \mid \cH_{t_j^u}]}.
\end{align*}
Here, we used the convention $t^u_{0}=t$. Similarly for $e'=a$ we'll have $\tilde{P}(T_{\rmnext}=t', E_{\rmnext}=a \mid \cH_{t_j^u}, \cH^{\cU}_{t_j^u}) = P(T_{\rmnext}=t', E_{\rmnext}=a \mid \cH_{t_j^u}, \cH^{\cU}_{t_j^u})\frac{\tilde{q}_a(t' \mid \cH_{t_j^u})}{q_a(t' \mid \cH_{t_j^u})}$. Now, letting $\{q\vert_{\cE,e}\}$ be a competing events representation of $P\vert_{\cE}$, a product of survival terms ratios like those that appear above is:
\begin{align} \label{eq:ratio_identity}
\prod_{j=0}^{k-1}\frac{1-\tilde{F}_a[t^u_{j+1} \mid \cH_{t_j^u}]}{1-F_a[t^u_{j+1} \mid \cH_{t_j^u}]}
=& \prod_{j=0}^{k-1}\frac{1-\tilde{F}_a[t^u_{j+1} \mid \cH_{t_j^u}]\prod_{e\in{\cE\setminus a}}1-F\vert_{\cE,e}[t^u_{j+1}\mid \cH_{t_j^u}]}{1-F_a[t^u_{j+1} \mid \cH_{t_j^u}]\prod_{e\in{\cE\setminus a}}1-F\vert_{\cE,e}[t^u_{j+1} \mid \cH_{t_j^u}]} = \nonumber \\
&\prod_{j=0}^{k-1}\frac{\widetilde{P\vert_{\cE}}(T_{\rmnext} > t^u_{j+1} \mid \cH_{t_j^u})}{P\vert_{\cE}(T_{\rmnext} > t^u_{j+1} \mid \cH_{t_j^u})} = \nonumber \\
& \frac{\widetilde{P\vert_{\cE}}(T_{\rmnext} > t^u_{k} \mid \cH_{t})}{P\vert_{\cE}(T_{\rmnext} > t^u_{k} \mid \cH_{t})}
\end{align}
The first step is valid because we multiply the numerator and denominator by the same non-zero items (as we assume an unobserved event has a positive probability of occurring at $t^u_{j}$ for each $j=1,\ldots k$), which means we multiply the entire expression by $1$. The second transition is from the definition of $P\vert_{\cE}$ since $\{q\vert_{\cE, e}\}_{e\in{\cE}}$ is a representation of $P\vert_{\cE}$ and $q_a$ is independent of the unobserved history, setting $q\vert_{\cE, a} := q_a$ still represents $P\vert_{\cE}$. This explains the denominator of the expression, while the numerator is correct since it replaces the distribution $q\vert_{\cE, a}$ with $\tilde{q}_a$ which forms the distribution used in estimation. Finally, the third step is due to the chain rule.

Similarly to \cref{eq:ratio_identity}, for the last event (i.e. the observed one, conditioned on all the $k$ unobserved events), if $e'\neq a$ then:
\begin{align*}
\frac{1-\tilde{F}_a[t' \mid \cH_{t_k^u}]}{1-F_a[t' \mid \cH_{t_k^u}]} =& \frac{q\vert_{\cE,e'}(t' \mid \cH_{t_k^u})\cdot(1-\tilde{F}_a[t' \mid \cH_{t_k^u}])\prod_{e\in\cE\setminus \{e',a\}}{1-F\vert_{\cE,e}[t' \mid \cH_{t_k^u}]}}{q\vert_{\cE,e'}(t' \mid \cH_{t_k^u})\cdot(1-F_a[t' \mid \cH_{t_k^u}])\prod_{e\in\cE\setminus \{e',a\}}{1-F\vert_{\cE,e}[t' \mid \cH_{t_k^u}]}} =\\
& \frac{\widetilde{P\vert_{\cE}}(T_{\rmnext} = t', E_{\rmnext}=e' \mid \cH_{t^u_{k}})}{P\vert_{\cE}(T_{\rmnext} = t', E_{\rmnext}=e' \mid \cH_{t^u_{k}})}.
\end{align*}
If $e'=a$ then similarly we will have $\frac{\tilde{q}_a(t' \mid \cH_{t_k^u})}{q_a(t' \mid \cH_{t_k^u})} = \frac{\widetilde{P\vert_{\cE}}(T_{\rmnext} = t', E_{\rmnext}=e' \mid \cH_{t^u_{k}})}{P\vert_{\cE}(T_{\rmnext} = t', E_{\rmnext}=e' \mid \cH_{t^u_{k}})}$. Overall in both cases, this lets us conclude that
\begin{align}\label{eq:identif_last_event}
\tilde{P}&(T_{\rmnext}=t', E_{\rmnext}= e' \mid \cH_{t_k^u}, \cH^{\cU}_{t^u_k}) = \nonumber \\
&P(T_{\rmnext}=t', E_{\rmnext}=e' \mid \cH_{t_k^u}, \cH^{\cU}_{t_k^u})\frac{\widetilde{P\vert_{\cE}}(T_{\rmnext} = t', E_{\rmnext}=e' \mid \cH_{t^u_{k}})}{P\vert_{\cE}(T_{\rmnext} = t', E_{\rmnext}=e' \mid \cH_{t^u_{k}})}.
\end{align}

Plugging this into \cref{eq:expect_expansion}, we get:
\begin{align*}
&\E_{\tilde{P}}[f(\cH^y) \mid \cH_t] =
\sum_{(t', e')\in{\overline{\cT} \times \overline{\cE}}}\sum_{k=0}^{\infty}\sum_{(\rvt^{u}, \rve^{u}) \in{(\cT\times \cU)^k}} \tilde{P}(T_{\rmnext}=t', E_{\rmnext}=e' \mid \cH_{t^{u}_k}, \cH^{\cU}_{t^{u}_k}) \cdot \nonumber \\
&\prod_{j=0}^{k-1}\frac{1-\tilde{F}_a[t^u_{j+1} \mid \cH_{t_j^u}]}{1-F_a[t^u_{j+1} \mid \cH_{t_j^u}]}P(T_{\rmnext}=t^{u}_{j+1}, E_{\rmnext}=e^u_{j+1} \mid \cH_{t^{u}_j}, \cH^{\cU}_{t^{u}_j})\E_{\tilde{P}}[f(\cH^y) \mid \cH_{t'}, \cH^{\cU}_{t'}] \overset{\ref{eq:ratio_identity}}{=} \\
&\sum_{(t', e')\in{\overline{\cT} \times \overline{\cE}}}\sum_{k=0}^{\infty}\sum_{(\rvt^{u}, \rve^{u}) \in{(\cT\times \cU)^k}} \tilde{P}(T_{\rmnext}=t', E_{\rmnext}=e' \mid \cH_{t^{u}_k}, \cH^{\cU}_{t^{u}_k}) \cdot \frac{\widetilde{P\vert_{\cE}}(T_{\rmnext} > t^u_{k} \mid \cH_{t})}{P\vert_{\cE}(T_{\rmnext} > t^u_{k} \mid \cH_{t})} \cdot \nonumber \\
&\prod_{j=0}^{k-1}P(T_{\rmnext}=t^{u}_{j+1}, E_{\rmnext}=e^u_{j+1} \mid \cH_{t^{u}_j}, \cH^{\cU}_{t^{u}_j})\E_{\tilde{P}}[f(\cH^y) \mid \cH_{t'}, \cH^{\cU}_{t'}] \overset{\ref{eq:identif_last_event}}{=} \\
&\sum_{(t', e')\in{\overline{\cT} \times \overline{\cE}}}\sum_{k=0}^{\infty}\sum_{(\rvt^{u}, \rve^{u}) \in{(\cT\times \cU)^k}} \frac{\widetilde{P\vert_{\cE}}(t', e' \mid \cH_{t^u_{k}})}{P\vert_{\cE}(t', e' \mid \cH_{t^u_{k}})}P(T_{\rmnext}=t', E_{\rmnext}=e' \mid \cH_{t^{u}_k}, \cH^{\cU}_{t^{u}_k}) \cdot \nonumber \\
&\frac{\widetilde{P\vert_{\cE}}(T_{\rmnext} > t^u_{k} \mid \cH_{t})}{P\vert_{\cE}(T_{\rmnext} > t^u_{k} \mid \cH_{t})}\prod_{j=0}^{k-1}P(T_{\rmnext}=t^{u}_{j+1}, E_{\rmnext}=e^u_{j+1} \mid \cH_{t^{u}_j}, \cH^{\cU}_{t^{u}_j})\E_{\tilde{P}}[f(\cH^y) \mid \cH_{t'}, \cH^{\cU}_{t'}] = \\
&\sum_{(t', e')\in{\overline{\cT} \times \overline{\cE}}} \frac{\widetilde{P\vert_{\cE}}(t', e' \mid \cH_{t})}{P\vert_{\cE}(t', e' \mid \cH_{t})}  \sum_{k=0}^{\infty}\sum_{(\rvt^{u}, \rve^{u}) \in{(\cT\times \cU)^k}} P(T_{\rmnext}=t', E_{\rmnext}=e' \mid \cH_{t^{u}_k}, \cH^{\cU}_{t^{u}_k}) \cdot \nonumber \\
&\prod_{j=0}^{k-1}P(T_{\rmnext}=t^{u}_{j+1}, E_{\rmnext}=e^u_{j+1} \mid \cH_{t^{u}_j}, \cH^{\cU}_{t^{u}_j})\E_{\tilde{P}}[f(\cH^y) \mid \cH_{t'}, \cH^{\cU}_{t'}] = \\
&\sum_{(t', e')\in{\overline{\cT} \times \overline{\cE}}} \frac{\widetilde{P\vert_{\cE}}(t', e' \mid \cH_{t})}{P\vert_{\cE}(t', e' \mid \cH_{t})} P\vert_{\cE}(T_{\rmnext}=t', E_{\rmnext}=e' \mid \cH_t)\E_{\tilde{P}}[f(\cH^y) \mid \cH_{t'}] = \\
&\E_{t', e'\sim \widetilde{P\vert_{\cE}}(T_{\rmnext}, E_{\rmnext} \mid \cH_{t})}{\E_{\tilde{P}}[f(\cH^y) \mid \cH_{t'}]}
\end{align*}
The second-to-last equality uses two facts. First, after averaging over the unobserved history before $t$, the sum over unobserved paths of the probabilities under $P$ is the probability of the next observed event under $P$, i.e. $P\vert_{\cE}(t',e'\mid\cH_t)$ times the posterior $P(\cH^{\cU}_{t'}\mid\cH_{t'})$ of the unobserved history. Second, these posterior weights are taken under $P$, while the inner expectation is taken under $\tilde P$, so the law of total expectation requires $P(\cH^{\cU}_{t'}\mid\cH_{t'})=\tilde P(\cH^{\cU}_{t'}\mid\cH_{t'})$. This holds by condition (i): by \cref{eq:ratio_identity,eq:identif_last_event}, the ratio between the probabilities that $\tilde P$ and $P$ assign to $(\cH_{t'},\cH^{\cU}_{t'})$ given $(\cH_t, \cH^{\cU}_t)$ depends only on the observed history, and the posteriors before $t$ coincide, so the ratio cancels when normalizing over $\cH^{\cU}_{t'}$.

Applying this identity recursively, we arrive at the desired identity $\E_{\tilde{P}}[f(\cH^y) \mid \cH_t] = \E_{\cH \sim \widetilde{P\vert_{\cE}}}{[f(\cH^y) \mid \cH_{t}]}$ \\[2pt]

\textbf{Case 2:} Suppose $u_1$ satisfies (ii), $q_e(T_e \mid \cH_s, \cH^{\cU}_s) = q_e(T_e \mid \cH_s, \cH^{u_1}_s) = q_e(T_e \mid \cH_s)$ for all $e\in{\cE\setminus a}$ and all $s$. Let $\{q_e\}_{e\in{\cE \cup \cU}}$ be a competing events representation of the observational $P$, so that $\{q_e\}_{e\in{(\cE\setminus a) \cup \cU}} \cup \{\tilde{q}_a\}$ is a competing events representation of $\tilde{P}$ after time $t$. The key property is that under $\tilde P$, after time $t$, no clock of a type in $\cE$ depends on the unobserved history: for $e\neq a$ this is condition (ii), and for $a$ it holds because $\tilde q_a$ depends only on observed events. We will show that
\begin{itemize}
    \item The expectation $\E_{\tilde{P}}[f(\cH^y) \mid \cH_t]$ can be written as a function of observed clocks and histories alone as follows:
    \begin{align} \label{eq:case2_expansion}
    \E_{\tilde{P}}[f(\cH^y) \mid \cH_t] =& \sum_{(t', e') \in{\cT\times \cE}} \left( \tilde{q}_{e'}(t' \mid \cH_t)\prod_{e\in{\cE\setminus e'}}{1-\tilde{F}_{e'}[t' \mid \cH_t]} \right) \cdot \E_{\tilde{P}}[f(\cH^y) \mid \cH_{t'}] + \nonumber \\
    & \prod_{e\in{\cE}}\tilde{q}_{e'}(\infty \mid \cH_t) \E_{\tilde{P}}[f(\cH^y) \mid \cH_t \cup (\infty, \text{END})].
    \end{align}
    Note that here $\tilde{q}_e = q_e$ for all $e\in{\cE\setminus a}$ and it only changes $q_a$ from the observational $P$.
    \item $\{q_e\}_{e\in{\cE\setminus a}} \cup \{\tilde{q}_a\}$ is a representation of $\widetilde{P\vert_{\cE}}$. Therefore,
    \begin{align*}
     \tilde{q}_{e'}(t' \mid \cH_t)\prod_{e\in{\cE\setminus e'}}{1-\tilde{F}_{e'}[t' \mid \cH_t]} &= \widetilde{P\vert_{\cE}}( T_{\rmnext} = t', E_{\rmnext}=e' \mid \cH_t), \\
    \prod_{e\in{\cE}}\tilde{q}_{e'}(\infty \mid \cH_t) &= \widetilde{P\vert_{\cE}}( T_{\rmnext} = \infty, E_{\rmnext}=\text{END} \mid \cH_t).
    \end{align*}
\end{itemize}
Then plugging the equations from the second bullet into the identity in the first gives $\E_{\tilde{P}}[f(\cH^y) \mid \cH_t] = \E_{t', e'\sim \widetilde{P\vert_{\cE}}(T_{\rmnext}, E_{\rmnext} \mid \cH_{t})}{\E_{\tilde{P}}[f(\cH^y) \mid \cH_{t'}]}$, and applying it recursively as in case 1 gives $\E_{\tilde{P}}[f(\cH^y) \mid \cH_t] = \E_{\widetilde{P\vert_{\cE}}}[f(\cH^y) \mid \cH_t]$ as we claimed. It remains to prove the two bullets.
\emph{The next observed event under $\tilde P$.} Fix $s\ge t$ and histories $\cH_s, \cH^{\cU}_s$, and let $(T^{\cE}_\rmnext, E^{\cE}_\rmnext)$ denote the next event of a type in $\cE$. Expanding over the events of $u_1$ that precede it, as in \cref{eq:expect_expansion} with $t^u_0=s$,
\begin{align*}
\tilde P(T^{\cE}_\rmnext = t', E^{\cE}_\rmnext = e' \mid \cH_s, \cH^{\cU}_s) = &\sum_{k=0}^\infty\sum_{\rvt^u\in\cT^k}\tilde{P}(T_{\rmnext}=t', E_{\rmnext}=e' \mid \cH_{t^{u}_k}, \cH^{\cU}_{t^{u}_k}) \\
&\prod_{j=0}^{k-1}\tilde{P}(T_{\rmnext}=t^{u}_{j+1}, E_{\rmnext}=u_1 \mid \cH_{t^{u}_j}, \cH^{\cU}_{t^{u}_j}),
\end{align*}
where terms with $t^u_k > t'$ vanish. Under $\tilde P$, the clocks of $\cE$ do not depend on $\cH^{\cU}$, so
\begin{align*}
\tilde{P}(T_{\rmnext}=t^{u}_{j+1}, E_{\rmnext}=u_1 \mid \cH_{t^{u}_j}, \cH^{\cU}_{t^{u}_j}) &= q_{u_1}(t^u_{j+1}\mid \cH_{t^{u}_j}, \cH^{\cU}_{t^{u}_j})\prod_{e\in\cE}1-\tilde F_e[t^u_{j+1}\mid\cH_{t^u_j}],\\
\tilde{P}(T_{\rmnext}=t', E_{\rmnext}=e' \mid \cH_{t^{u}_k}, \cH^{\cU}_{t^{u}_k}) &= \\
\tilde q_{e'}(t'\mid\cH_{t^u_k})&\big(1-F_{u_1}[t'\mid\cH_{t^{u}_k}, \cH^{\cU}_{t^{u}_k}]\big)\prod_{e\in\cE\setminus e'}1-\tilde F_e[t'\mid\cH_{t^u_k}].
\end{align*}
Since there are no observed events in $[s, t^u_k]$, conditioning the clock of $e\in\cE$ on $\cH_{t^u_j}$ instead of $\cH_s$ only adds that $e$ has not occurred by $t^u_j$. By the chain rule,
\begin{align*}
1-\tilde F_e[t''\mid\cH_{t^u_j}] = \frac{1-\tilde F_e[t''\mid\cH_s]}{1-\tilde F_e[t^u_j\mid\cH_s]}, \qquad \tilde q_{e}(t''\mid\cH_{t^u_j})=\frac{\tilde q_e(t''\mid\cH_s)}{1-\tilde F_e[t^u_j\mid\cH_s]},
\end{align*}
where survival terms are read as in the note about ties, so that $1-\tilde F_e[s\mid\cH_s]=1$. The terms of each $e\in\cE\setminus e'$ then telescope,
\begin{align*}
\prod_{j=0}^{k-1}\frac{1-\tilde F_e[t^u_{j+1}\mid\cH_s]}{1-\tilde F_e[t^u_j\mid\cH_s]}\cdot\frac{1-\tilde F_e[t'\mid\cH_s]}{1-\tilde F_e[t^u_k\mid\cH_s]} = 1-\tilde F_e[t'\mid\cH_s],
\end{align*}
and the terms of $e'$ telescope in the same way to $\tilde q_{e'}(t'\mid\cH_s)$. Therefore
\begin{align}\label{eq:case2_step}
\tilde P(T^{\cE}_\rmnext = t', E^{\cE}_\rmnext = e' \mid \cH_s, \cH^{\cU}_s) =& \tilde{q}_{e'}(t' \mid \cH_s)\prod_{e\in{\cE\setminus e'}}{1-\tilde{F}_{e}[t' \mid \cH_s]}\cdot \nonumber\\
&\sum_{k=0}^\infty\sum_{\rvt^u\in\cT^k}\big(1-F_{u_1}[t'\mid\cH_{t^{u}_k}, \cH^{\cU}_{t^{u}_k}]\big)\prod_{j=0}^{k-1}q_{u_1}(t^u_{j+1}\mid \cH_{t^{u}_j}, \cH^{\cU}_{t^{u}_j}) \nonumber\\
=& \tilde{q}_{e'}(t' \mid \cH_s)\prod_{e\in{\cE\setminus e'}}{1-\tilde{F}_{e}[t' \mid \cH_s]}.
\end{align}
The last equality holds because the sum is the total probability, over all numbers $k$ and times $\rvt^u$, that the events of $u_1$ before $t'$ occur exactly at $\rvt^u$ in a model where $u_1$ is the only event type, which equals $1$. The same calculation gives the probability of END. In particular, the right-hand side does not depend on $\cH^{\cU}_s$. \\[2pt]
\emph{Proof of the first bullet.} We show by induction on $n$ that under $\tilde P$, the probability of the next $n$ observed events given $(\cH_s, \cH^{\cU}_s)$ does not depend on $\cH^{\cU}_s$. For $n=1$ this is \cref{eq:case2_step}. For $n>1$, condition on the first observed event $(t',e')$ and sum over the unobserved history $\cH^{\cU}_{t'}$ up to it. By the induction hypothesis, the probability of the remaining $n-1$ observed events given $(\cH_{t'},\cH^{\cU}_{t'})$ is a function of $\cH_{t'}$ only, so it can be taken out of the sum, and what remains is the probability of $(t',e')$ given $(\cH_s,\cH^{\cU}_s)$, which does not depend on $\cH^{\cU}_s$ by \cref{eq:case2_step}. Consequently, the law of the observed trajectory after $s$ under $\tilde P$ depends only on $\cH_s$, and since $f(\cH^y)$ is a function of the observed trajectory, $\E_{\tilde P}[f(\cH^y)\mid\cH_s,\cH^{\cU}_s] = \E_{\tilde P}[f(\cH^y)\mid\cH_s]$. Applying the law of total expectation to the next observed event and using \cref{eq:case2_step} at $s=t$ gives \cref{eq:case2_expansion}. \\[2pt]
\emph{Proof of the second bullet.} Under the observational $P$, the clocks of $e\in\cE\setminus a$ do not depend on $\cH^{\cU}$, but the clock of $a$ may. Repeating the calculation that led to \cref{eq:case2_step} under $P$, the terms of $e\in\cE\setminus a$ telescope as before, while the terms of $a$ remain inside the sum over the events of $u_1$:
\begin{align*}
P(T^{\cE}_\rmnext = t', E^{\cE}_\rmnext = e' \mid \cH_s, \cH^{\cU}_s) &= q_{e'}(t' \mid \cH_s)\big(1-G_a[t'\mid\cH_s,\cH^{\cU}_s]\big)\cdot \\
&\qquad\qquad \prod_{e\in{\cE\setminus \{e',a\}}}{1-F_{e}[t' \mid \cH_s]},\quad \forall e'\in{\cE \setminus a},\\
P(T^{\cE}_\rmnext = t', E^{\cE}_\rmnext = a \mid \cH_s, \cH^{\cU}_s) &= g_a(t'\mid\cH_s,\cH^{\cU}_s)\prod_{e\in{\cE\setminus a}}{1-F_{e}[t' \mid \cH_s]},
\end{align*}
where
\begin{align*}
g_a(t'\mid\cH_s,\cH^{\cU}_s) = & \sum_{k=0}^\infty\sum_{\rvt^u\in\cT^k} q_a(t'\mid\cH_{t^{u}_k}, \cH^{\cU}_{t^{u}_k})\big(1-F_{u_1}[t'\mid\cH_{t^{u}_k}, \cH^{\cU}_{t^{u}_k}]\big) \\
&\prod_{j=0}^{k-1}q_{u_1}(t^u_{j+1}\mid \cH_{t^{u}_j}, \cH^{\cU}_{t^{u}_j})\big(1-F_a[t^u_{j+1}\mid\cH_{t^{u}_j}, \cH^{\cU}_{t^{u}_j}]\big)
\end{align*}
is the probability that the first event of $a$ occurs at $t'$ in a model with event types $\{a, u_1\}$ only, and $G_a$ is the corresponding CDF. The other terms do not depend on $\cH^{\cU}_s$, so averaging over $P(\cH^{\cU}_s\mid\cH_s)$ only affects $g_a$ and $G_a$. Defining $q\vert_{\cE,a}(t'\mid\cH_s) := \sum_{\cH^{\cU}_s}P(\cH^{\cU}_s\mid\cH_s)\,g_a(t'\mid\cH_s,\cH^{\cU}_s)$, whose CDF $F\vert_{\cE,a}$ is the corresponding average of $G_a$, we obtain
\begin{align*}
P\vert_{\cE}(T_{\rmnext} = t', E_{\rmnext} = e' \mid \cH_s) &= q_{e'}(t'\mid\cH_s)\,\big(1-F\vert_{\cE,a}[t'\mid\cH_s]\big)  \cdot \\ 
&\qquad \qquad \prod_{e\in\cE\setminus\{e',a\}}1-F_e[t'\mid\cH_s], \quad e'\neq a,\\
P\vert_{\cE}(T_{\rmnext} = t', E_{\rmnext} = a \mid \cH_s) &= q\vert_{\cE,a}(t'\mid\cH_s)\prod_{e\in\cE\setminus a}1-F_e[t'\mid\cH_s].
\end{align*}
Hence $\{q_e\}_{e\in\cE\setminus a}\cup\{q\vert_{\cE,a}\}$ is a competing events representation of $P\vert_{\cE}$. By \cref{lem:cem_conversion}, the representation under $\prec$ is unique on histories of positive probability, so $\widetilde{P\vert_{\cE}}$, obtained by replacing the clock of $a$ with $\tilde q_a$, is represented by $\{q_e\}_{e\in\cE\setminus a}\cup\{\tilde q_a\}$. This gives the second bullet. \\[2pt]
\textbf{Multiple unobserved types.} The proof for a single unobserved type does not use that the types in $\cE$ are observed. It only uses that $a$, $y$ and the types that $\tilde q_a$ depends on are in $\cE$. Moreover, it holds for every measurable function $f$ of the trajectory of $\cE$, and both $\tilde P\vert_{\cE}$ and $\widetilde{P\vert_{\cE}}$ coincide with $P\vert_{\cE}$ before $t$. Hence it shows the equality of distributions $\tilde P\vert_{\cE} = \widetilde{P\vert_{\cE}}$ for any competing events model over $\cE\cup\{u\}$ in which $u$ satisfies (i) or (ii).
Now let $\cR_i = \cE\cup\cU_{>i}$ and $P^{(i)} = P\vert_{\cR_i}$, the distribution in which the events of $u_1,\ldots,u_i$ are marginalized, so that $P^{(0)}=P$ and $P^{(l)}=P\vert_{\cE}$. By \cref{lem:cem_conversion}, each $P^{(i)}$ has a competing events representation, and the clocks that appear in \cref{ass:identifiability} for $u_i$, namely $q_e(T_e \mid \cH_t, \cH^{u_i}_t, \cH^{\cU_{>i}}_t)$, are the clocks of $P^{(i-1)}$, a competing events model over $\cR_i\cup\{u_i\}$. We show by induction on $i$ that $\tilde P\vert_{\cR_i} = \widetilde{P^{(i)}}$. For $i=0$ this is the definition of $\tilde P$. Assume it holds for $i-1$. Condition (i) or (ii) of \cref{ass:identifiability} for $u_i$ is exactly condition (i) or (ii) of the single-type case for $P^{(i-1)}$, with $u_i$ as the unobserved type and $\cR_i$ in the role of $\cE$. The single-type case therefore gives $\big(\widetilde{P^{(i-1)}}\big)\vert_{\cR_i} = \widetilde{P^{(i)}}$, and
\begin{align*}
\tilde P\vert_{\cR_i} = \big(\tilde P\vert_{\cR_{i-1}}\big)\vert_{\cR_i} = \big(\widetilde{P^{(i-1)}}\big)\vert_{\cR_i} = \widetilde{P^{(i)}}.
\end{align*}
All conditional distributions above are taken on histories of positive probability under $\tilde P$, which by overlap have positive probability under $P$ and hence under each $P^{(i)}$. For $i=l$ we obtain $\tilde P\vert_{\cE} = \widetilde{P\vert_{\cE}}$. Since $f(\cH^y)$ and $\cH_t$ are functions of the observed trajectory, this gives $\E_{\tilde{P}}[f(\cH^y) \mid \cH_t] = \E_{\widetilde{P\vert_{\cE}}}[f(\cH^y) \mid \cH_t]$.
\end{proof}
\section{Details on \gls{cem} Implementation, Simulations and Additional Results} \label{app:simulation_and_baselines}

\subsection{Details on Implementation}
\begin{figure}
  \centering
  \includegraphics[width=0.4\textwidth]{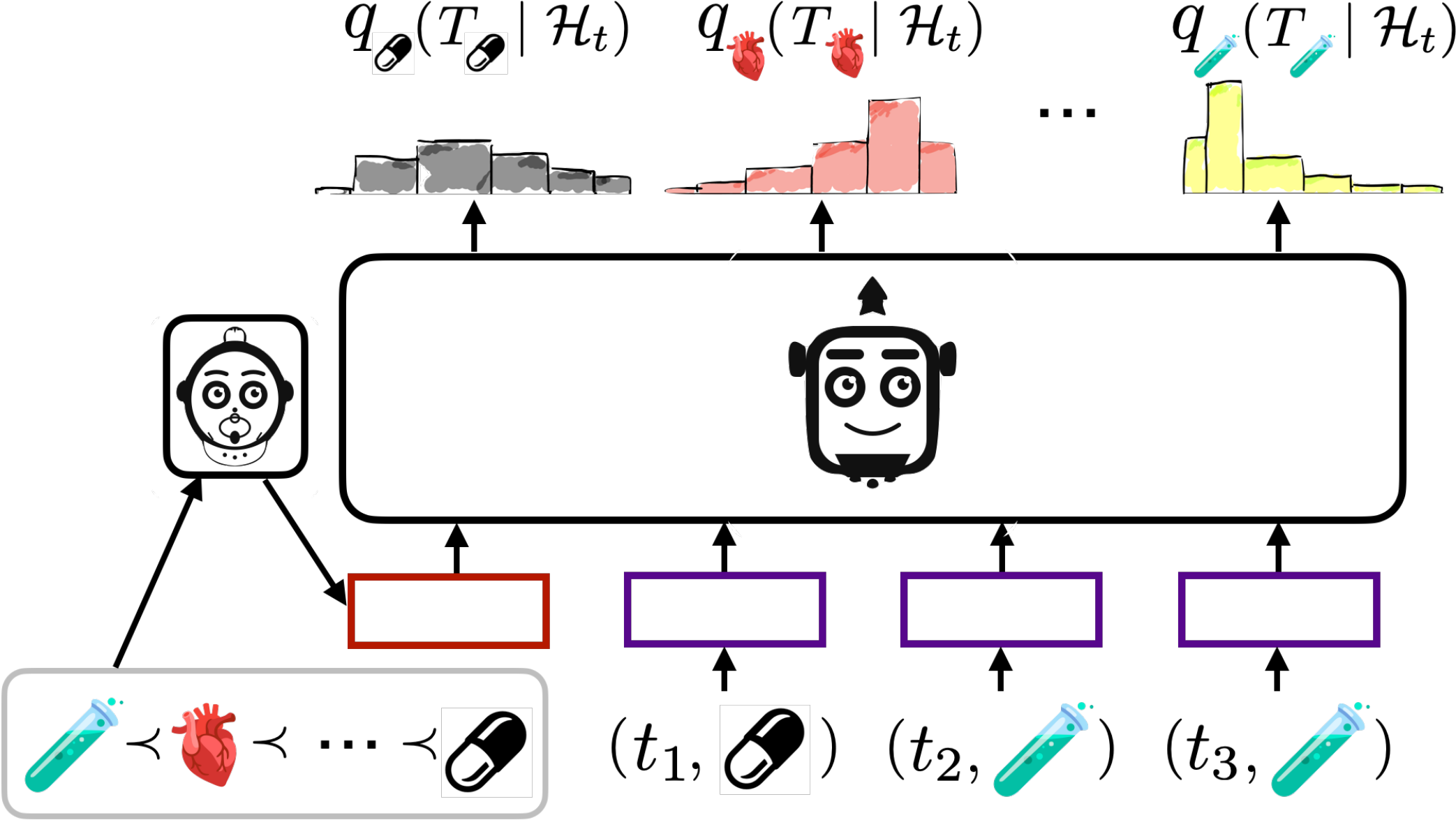}
  \captionsetup{font=small}
  \caption{Transformer architecture for \glspl{cem}. A small cross-attention module embeds an ordering into prefix tokens (red), which are processed with event descriptions to produce $q_e$}
  \label{fig:transformer_with_order}
\end{figure}

As described in \cref{sec:architecture}, \cref{fig:transformer_with_order} described the architecture that embeds an ordering $\prec$ over the events. \Cref{alg:CEM_sampling} also gives the pseudo-code for the various stages of the method.
In \cref{sec:architecture} we pointed out that continuous times can be used without implementing integration. This is due to the stochastic estimator of the gradient for the CDF,
\begin{align*}
\nabla_{\theta}\log 1-F_e[t_i &\mid \cH_{t_{i-1}}; \theta] =  \nabla_{\theta}\log \int_{t_i}^{T}{q_e(T_{\mathrm{next}}=t \mid \cH_{t_{i-1}}; \theta)} = \\  
& \frac{1}{\int_{t_i}^{T}q_e(T_{\mathrm{next}}=t \mid \cH_{t_{t-1}};\theta)dt}\int_{t_i}^{T}\nabla_{\theta} q_{e}(T_{\mathrm{next}}=t' \mid \cH_{t_{i-1}};\theta) d t' =\\
&\int_{t_i}^{T} \frac{q_{e}(T_{\mathrm{next}}=t' \mid \cH_{t_{i-1}}; \theta)}{\int_{t_i}^{T}q_e(T_{\mathrm{next}}=t \mid \cH_{t_{t-1}};\theta)dt} \nabla_{\theta} \log q(T_{\mathrm{next}}=t' \mid \cH_{t_{i-1}};\theta)d t'=\\
&\underset{t'\sim q_e(\cdot \vert T_{e} > t_i; \theta)}{\E} \left[ \nabla_{\theta} \log q_{e}(t' \vert \cH_{t_{i-1}}; \theta) \right]
\end{align*}
\begin{algorithm}[h]
\caption{CEMs Learning and Sampling}
\label{alg:CEM_sampling}
\vspace{2pt}
{\raggedright\:\footnotesize{\textbf{Note:} we reintroduce features $\mbz_j$ omitted from our formal treatment.}\par}
\vspace{2pt}
\begin{minipage}[t]{0.48\linewidth}
\begin{adjustwidth}{-8pt}{0pt}
\begin{algorithmic}[0]
    \STATE \underline{\textbf{Sampling from $P(\cdot \vert \cH_t; \vtheta)$}}
    \STATE \textbf{Input:} CEM $\{q_e\}_{e\in{\cE}}$, Ordering $\prec$
    \vspace{1pt}
    \STATE Sample $t_e\sim q_{e}(T_{e} \mid \cH_t; \vtheta)$ $\forall e\in{\cE}$
    \STATE Set $e_{\mathrm{next}} \gets \arg\min_{e; \prec}{t_e},\ t_{\mathrm{next}} \gets t_{e_{\mathrm{next}}}$
    \STATE Sample $\mbz_{\mathrm{next}} \sim q(\mbz \mid \cH_t, t_{\mathrm{next}}, e_{\mathrm{next}})$
    \STATE Return $\cH_t \cup (t_{\mathrm{next}}, e_{\mathrm{next}}, \mbz_{\mathrm{next}})$
\end{algorithmic}
\end{adjustwidth}
\end{minipage}%
\vrule\hspace{4pt}
\begin{minipage}[t]{0.48\linewidth}
\begin{algorithmic}[0]
    \STATE \underline{\textbf{Estimating conditional effects}}
    \STATE \textbf{Input:} Outcome $f:\Omega\rightarrow\bbR$, CEM $\{q_e\}_{e\in{\cE}}$,
    \STATE \hspace{28pt} policy $\tilde{q}_a$, history $\cH_t$, size $m\in{\mathbb{N}}$
    \STATE Replace $q_a$ by $\tilde{q}_a$; set $\prec$ with $a$ last
    \FOR{$i=1\ldots m$}
        \STATE $\cH_i\leftarrow \text{Sample}(\{q_e(\cdot \mid \cH_t)\}, \prec)$
    \ENDFOR
    \STATE Return $\frac{1}{m}\sum_{i=1}^{m} f(\cH_i)$
\end{algorithmic}
\end{minipage}
\vspace{2pt}
\hrule
\vspace{2pt}
\begin{adjustwidth}{-8pt}{0pt}
\begin{algorithmic}[0]
    \STATE \underline{\textbf{Training $\{q_e(\cdot ; \theta)\}_{e\in{\cE}}$}} \quad \textbf{Input:} Trajectories $\{\cH_i\}_{i=1}^{N}$
    \FOR{$D$ rounds}
        \STATE Draw batch $B\subset [N]$ and a random order $\prec$ over $\cE$ 
        \STATE Take gradient step on
        $-\frac{1}{|B|} \sum\limits_{i\in{B}}\sum\limits_{(t_j, e_j, \mbz_j) \in{\cH_i}} \left[ \cL(t_j, e_j \mid \cH_{i, t_{j-1}}; \theta) + \log q(\mbz_j \mid \cH_{i, t_{j-1}}, t_j, e_j;\theta) \right]$
    \ENDFOR
\end{algorithmic}
\end{adjustwidth}
\end{algorithm}
\subsection{Architecture and Hyperparameters}

\textbf{Details on trained transformers.} We trained \glspl{cem} on A100 and V100 GPUs, wall clock time comparisons for a MIMIC-IV run is given in the next section. All methods are trained with decoder-only transformers from the x-transformers package with RoPE. For the cancer simulation we tuned learning rate and dropout for all methods over $6$ randomly drawn pairs of values in the range $[5e-5, 5e-3]$ for learning rate and $[0, 0.3]$ for dropout. All networks for this setting have 6 layers and 6 attention heads, with a token dimension of $128$. For MIMIC-IV, hyperparameter tuning for baselines was done by \citep{oufattole2024medstorch}, while for \glspl{cem} we did not scan hyperparameters and used a learning rate of $0.0003$. The token dimension for all methods here is $128$ as well. The maximum sequence length is set to $128$ for baselines, while for \glspl{cem} each event can span $2$ tokens since we predict numeric values conditioned on the code they are associated with. Thus we allow a sequence length of $256$ for the transformer, but we cap the number of events at $128$ so the overall events that all methods observe are the same. In this setting the models for all methods have $2$ layers and $4$ attention heads. Embedding of tokens $(t, e, z)$ for all methods use a codebook embedding for the categorical values $t, e$ and a Continuous Value Encoder for $z$. These embeddings are summed to create the token embedding.

For \glspl{cem} we embed the ordering $\prec$ as prepended tokens to the sequence. In the cancer simulator, since there are only $4$ event types, we embed the $4$ tokens and embed their corresponding ordering using another codebook embedder, and sum them. These $4$ tokens are prepended to the sequence. For MIMIC-IV we use cross attention with $8$ heads and $8$ learned query vectors, to embed the ordering over $83,065$ codes into $8$ tokens prepended to the sequence. The ordering is drawn uniformly from the set of all permutations for each training batch. We also subsample $K=1024$ codes at training time for the calculation of the loss as described in the main paper. The real feature values $\mbz$ for events in \glspl{cem} are predicted with a linear head over the latent representations, and so are latent time distributions (with $83,065$ heads for MIMIC-IV and $4$ heads for the simulated setting).
\subsection{Cancer Simulation}
\emph{Cancer simulator:} The tumor growth simulation we use is adapted from \citet{Bica2020Estimating, seedat2022continuous, melnychuk2022causal} and is based on the work of \citet{geng2017prediction}. Tumor volumes $V(t)$ are simulated as finite differences from the following differential equation,
\begin{align*}
\frac{d V(t)}{d t} = \left( \underbrace{\rho \log \left( \frac{K}{V(t)} \right)}_{\text{Tumor growth}} - \underbrace{\beta_c C(t)}_{\text{Chemotherapy}} - \underbrace{\left(\alpha_r d(t) + \beta_r d(t)^2 \right)}_{\text{Radiotherapy}} + \underbrace{e_t}_{\text{Noise}}\right)V(t).
\end{align*}
Here $C(t)$ is the chemotherapy concentration, $d(t)$ represents the level of radiotherapy. $\rho, K, \beta_c, \alpha_r, \beta_r$ are effect parameters drawn for each patient from a prior distribution described in \citet{geng2017prediction}, and $e_t\sim \mathcal{N}(0, 0.0001)$ is a noise term. To create irregularly sampled observations of the tumor volume, at each time step we draw a value from a Bernoulli distribution to decide whether the trajectory contains the tumor volume at this time step or not. The success probability is a function of the average tumor volume over the most recent $15$ volumes (both observed and unobserved). If we denote a missing value by $\emptyset$ and the observation at timestep $t$ by $X_t$ (which equals $\emptyset$ if there is no sample at this timestep and $V(t)$ otherwise), then sampling times are drawn according to the following probabilities:
\begin{align*}
    p(V_t \neq \emptyset \vert \cH_t) = \sigma\left(\frac{\bar{V}_{t-15:t}}{V_{\max}} - 1.5\right)
\end{align*}

The policies we use to decide on treatments draw binary decisions of whether or not to apply chemotherapy and radiotherapy at each timestep. Denoting these decisions by random variables $C_t$ and $d_t$, they are drawn according to $P(C_t = 1 \vert \cH_t) = \sigma\left( \gamma\cdot \left( v_{\text{last}} - \beta \right) + t - t_{\text{last}} \right)$, where $v_{\text{last}}$ is the last observed volume before time $t$ and $t_{\text{last}}$ is the last time that treatment was applied before $t$. The same probabilities are applied for $d_t$.

\emph{Baselines:} FQE \citep{le2019batch} and EDQ \citep{wald2025time} both train functions $Q(\cH_t)$ that aim to approximate the estimand $\E_{\tilde{P}}[f(\cH)]$ and are trained via dynamic programming with value-networks. FQE works in discrete time and evaluates a policy 
$\pi(a_{t+1} \mid \cH_t, \mbx_{t+1})$ where $\mbx$ are vectors of features, and $a$ is the action. It is based on the tower property of conditional expectations $\E_{\tilde{P}}[f(\cH) \mid \cH_{t}] = \E_{\mbx_{t+1}\sim P(X_{t+1} \mid \cH_t)}[\E_{a_{t+1\sim \pi(A_{t+1} \mid \cH_{t}, \mbx_{t+1})}}[f(\cH) \mid \tilde{\cH}_{t+1} = \cH_{t} \cup (\mbx_{t+1}, a_{t+1})]]$. 
The inner expectation on the right hand side is itself a $Q$-function, hence the algorithm regresses $Q(\cH_t)$ onto $Q(\tilde{\cH}_{t+1})$, where $a_{t+1}$ is sampled from $\pi$, the policy we wish to evaluate, and $\mbx_{t+1}$ is taken from the training dataset as it is a sample from $P(X_{t+1} \mid \cH_t)$ which appears in the outer expectation of the right-hand-side. The pseudocode below summarizes the method. FQE is impractical when the horizon is long and events occur irregularly, since to process the data without losing precision the timeline must be finely discretized, yet fine discretization creates noisy gradients since there is very sparse reward signal, and this keeps the signal from propagating all the way to the beginning of the trajectory. This problem is apparent in our simulation, and would be made much worse in real datasets such as MIMIC-IV where the smallest time gap between events could be close to a second and the largest days or months. Problems with such short horizons motivated $N$-step methods in RL, and in the context of irregular time and interventions of timing it motivated EDQ.
\begin{minipage}[t]{\linewidth}
\begin{algorithm}[H]
\caption{Fitted Q-Evaluation (discrete time)}
\label{alg:FQE}
\begin{algorithmic}[1]
    \STATE \textbf{Input}: Trajectories $\{\cH_i\}_{i=1}^{N}$, \\
    \qquad Policy $\pi(\cH_t, \mbx_t) \rightarrow \Delta^{|A|}$ \\
    \STATE Initialize $Q(;\theta)$ randomly
    \STATE Set $T_i \gets \max \{ t : (t,\mbz)\in{\cH_i}\} \quad \forall i\in{[N]}$
    \FOR{$D$ rounds}
        \STATE Draw $\tilde{a}_{t+1}\sim \pi(\cdot \vert \cH_{i,t}, \mbx_{i, t+1}) \quad \forall i, t\in{[T_i]}$
        \STATE $\tilde{\cH}_{i,t+1} \gets \cH_{i,t} \cup \{(t+1, \mbx_{t+1}),(t+1, \tilde{a}_{t+1})\}$
        \STATE Set $\hat{y}_{i,t} = y_{i,t} + Q(\tilde{\cH}_{i,t+1}) \quad \forall i,t\in{[T_i]}$
        \STATE $\displaystyle \theta \gets \mathrm{arg}\min_{\theta}\sum_{i\in{[N]}, t\in{[T_i]}}\left( Q(\cH_{i,t}; \theta) - \hat{y}_{i,t} \right)^2$
    \ENDFOR
    \STATE Return $Q(\cdot; \theta)$
\end{algorithmic}
\end{algorithm}
\end{minipage}
EDQ \citep{wald2025time} extends the conditional expectation identity we saw above for FQE, so instead of looking one timestep ahead (i.e. updating $Q(\cH_t)$ using $Q(\tilde{\cH}_{t+1})$ as in the algorithm above), it finds the first time point where the policy we wish evaluate disagrees with the observed trajectory $\cH_i$. This alleviates the long-horizon proble since it practically "skips" steps where no update is needed and prevents noisy gradients from interrupting the dynamic programming optimization. However, it is a rather complex method that is difficult to train and scale in practice, and as we see in the empirical evaluation it can underperform w.r.t simpler methods such as \gls{cem}. EDQ is formalized with a policy $\lambda_{a}$ similar to our definition of a policy in this paper, and $\lambda_a$ can be equivalently replaced with a distribution $q_a$ that gives the time of the next action of type $a$ unless some other event comes beforehand. We refer to \citep{wald2025time} for pseudocode, notation and the development of the method. 

\begin{table}[ht]
\caption{Competing-events NRMSE averaged over simulation start times. Each row corresponds to networks trained on training distribution with a specified policy, while in each column we plug in an evaluation policy to the trained network and estimate its forecasts under data generated with the evaluation policy. }
\centering
\label{tab:cem_nrmse_train_eval_policy_eq_eval}
\begin{tabular}{lrrrr}
\toprule
Train / Eval & (10, 0.5) & (10, 0.75) & (6,0.5) & (6, 0.75) \\
\midrule
(10, 0.5) & 0.232 & 0.303 & 0.213 & 0.347 \\
(10, 0.75) & 0.237 & 0.212 & 0.184 & 0.289 \\
(6, 0.5) & 0.251 & 0.236 & 0.180 & 0.353 \\
(6, 0.75) & 0.259 & 0.273 & 0.209 & 0.288 \\
\bottomrule
\end{tabular}
\end{table}

\begin{table}[ht]
\centering
\caption{NRMSE when providing models with the history up to the last event that occurs before time $t$, for different values of $t$. All methods were trained with data generated from policy $(\gamma, \beta)_{\obs} = (10, 0.75)$ and tested on data generated with policy $(\gamma, \beta)_{\mathrm{int}} = (6, 0.5)$ }
\begin{tabular}{lrrrrrrr}
\toprule
Method / $t$ & $1$ & $4$ & $7$ & $10$ & $13$ & 16 & $18$ \\
\midrule
FQE & 1.113 & 1.024 & 0.926 & 0.807 & 0.599 & 0.279 & 0.201 \\
EDQ & 0.330 & 0.334 & 0.288 & 0.241 & 0.222 & 0.216 & 0.206 \\
CEM & 0.314 & 0.259 & 0.203 & 0.162 & 0.147 & 0.119 & 0.083 \\
ERM/MC & 0.410 & 0.417 & 0.373 & 0.314 & 0.269 & 0.255 & 0.246 \\
\bottomrule
\end{tabular}
\label{tab:error_comparison_over_time}
\end{table}
\emph{Additional Ablations:} As an additional ablation on the simulated dataset, we train networks on data generated from one treatment policy (train policies, rows), plug-in an evaluation policy to the trained model and test on data generated using that evaluation policy. Ideally each column will have nearly identical numbers that are close to the optimal achievable error on the dataset. The results in \cref{tab:cem_nrmse_train_eval_policy_eq_eval} show that in practice the trained model we use has an effect on the obtained result, however, as can be seen by comparing to results in \cref{tbl:results_cancer_sim2} of the main paper, these deviations are small w.r.t to the error obtained by not accounting for the distribution shift between policies. Finally, \cref{tab:error_comparison_over_time} gives the average NRMSE of each method when the prediction point $t$ changes. The prediction point for each trajectory is set as the last time where there is an observation on the trajectory prior to the prediction point $t$. Unsurprisingly, we see that errors grow for all methods as we predict over a longer horizon (i.e. smaller $t$). FQE's error rises more quickly with the length of the horizon, showing that gradients do not propagate backwards through the trajectory, while EDQ does better but still suffers from bias. While we believe that further finetuning of the update scheme for the gradients (e.g. taking gradient steps at the end and going backward in time as optimization continues) can improve performance, this method requires more fine-tuning per task and is rather inflexible.

\subsection{Consistency Across Orderings}\label{app:ordering_consistency}

The CEM in our experiments is trained with random orderings $\prec$ encoded as prefix tokens (\cref{sec:architecture}), so it should represent the same distribution regardless of the ordering it is given. We test this on the tumor growth simulator in two ways.

\paragraph{Validation loss across orderings.} We draw 30 random orderings over the event types and compute the validation loss of the trained model under each of them. Besides the 4 event types, the implementation includes a padding type that never appears in the data, and we draw orderings over it as well. \Cref{tab:ordering_val} reports the mean and standard deviation across orderings of both components of the loss. The low variance indicates that the ordering-conditioned network is internally consistent.

\begin{table}[h]
\centering
\caption{Validation loss of the CEM across 30 random orderings (mean $\pm$ std).}
\label{tab:ordering_val}
\begin{tabular}{cc}
\toprule
Time + event loss (NLL) & Tumor volume prediction (MSE) \\
\midrule
$0.0891 \pm 0.0003$ & $0.0529 \pm 0.0043$ \\
\bottomrule
\end{tabular}
\label{tab:per_time_errors}
\end{table}

\paragraph{Effect estimation under different valid orderings.} For the intervention in \cref{sec:experiments}, an ordering is valid if it places the two treatment types last, which gives $3!\cdot 2! = 12$ valid orderings. The static event always precedes all others and the padding type never appears, so the only change among valid orderings that affects tie-breaking on observed data is swapping the two treatments. This determines which treatment wins when chemotherapy and radiotherapy are concurrent, and is therefore the comparison most likely to change the estimate. \Cref{tab:ordering_effect} compares the errors of the ordering used in the paper and the swapped ordering, per prediction time as in \cref{tab:per_time_errors}, with standard deviations from bootstrapping the Monte Carlo estimates. The difference in total NRMSE ($0.189$ vs.\ $0.184$) is well within one standard deviation.

\begin{table}[h]
\centering
\caption{NRMSE of effect estimates per prediction time $t$ under two valid orderings (mean $\pm$ bootstrap std).}
\label{tab:ordering_effect}
\resizebox{\textwidth}{!}{%
\begin{tabular}{lcccccccc}
\toprule
Prediction time $t$ & 1 & 4 & 7 & 10 & 13 & 16 & 18 & Total NRMSE \\
\midrule
Ordering from paper & $0.314 \pm 0.020$ & $0.259 \pm 0.018$ & $0.203 \pm 0.012$ & $0.162 \pm 0.008$ & $0.147 \pm 0.007$ & $0.119 \pm 0.006$ & $0.083 \pm 0.006$ & $0.189 \pm 0.009$ \\
Swapped treatment order & $0.300 \pm 0.021$ & $0.261 \pm 0.014$ & $0.209 \pm 0.010$ & $0.173 \pm 0.008$ & $0.147 \pm 0.008$ & $0.117 \pm 0.006$ & $0.082 \pm 0.006$ & $0.184 \pm 0.010$ \\
\bottomrule
\end{tabular}}
\end{table}

The degree of freedom left by the choice of ordering is thus small in practice for this model. For any trained CEM, it can be checked with the conversion procedure in \cref{lem:cem_conversion}, which can also enforce consistency by training the model to match the converted distributions.

\subsection{Finite Sample Evaluation}\label{app:finite_sample}

To study how the accuracy of effect estimates depends on how well the CEM fits the observational distribution, we train CEMs on growing subsets of the tumor growth training set and evaluate them on the intervention of \cref{sec:experiments}. \Cref{tab:finite_sample} reports the total NRMSE of the interventional estimate (mean $\pm$ bootstrap std) together with the observational validation loss (likelihood plus MSE on the prediction of $x_{t+1}$). The estimation error decreases as the training set grows and the observational loss decreases. The effect is most pronounced at small sample sizes; at lower observational losses, other factors, including the variance induced by the policy shift, dominate.

\begin{table}[h]
\centering
\caption{Interventional estimation error and observational loss as a function of training set size.}
\label{tab:finite_sample}
\resizebox{\textwidth}{!}{%
\begin{tabular}{lccccc}
\toprule
Training set size & 500 & 1000 & 2000 & 8000 & 12000 (full) \\
\midrule
Interventional estimand error (total NRMSE) & $0.739 \pm 0.017$ & $0.474 \pm 0.017$ & $0.338 \pm 0.020$ & $0.224 \pm 0.012$ & $0.189 \pm 0.009$ \\
Observational loss (validation) & $0.277$ & $0.188$ & $0.150$ & $0.146$ & $0.141$ \\
\bottomrule
\end{tabular}}
\end{table}

\subsection{Time-Shifting Baseline}\label{app:time_shift}

We compare CEMs to a natural baseline for interventions on time in standard autoregressive models. We train a model that predicts $P(E_\rmnext\mid\cH_t)$ and $P(T_\rmnext\mid E_\rmnext,\cH_t)$, and whenever generation samples a treatment, we replace its predicted time with a time drawn from the target policy $\tilde q_a$. This estimator is incorrect because it intervenes on $P(T_\rmnext\mid E_\rmnext)$ rather than on the treatment clock $q_a(T_a)$, which is the failure described in \cref{sec:interventions}: $P(E_\rmnext\mid\cH_t)$ remains invariant under the intervention.

As in \cref{tbl:results_cancer_sim2}(a), the \emph{in-distribution} column reports the error of models trained and evaluated under the policy $(6,0.5)$ with no intervention, which measures predictive quality. In the \emph{under shift} column, models are trained under $(10,0.75)$, and the target policy is applied at inference by time replacement for the autoregressive model and by replacing $q_a$ for the CEM. \Cref{tab:time_shift} reports total NRMSE with bootstrap standard deviations. The baseline's error increases by $64\%$ under the intervention, while the CEM's is essentially unchanged. The baseline also underperforms ERM/MC ($0.327$ in \cref{tbl:results_cancer_sim2}(a)), which ignores the policy shift entirely. Since the baseline is also weaker in-distribution ($0.250$ vs.\ $0.189$), the comparison is best read as the change under the intervention rather than in absolute terms.

\begin{table}[h]
\centering
\caption{Total NRMSE of the time-shifting baseline and CEM, in-distribution and under a policy shift (mean $\pm$ bootstrap std).}
\label{tab:time_shift}
\begin{tabular}{lcc}
\toprule
 & In-distribution & Under shift \\
\midrule
AR + time replacement & $0.250 \pm 0.009$ & $0.411 \pm 0.013$ \\
CEM & $0.189 \pm 0.009$ & $0.184 \pm 0.011$ \\
\bottomrule
\end{tabular}
\end{table}

\section{Additional MIMIC-IV Experiments}
\label{app:additional_mimic}

\emph{Runtime comparisons:} 
A natural concern with CEMs is that introducing per-event-type prediction heads along with ordering networks adds computational overhead relative to a standard autoregressive (AR) model that predicts the next event with a single softmax over $\mathcal{E}$. To quantify this overhead, we compare CEM and AR training runtimes across four model scales on MIMIC-IV. Both models share the same decoder-only transformer backbone and are trained on identical data with the same batch size and sequence length; the only architectural difference is that CEM prepends ordering tokens and augments the backbone with $|\mathcal{E}|$ low-rank prediction heads for the latent times $T_e$, with $K=1024$ event types subsampled per step as described in Section~\ref{sec:architecture}. We measure wall-clock time per training step and peak GPU memory on a single A100 GPU, averaged over training steps after a brief warmup.

\begin{table}[h]
\centering
\caption{Runtime and memory comparison between CEM and AR baseline on MIMIC-IV across four model configurations. The configurations are matched in (heads, layers, dim) so that any difference reflects the CEM-specific overhead. Step duration is measured as the mean wall-clock time per training step (forward + backward) on a single A100 GPU; values are reported as mean $\pm$ std over training steps. Peak memory is the maximum GPU memory observed during training. The relative duration column reports the CEM step duration divided by the AR step duration for each configuration.}
\label{tab:runtime}
\setlength{\tabcolsep}{4pt}
\begin{tabular}{llcccccc}
\toprule
\multirow{2}{*}{Model} & \multicolumn{3}{c}{Configuration} & \multirow{2}{*}{Params} & Step duration & Peak GPU & Relative \\
\cmidrule(lr){2-4}
 & Heads & Layers & Dim & & (s) & memory (GB) & duration \\
\midrule
AR  & 4  & 2  & 128  & 43.1M  & $0.050 \pm 0.001$ & 11.5 & \multirow{2}{*}{$2.17\times$} \\
CEM & 4  & 2  & 128  & 177.5M & $0.108 \pm 0.004$ & 16.7 & \\
\midrule
AR  & 8  & 8  & 512  & 195.6M & $0.095 \pm 0.001$ & 15.1 & \multirow{2}{*}{$1.54\times$} \\
CEM & 8  & 8  & 512  & 586.2M & $0.146 \pm 0.004$ & 24.2 & \\
\midrule
AR  & 12 & 12 & 768  & 340.8M & $0.143 \pm 0.002$ & 19.3 & \multirow{2}{*}{$1.34\times$} \\
CEM & 12 & 12 & 768  & 902.8M & $0.191 \pm 0.005$ & 32.1 & \\
\midrule
AR  & 16 & 16 & 1024 & 542.7M & $0.213 \pm 0.001$ & 25.2 & \multirow{2}{*}{$1.21\times$} \\
CEM & 16 & 16 & 1024 & 1.28B  & $0.258 \pm 0.007$ & 41.8 & \\
\bottomrule
\end{tabular}
\end{table}

Table~\ref{tab:runtime} reports the runtime results. As expected, CEM has higher parameter counts and memory footprint than AR at every scale, since the per-type heads add parameters proportional to $|\mathcal{E}| \cdot d$, where $d$ is the model dimension. However, the relative wall-clock overhead decreases substantially as the backbone grows: from $2.17\times$ at the smallest configuration (4 heads, 2 layers, dim 128) to $1.21\times$ at the largest (16 heads, 16 layers, dim 1024). This trend is intuitive, the per-type heads contribute a fixed cost per step that depends on $K$ and $d$, while the backbone cost scales with depth and width. As the backbone becomes the dominant compute, the CEM-specific overhead becomes a progressively smaller fraction of the total. We also note that the epochs to model convergence are also similar between CEM and AR even when we subsample a relatively small $K$. We use the small configuration for the main MIMIC-IV experiments to align with the baselines from MEDS-torch. At the scale of these experiments, the additional cost is modest given the added capability of supporting interventions on event timing, and this gap will only get smaller as we increase model sizes to match health-system scale datasets for real-world applications and deployments.

\end{document}